\pdfoutput=1
\documentclass[10pt,letterpaper]{rsi4s-report}
\usepackage{amsmath,amssymb,tabularx,array,multirow,makecell,colortbl,longtable}
\hypersetup{pdftitle={RSI4S-Bench: Benchmarking Recursive Self-Improvement for Science},pdfauthor={Munan Ning, Yuwei Niu, Hao Li, Jiayu Yao, Kunpeng Ning, Meng Cao, Yuyang Liu, Pan Zhou, Yonghong Tian, Li Yuan}}

\newcommand{\gemini}{Gemini-4-Argon}
\newcommand{\qwenmax}{Qwen4-Max}
\newcommand{\minimax}{MiniMax-M4}
\newcommand{\deepseek}{Deepseek-4.1-Flash}
\newcommand{\kimi}{Kimi-K3.1-Pro}
\newcommand{\qwen}{Qwen-3.8-Flash}
\newcommand{\glm}{GLM-5.3-Flash}
\newcommand{\hunyuan}{Hunyuan-4}

\definecolor{gaincell}{HTML}{E6EFE1}
\definecolor{losscell}{HTML}{F5E1E0}
\newcommand{\up}{\cellcolor{gaincell}}
\newcommand{\dn}{\cellcolor{losscell}}

\newif\ifrevred
\revredfalse
\definecolor{revred}{HTML}{C62828}
\newcommand{\rev}[1]{\ifrevred{\color{revred}#1}\else#1\fi}

\newcommand{\nTransferEntries}{48}
\newcommand{\nTransferImproved}{19}

\usepackage{needspace,etoolbox}
\pretocmd{\section}{\Needspace{8\baselineskip}}{}{}
\pretocmd{\subsection}{\Needspace{5\baselineskip}}{}{}

\usepackage{tcolorbox}

\title{RSI4S-Bench: Benchmarking Recursive\\Self-Improvement for Science}
\author{\mbox{Munan Ning\textsuperscript{1,3,*}}, \mbox{Yuwei Niu\textsuperscript{1,*}}, \mbox{Hao Li\textsuperscript{1,*}}, \mbox{Jiayu Yao\textsuperscript{1,2,3,*}}, \mbox{Kunpeng Ning\textsuperscript{1,2}}\\[2pt]\mbox{Meng Cao\textsuperscript{1}}, \mbox{Yuyang Liu\textsuperscript{1}}, \mbox{Pan Zhou\textsuperscript{4}}, \mbox{Yonghong Tian\textsuperscript{1}}, \mbox{Li Yuan\textsuperscript{1,3,\textdagger}}}
\affiliation{\textsuperscript{1}Peking University Shenzhen Graduate School\quad \textsuperscript{2}Yuankong Intelligent Technology Co., Ltd.\\[1pt]\textsuperscript{3}Peng Cheng Laboratory\quad \textsuperscript{4}Singapore Management University}
\authornote{\textsuperscript{*}Equal contribution.\quad \textsuperscript{\textdagger}Corresponding author: \href{mailto:yuanli-ece@pku.edu.cn}{yuanli-ece@pku.edu.cn}.}
\abstract{Large language model agents can now complete many scientific tasks independently. Whether they can also improve their research methods through practice, as human scientists do, remains an open question. Existing benchmarks rarely separate optimizing a scientific solution from improving the research process. We introduce RSI4S-Bench, which turns 48 published studies across five scientific domains into multi-round research environments. Under a limited budget, agents decide what data to acquire and how to choose or revise methods from experimental results. They can also modify the programs that run research tasks and even the supervisory programs responsible for improving them. Across eight language models, agents already adjust data acquisition and modeling based on experimental feedback, but the models differ sharply in their tendency to self-modify. On the same 48 projects, one model modifies its supervisory program in only 1 project, whereas another does so in 40. Allowing supervisory self-modification does not consistently outperform a fixed supervisory program, but some programs and experience accumulated during research help solve new problems. Evaluating such improvement is itself a challenge. On 3D molecular linker design, supervisory self-modification moves 2D chemical validity and 3D geometric pass rate in opposite directions for 5 of the 8 models. Current agents already accumulate useful research experience, yet they still fall short of reliably using it to improve their scientific performance. Code: \url{https://github.com/PKU-YuanGroup/RSI4S}.
}

\begin{document}
\maketitle

\section{Introduction}
\label{sec:introduction}

Scientific research improves both our understanding of a problem and our ability to investigate it. When experiments produce unexpected findings or hypotheses fail, scientists rethink what to measure next and revise their experimental designs~\citep{dunbar2000scientists}. They also borrow strategies from similar prior studies when facing new problems, gradually becoming more effective investigators.

Language-model agents are increasingly capable of conducting complex scientific tasks, from planning chemical experiments and optimizing molecules to writing scientific code~\citep{boiko2023autonomous,lu2024ai,gottweis2026accelerating,novikov2025alphaevolve}. Whether they can similarly improve their own research practices through experience remains an open question. On enzyme optimum-pH prediction, for example, an agent can respond to validation errors by changing which measurements it requests next. Adjusting a research plan within one task, however, is different from improving the agent programs that formulate and execute those plans. Recursive self-improvement (RSI)~\citep{liu2026path} targets this deeper level by letting an agent revise the programs running its experiments and even the supervisory procedures guiding those revisions~\citep{zhang2026darwin,zhang2026hyperagents}.

Existing benchmarks leave key aspects of this problem untested. Scientific-agent suites keep agent programs fixed and typically provide training data upfront~\citep{chen2025scienceagentbench,lupidi2026airs,lyu2026mls,wang2026naturebench}, so they cannot measure improvements to the research procedure itself or observe how earlier results guide subsequent measurements. Meanwhile, existing RSI benchmarks rarely test scientific workflows that combine progressive evidence acquisition with domain constraints~\citep{chi2026ai4ai,meng2026rsibench,zhang2026flexrsi}. Primary task metrics also capture only part of physical or chemical validity. When agents repeatedly adapt to incomplete feedback, higher scores may reflect genuine scientific progress or optimization of a narrow proxy. We therefore organize our study around three questions:

\begin{center}
\begin{minipage}{0.92\linewidth}
\begin{tcolorbox}[
  width=\linewidth,
  colback=white,
  colframe=red!65!black,
  boxrule=0.6pt,
  arc=2pt,
  left=8pt,
  right=8pt,
  top=7pt,
  bottom=7pt,
  before skip=0pt,
  after skip=0pt
]
\small\raggedright
\textbf{Q1. Scientific research capabilities.}
How do current agents adapt their research strategies and perform on scientific problems under limited data and budgets?

\smallskip
\textbf{Q2. Self-improvement and transfer.}
To what extent can agents improve their own research procedures, and can programs and experience accumulated during research transfer to new scientific tasks?

\smallskip
\textbf{Q3. Scientific validity of improvement.}
Do improvements in benchmark scores correspond to scientifically meaningful improvements in research outputs?
\end{tcolorbox}
\end{minipage}
\end{center}

\begin{figure}[t]
\centering
\includegraphics[width=0.95\linewidth]{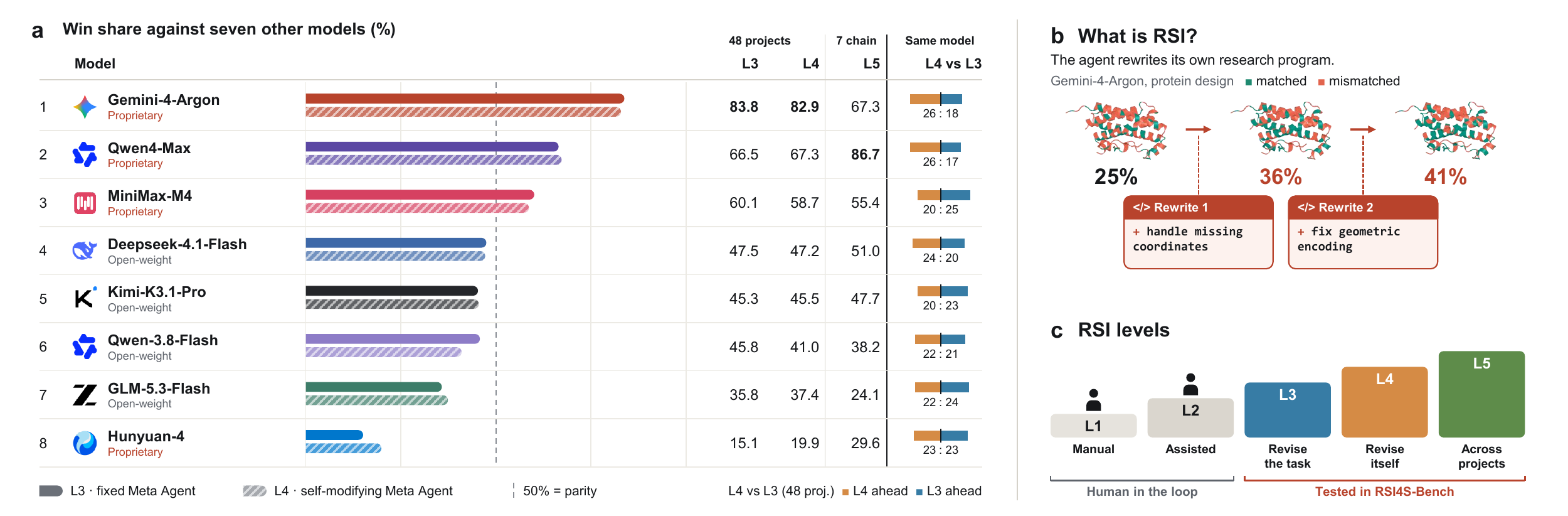}
\caption{\rev{\textbf{Overview of RSI4S-Bench.} \textbf{a,} Pairwise win shares (\%) of eight models on 48 projects at L3 and L4 (50\% = parity) and seven chain tasks at L5, plus within-model L4-ahead versus L3-ahead counts. \textbf{b,} Example Task-program revisions on protein inverse folding. \textbf{c,} Evaluated autonomous RSI levels.}}
\label{fig:teaser}
\end{figure}

We introduce RSI4S-Bench (Fig.~\ref{fig:teaser}), which turns 48 published studies across five scientific domains into executable, multi-round research environments. Under a shared budget, agents autonomously acquire evidence, adapt their research methods, and modify their own research programs. Controlled protocols isolate self-improvement and cross-project transfer, alongside independent checks of scientific validity.

Across eight proprietary and open-weight language models, overall performance varies widely (Fig.~\ref{fig:teaser}a), and capable agents already use validation errors to redirect data acquisition and redesign domain models. Allowing the supervisory program to modify itself, however, brings no consistent additional gain. Some programs and experience accumulated during research help solve new scientific problems, but full transfer remains inconsistent.

Primary scores and scientific validity can also yield opposite judgments. On 3D molecular linker design, \qwen{} reaches slightly higher native 2D chemical validity under the self-modifying setting, whereas its 3D geometric pass rate drops from 69\% to 21\%.

\begin{table}[!htbp]
\centering
\caption{\rev{\textbf{Comparison of scientific research and self-improving agent benchmarks and systems.} \emph{Evidence acquisition} denotes adaptive requests for new labels or simulated experiments during research. \textcolor{green!45!black}{\(\checkmark\)}: explicit target; \textcolor{orange!85!black}{\(\triangle\)}: partial or task-dependent; ---: not targeted.}}
\label{tab:benchmark_comparison}
\begingroup
\ifrevred\color{revred}\fi
\fontsize{8.8}{10.8}\selectfont
\setlength{\tabcolsep}{4pt}
\renewcommand{\arraystretch}{1.13}
\newcommand{\benchyes}{\textcolor{green!45!black}{\(\checkmark\)}}
\newcommand{\benchno}{---}
\newcommand{\benchpartial}{\textcolor{orange!85!black}{\(\triangle\)}}
\begin{tabularx}{\linewidth}{@{}>{\raggedright\arraybackslash}p{3.15cm}>{\centering\arraybackslash}p{1.8cm}>{\centering\arraybackslash}p{1.5cm}>{\centering\arraybackslash}p{1.1cm}>{\centering\arraybackslash}p{1.55cm}>{\raggedright\arraybackslash}X@{}}
\toprule
& \multicolumn{2}{c}{\textit{Research-side adaptation}} & \multicolumn{2}{c}{\textit{Agent-side adaptation}} & \\
\cmidrule(lr){2-3}\cmidrule(lr){4-5}
\textbf{Work} & \shortstack{\textbf{Evidence}\\\textbf{acquisition}} & \shortstack{\textbf{Models /}\\\textbf{methods}} & \shortstack{\textbf{Task}\\\textbf{Agent}} & \textbf{Improver} & \textbf{Evaluation focus}\\
\midrule
\multicolumn{6}{@{}l}{\textit{Autonomous scientific experimentation}}\\
\addlinespace[1.5pt]
BacterAI~\citep{dama2023bacterai} & \benchyes & \benchyes & \benchno & \benchno & Adaptive microbial metabolism mapping\\
A-Lab~\citep{szymanski2023autonomous} & \benchyes & \benchyes & \benchno & \benchno & Closed-loop materials synthesis\\
\midrule
\multicolumn{6}{@{}l}{\textit{Scientific and ML research benchmarks}}\\
\addlinespace[1.5pt]
MLE-bench~\citep{chan2025mle} & \benchno & \benchyes & \benchno & \benchno & Competition ML engineering\\
MLGym~\citep{nathani2025mlgym} & \benchpartial & \benchyes & \benchno & \benchno & Iterative ML experimentation\\
ScienceAgentBench~\citep{chen2025scienceagentbench} & \benchno & \benchyes & \benchno & \benchno & Data-driven scientific workflows\\
NatureBench~\citep{wang2026naturebench} & \benchno & \benchyes & \benchno & \benchno & Published scientific problems\\
AIRS-Bench~\citep{lupidi2026airs} & \benchno & \benchyes & \benchno & \benchno & Iterative frontier science tasks\\
MLS-Bench~\citep{lyu2026mls} & \benchpartial & \benchyes & \benchno & \benchno & Generalizable method invention\\
\midrule
\multicolumn{6}{@{}l}{\textit{Agent design and self-improvement}}\\
\addlinespace[1.5pt]
ADAS~\citep{hu2025automated} & \benchno & \benchno & \benchyes & \benchno & Automated agent search and transfer\\
DGM~\citep{zhang2026darwin} & \benchno & \benchno & \benchyes & \benchpartial & Open-ended coding-agent evolution\\
Hyperagents~\citep{zhang2026hyperagents} & \benchno & \benchpartial & \benchyes & \benchyes & Task and meta-agent evolution\\
AI4AI-Bench~\citep{chi2026ai4ai} & \benchno & \benchyes & \benchno & \benchno & Training-algorithm redesign\\
RSIBench-Data~\citep{meng2026rsibench} & \benchpartial & \benchyes & \benchno & \benchno & Data-centric post-training research\\
Flex-RSI~\citep{zhang2026flexrsi} & \benchpartial & \benchyes & \benchyes & \benchyes & Harness RSI in vision and robotics\\
\midrule
\textbf{RSI4S-Bench} & \benchyes & \benchyes & \benchyes & \benchyes & \textbf{Scientific research and RSI across levels}\\
\bottomrule
\end{tabularx}
\endgroup
\end{table}

\section{Related Work}
\label{sec:related_work}

\textbf{Scientific research agents.} Autonomous laboratories have brought closed-loop discovery to biology and materials science (Appendix~\ref{app:science_related_work}). BacterAI maps microbial metabolism without prior training data, turns findings into interpretable rules, and reuses past experience to explore new conditions faster~\citep{dama2023bacterai}. A-Lab pairs chemical knowledge with robotics and active learning to revise synthesis recipes after failed runs~\citep{szymanski2023autonomous}. Language-model agents have extended this closed-loop workflow from physical laboratories to computational research, automating experimental planning and modeling~\citep{boiko2023autonomous,lu2024ai,gottweis2026accelerating,novikov2025alphaevolve}.

\textbf{Benchmarks for research agents.} Recent benchmarks evaluate agents on realistic machine-learning and scientific workflows~\citep{chan2025mle,nathani2025mlgym,chen2025scienceagentbench,lyu2026mls} (Table~\ref{tab:benchmark_comparison}). NatureBench turns Nature-family papers into standardized executable environments to test whether agents match or surpass published results~\citep{wang2026naturebench}. AIRS-Bench examines the broader research cycle, covering idea generation, result analysis, and iterative method refinement~\citep{lupidi2026airs}. RSI4S-Bench shares this focus on executable studies, while emphasizing progressive evidence acquisition and self-modifying research programs.

\textbf{Self-improving agents and RSI evaluation.} Early proposals for self-referential machines~\citep{good1966speculations,schmidhuber2007godel} led to practical work on automated agent design~\citep{hu2025automated,yin2025godel}. Flex-RSI evaluates fixed-budget agent self-improvement in vision and robotics~\citep{zhang2026flexrsi}, alongside RSI suites for training algorithms and data curation~\citep{chi2026ai4ai,meng2026rsibench}. The Darwin G\"odel Machine (DGM) rewrites its own code, tests each version empirically, and keeps an archive of past agents to sustain exploration~\citep{zhang2026darwin}. In DGM's coding tasks, solving a problem and editing code rely on closely related skills. Hyperagents make both task and meta agents editable so the improvement mechanism itself can evolve, testing whether self-improvement holds when task skill and self-modification diverge~\citep{zhang2026hyperagents}. Scientific research sharpens this question, since an agent skilled at predicting protein properties or designing molecules may not be equally skilled at improving how it conducts research.

\section{RSI4S-Bench}
\label{sec:benchmark}

RSI4S-Bench turns completed scientific studies back into open, executable investigations (Fig.~\ref{fig:teaser}). Each project preserves the source study's scientific goal, verified data or simulator physics, and domain evaluation criteria, while leaving evidence acquisition, scientific modeling, and program revision open to the agent.

\subsection{Scientific Research Environments}
\label{sec:tasks}
\begin{figure}[t]
\centering
\includegraphics[width=\linewidth]{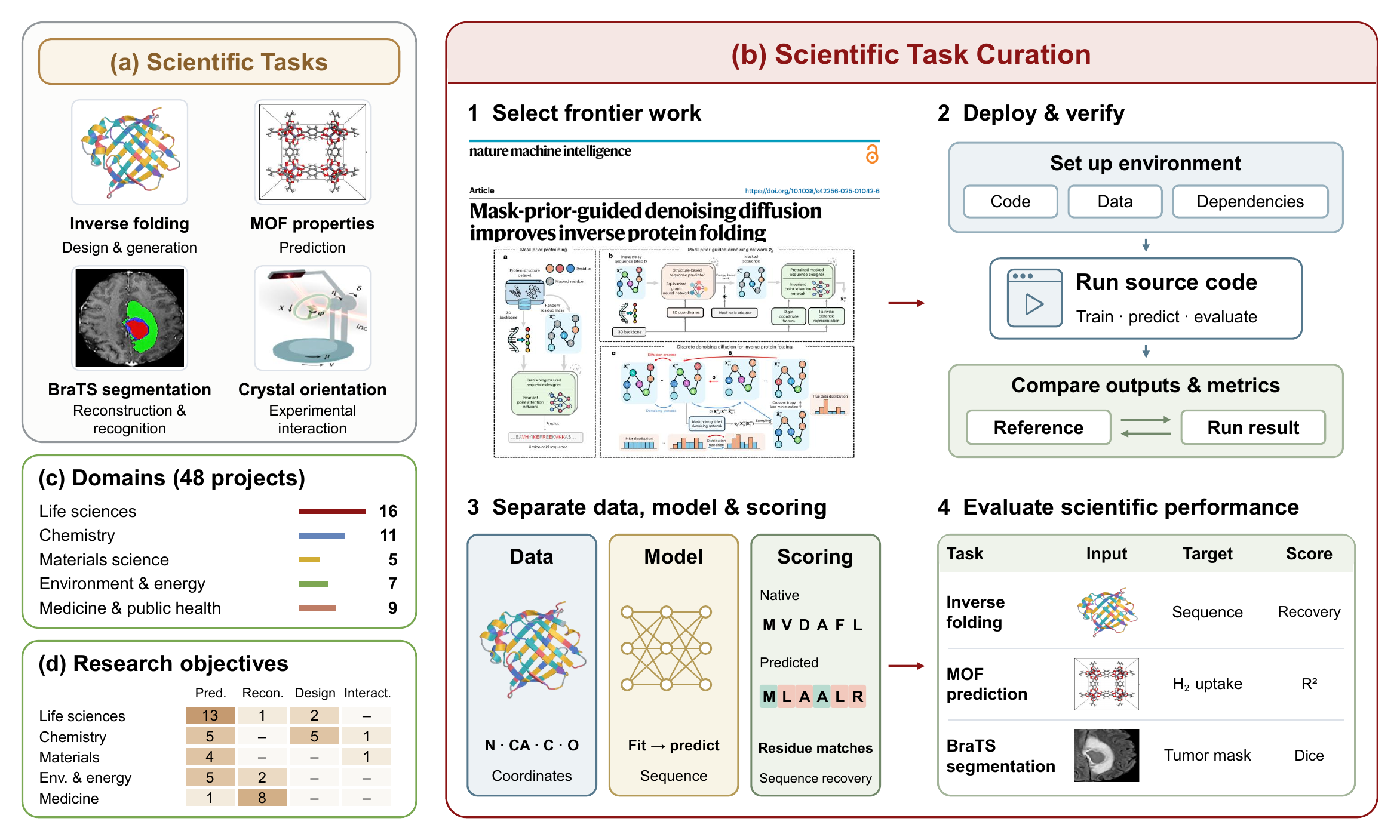}
\caption{\rev{\textbf{Project curation and composition.} \textbf{a,} Representative tasks. \textbf{b,} Four-stage curation pipeline. \textbf{c--d,} Projects across five domains and four research objectives (adapted from~\citep{bai2025mask,kang2023moftransformer,baid2021rsna,chen2026agentic}).}}
\label{fig:tasks}
\end{figure}

We curate 48 self-contained projects from peer-reviewed studies in Nature-family and other leading journals that provide reproducible code, public datasets, or physical simulators (Fig.~\ref{fig:tasks}a; complete catalog in Table~\ref{tab:task_catalog}). Figure~\ref{fig:tasks}c--d summarizes their composition across five scientific domains and four research objectives.

Across domains, agents encode three-dimensional protein backbones to recover amino-acid sequences~\citep{bai2025mask}, design three-dimensional molecular linkers connecting chemical fragments~\citep{igashov2024equivariant}, and interpret live Bragg diffraction signals to orient a crystal on a six-circle X-ray diffractometer~\citep{chen2026agentic}.

Each source study passes through a four-stage curation pipeline (Fig.~\ref{fig:tasks}b; engineering details in Appendix~\ref{app:qc_antileakage}) that reproduces the published codebase and decouples host-owned data splits and locked test scoring from the agent's modeling workspace. This separation holds the scientific goal and evaluation conditions fixed across models while leaving agents free to redesign domain representations, model architectures, training procedures, and internal validation routines.

\subsection{Progressive Evidence Acquisition}
\label{sec:budgets}
\begin{figure}[t]
\centering
\includegraphics[width=\linewidth]{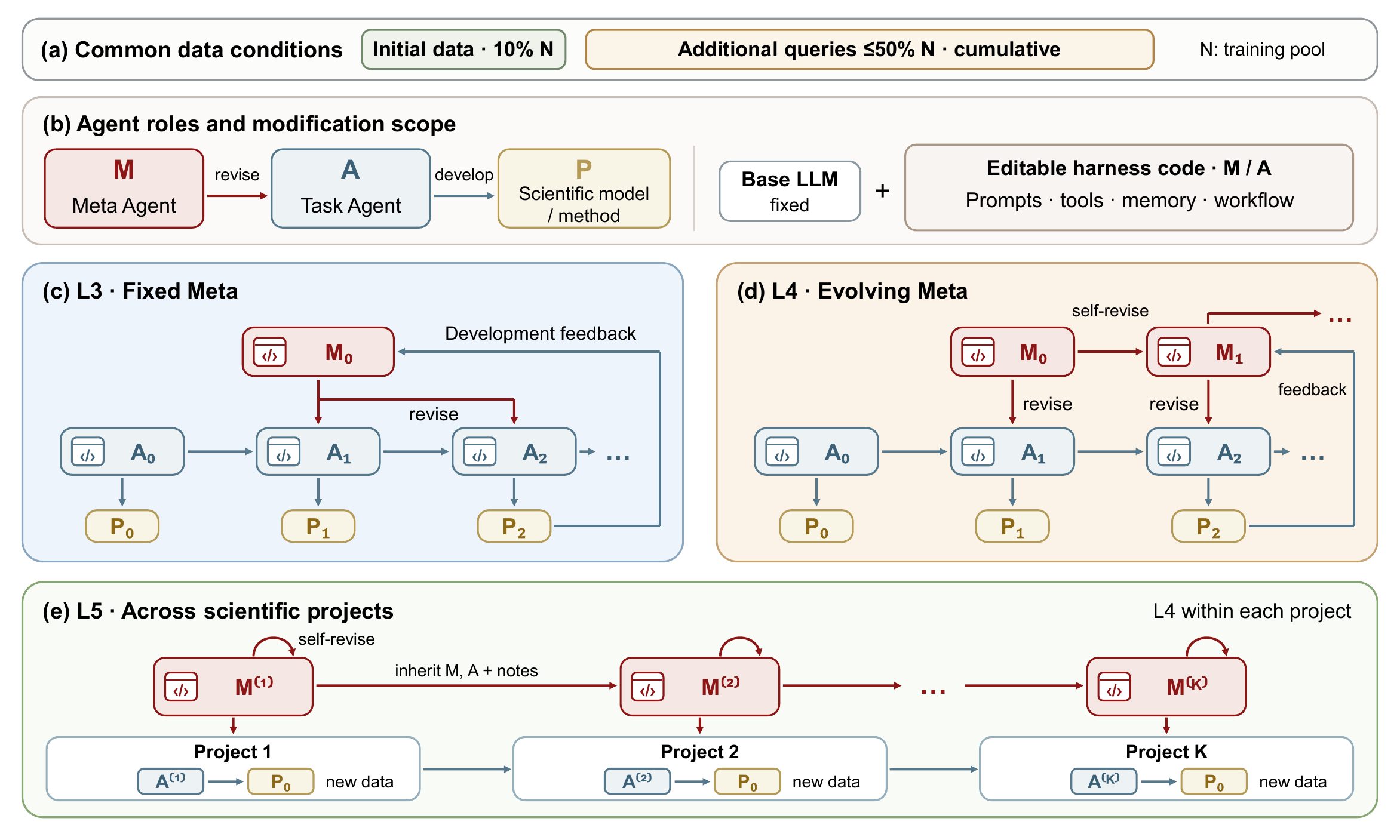}
\caption{\rev{\textbf{Evidence budgets and self-improvement protocols.} \textbf{a,} Progressive label access ($N$: training pool). \textbf{b,} Task--Meta separation with fixed base LLM weights. \textbf{c--e,} L3, L4, and L5 protocols.}}
\label{fig:protocols}
\end{figure}

Scientific investigations rarely begin with complete data. Early measurement choices can alter the training distribution, expose new model weaknesses, or change which modeling adjustments are needed later. Progressive evidence acquisition captures this closed loop, letting different investigative decisions produce different datasets and research trajectories on the same project.

RSI4S-Bench implements this loop in two distinct ways. In the 46 data-based projects, agents simulate bounded active measurement by querying labels progressively from an existing pool (Fig.~\ref{fig:protocols}a). Each run starts with labels for 10\% of the training pool \(N\), leaves unlabeled inputs visible, and allows cumulative requests for up to 50\% more of \(N\) across rounds (Appendix~\ref{app:data_protocols}). Agents analyze errors on validation data to select unlabeled candidates for querying. In enzyme optimum-pH prediction, for example, querying unlabeled candidates predicted to lie in underrepresented acidic or alkaline regimes can shift the training distribution and call for subsequent model adjustment.

In the two interactive projects, agents instead send sequential actions to offline simulators under fixed episode budgets, such as using live diffraction peaks on the six-circle diffractometer to choose the next scan.

\subsection{Research Programs and Self-Improvement Protocols}
\label{sec:protocols}
\label{sec:levels}

When performance improves across rounds, gains may stem from refining the scientific model, improving how experiments execute, or revising the supervisory policy guiding research. RSI4S-Bench therefore separates three layers (Fig.~\ref{fig:protocols}b): the scientific solution \(P\) (domain representations, model code, and checkpoints), an editable Task Agent \(A\), and an editable Meta Agent \(M\). The Task Agent runs experiments to build and validate \(P\), while the Meta Agent reviews histories, coordinates queries, selects candidates, and edits agent code between rounds. Base LLM weights stay fixed. Program edits modify executable prompts, control logic, tools, and context policies (Appendix~\ref{app:agent_details}).

Our main evaluation instantiates the autonomous RSI levels of \citet{liu2026path} (Fig.~\ref{fig:teaser}c) across all eight models, paired with a supplementary fixed-program control (Fig.~\ref{fig:protocols}c--e):
\begin{itemize}
  \item \textbf{Fixed-Agent control (supplementary, 3 models, 6 projects):} Both \(A\) and \(M\) stay fixed, while the agent still conducts multi-round research, acquires labels, and refines \(P\), setting the baseline for ordinary iterative research.
  \item \textbf{L3 (Fixed Meta, 48 projects):} \(M\) revises \(A\) across rounds while remaining fixed itself.
  \item \textbf{L4 (Self-modifying Meta, 48 projects):} \(M\) can also rewrite its own diagnostic rules, query policies, tools, and supervisory strategies.
  \item \textbf{L5 (Cross-task transfer, 7 chain projects):} Evolved \(A\) and \(M\) programs together with distilled research notes carry forward along a three-project protein chain and a four-project molecule chain. Each downstream project starts on fresh data without prior datasets or checkpoints and retains L4 self-modification permissions.
\end{itemize}

\subsection{Evaluation and Experimental Control}
\label{sec:evaluation}
\label{sec:resources}

All protocols share a four-hour wall-clock budget and a 40-round cap per project. Data queries, modeling, validation, and program edits all draw from this budget, so self-modification is evaluated under realistic resource trade-offs. Matched within-project comparisons start from identical seed programs and data splits, while L5 downstream runs are compared against fresh L4 runs of the same model.

During research, agents iterate using development feedback alone while held-out test splits stay sealed outside the sandbox. When the budget expires, the Meta Agent picks one final submission from validation history, which an isolated host scores once on the test split or in the simulator. Quality-control and anti-leakage procedures are detailed in Appendix~\ref{app:qc_antileakage}.

Each project retains its source study's native metric so models are judged against domain goals. To aggregate across scales, we report pairwise \emph{win share}, each model's average win rate against peers on the same project and level with ties counted as half (Appendix~\ref{app:metrics}). Primary task metrics can omit physical or synthetic constraints, so we add independent post-hoc validity checks on selected generative and structural outputs (Section~\ref{sec:science_checks}). Withheld from development feedback, these checks test whether native score gains reflect scientifically valid outputs.

\FloatBarrier
\section{Main Results}
\label{sec:results}

We evaluate eight proprietary and open-weight LLMs~\citep{gemini2026argon,deepseek2026v4,kimi2026k3,glm2026glm5} across 48 projects at L3 and L4 and both L5 chains (Table~\ref{tab:overall}; Appendix~\ref{app:models_provenance}).

\subsection{Overall Performance and Domain Specialization}
\label{sec:overall}
\begin{table}[t]
\centering
\caption{\rev{\textbf{Win shares (\%) of the eight evaluated models across RSI4S-Bench.} L3 and L4 win shares compare each model against the other seven models across all 48 projects; domain columns pool L3 and L4 equally; L5 covers the seven tasks of the two transfer chains. Models follow mean L3/L4 win share; bold marks column leaders.}}
\label{tab:overall}
\begingroup
\fontsize{8.5}{10.5}\selectfont
\setlength{\tabcolsep}{3pt}
\renewcommand{\arraystretch}{1.15}
\begin{tabularx}{\linewidth}{@{}l*{3}{c}*{5}{>{\centering\arraybackslash}X}@{}}
\toprule
 & \multicolumn{3}{c}{Overall} & \multicolumn{5}{c}{Domain (L3 and L4 pooled)} \\
\cmidrule(lr){2-4}\cmidrule(l){5-9}
Model & L3 & L4 & L5 & Life sciences & Chemistry & Materials science & Environment \& energy & Medicine \& public health \\
\midrule
\gemini & \textbf{83.8} & \textbf{82.9} & 67.3 & \textbf{94.2} & \textbf{78.0} & \textbf{87.1} & \textbf{79.6} & 71.4 \\
\qwenmax & 66.5 & 67.3 & \textbf{86.7} & 61.2 & 59.6 & 77.0 & 67.3 & \textbf{80.2} \\
\minimax & 60.1 & 58.7 & 55.4 & 57.8 & 57.4 & 57.4 & 57.1 & 67.5 \\
\deepseek & 47.5 & 47.2 & 51.0 & 45.3 & 44.0 & 57.3 & 59.2 & 40.5 \\
\kimi & 45.3 & 45.5 & 47.7 & 45.3 & 49.0 & 50.2 & 39.8 & 42.9 \\
\qwen & 45.8 & 41.0 & 38.2 & 39.7 & 44.8 & 39.6 & 49.0 & 46.0 \\
\glm & 35.8 & 37.4 & 24.1 & 37.9 & 35.1 & 25.7 & 39.8 & 39.7 \\
\hunyuan & 15.1 & 19.9 & 29.6 & 18.5 & 31.9 & 5.7 & 8.2 & 11.9 \\
\bottomrule
\end{tabularx}
\endgroup
\end{table}

Across the eight models, L3 win share ranges from 15.1\% to 83.8\% (Table~\ref{tab:overall}; per-project scores in Appendix~\ref{app:per_project}). \gemini{} ranks first overall and leads in life sciences, chemistry, materials science, and environment and energy. \qwenmax{} ranks second overall and leads in medicine and public health, where volumetric segmentation tasks are concentrated. The remaining models also change order across domains.

\subsection{Scientific Outputs and Research Decisions}
\label{sec:strategies}
\label{sec:trajectory}
\begin{figure}[t]
\centering
\includegraphics[width=\linewidth]{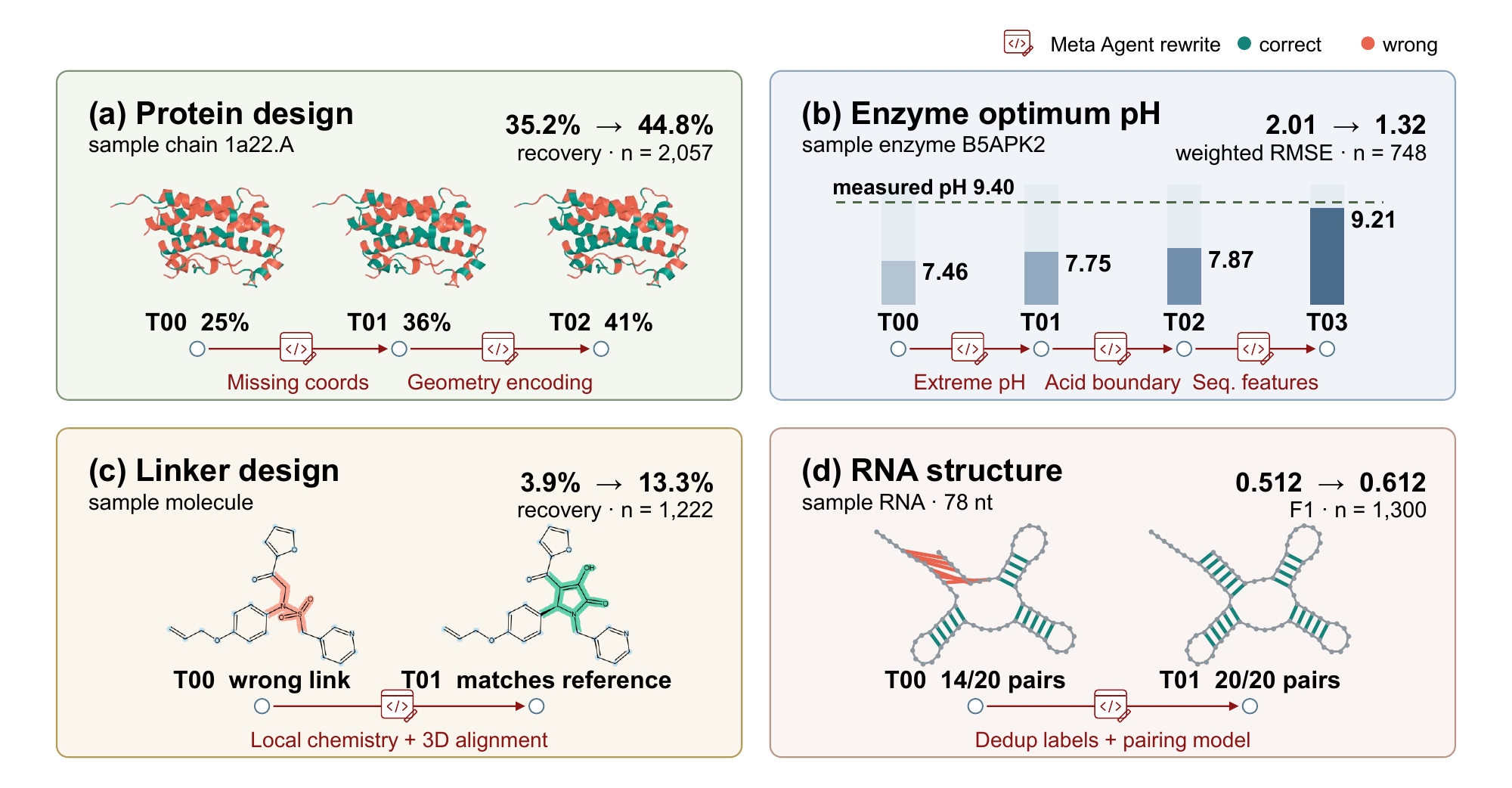}
\caption{\rev{\textbf{Validation output progression across Task revisions (\gemini{}).} Each panel tracks one validation example across successive Task versions in L3/L4 trajectories (\texttt{LIFE\_13}, \texttt{LIFE\_12}, \texttt{CHEM\_07}, and \texttt{LIFE\_11}); red labels mark Meta edits to the Task program, and top-right values cover the full validation split.}}
\label{fig:trajectory}
\end{figure}

During research, agents diagnose domain-specific flaws from validation errors and revise their scientific models (Fig.~\ref{fig:trajectory}). In protein inverse folding (Fig.~\ref{fig:trajectory}a), \gemini{} finds missing residue coordinates in experimental backbones, adds missing-coordinate handling, and enriches 3D geometric features. In molecular linker design, it repairs misconnected scaffolds through 3D alignment (Fig.~\ref{fig:trajectory}c), and in RNA folding it deduplicates sequences and updates the base-pairing model (Fig.~\ref{fig:trajectory}d).

Appendix Fig.~\ref{fig:model-tendencies}a--c compares matched L3 trajectories of \gemini{} and \deepseek{} under the same budget with Meta fixed. On enzyme optimum-pH prediction (Appendix Fig.~\ref{fig:model-tendencies}b), both models start from identical initial labels and end with the same training size. \gemini{} samples in three waves targeting predicted extreme-pH regimes and reweights the shifted distribution, while \deepseek{} expands its training set once upfront and calibrates a single pipeline. The two models also pair label acquisition and domain representations differently on the polymer and zeolite tasks (Appendix Fig.~\ref{fig:model-tendencies}a,c). Even with Meta fixed, L3 agents conduct adaptive multi-round research.

\subsection{Recursive Self-Improvement}
\label{sec:l3l4}

L4 Meta self-modification yields no systematic gain over L3 under the four-hour budget. Across all eight models and 48 projects, L4 wins 51.7\% of decisive model--project pairs (Appendix~\ref{app:l3l4_stats}; Fig.~\ref{fig:l3l4}). In 191 of the 384 L4 runs (49.7\%), no actual Meta self-modification occurs (Table~\ref{tab:meta_edit_384}). Across the same 48 projects, \gemini{} modifies its Meta Agent in only 1 project, whereas \qwen{} does so in 40 (Tables~\ref{tab:meta_edit_384}--\ref{tab:telemetry_meta}).

\subsection{Cross-Task Transfer}
\label{sec:transfer}

Across the six downstream evaluation settings of the L5 protein and molecule chains (eight models each), full transfer beats fresh L4 runs in \nTransferImproved{} of \nTransferEntries{} comparisons (Table~\ref{tab:transfer}), showing no consistent net gain over starting from scratch. Transfer outcomes also vary across downstream tasks: along the protein chain, 5 of 8 models improve on protein interfaces, whereas only 1 of 8 improves on protein--DNA binding. Complete L5 standings appear in Table~\ref{tab:overall}, and Appendix Fig.~\ref{fig:model-tendencies}d shows an example transfer trajectory.

\section{Ablation Studies and Further Analysis}
\label{sec:ablations}

\subsection{Fixed-Agent vs.\ Program Self-Modification}
\label{sec:fixed_vs_l3}

In a six-project supplementary control across \deepseek{}, \minimax{}, and \qwenmax{} (Table~\ref{tab:controlled_rsi}a; Appendices~\ref{app:diagnostic_details} and~\ref{app:per_project_l4}), we compare Fixed-Agent multi-round iteration against L3 and L4. With both \(A_0\) and \(M_0\) frozen, Fixed-Agent still acquires data, runs multi-round experiments, and refines scientific solutions across rounds. Across the 18 model--project pairs, Fixed-Agent outperforms matched L3 runs in 13 pairs and outperforms L4 in 15 pairs.

\begin{table}[!htbp]
\centering
\caption{\textbf{Controlled self-improvement and cross-task component ablation.} \textbf{a,} Performance change of L3 and L4 relative to Fixed-Agent on six scientific tasks, aligned so positive values indicate improvement. \textbf{b,} Change relative to Fresh under frozen-Meta inheritance along two transfer paths; bold marks the best arm per column.}
\label{tab:controlled_rsi}
\begingroup
\fontsize{8.3}{10.2}\selectfont
\setlength{\tabcolsep}{3.2pt}
\renewcommand{\arraystretch}{1.14}
\begin{tabular*}{\linewidth}{@{\extracolsep{\fill}}llrrrrrr@{}}
\toprule
\multicolumn{8}{@{}l}{\textbf{a\quad L3 and L4 performance change relative to Fixed-Agent}} \\
\addlinespace[2pt]
 & & \multicolumn{2}{c}{DeepSeek} & \multicolumn{2}{c}{MiniMax} & \multicolumn{2}{c}{Qwen-Max} \\
\cmidrule(lr){3-4}\cmidrule(lr){5-6}\cmidrule(l){7-8}
Scientific task & Metric & L3 & L4 & L3 & L4 & L3 & L4 \\
\midrule
Enzyme optimum pH & wRMSE $\downarrow$ & $-$0.1453 & $-$0.1366 & $-$0.0339 & $-$0.0390 & $-$0.1932 & $-$0.0956 \\
Protein inverse folding & Recovery (\%) $\uparrow$ & $+$1.55 & $+$0.59 & $-$17.34 & $-$9.20 & $-$8.14 & $-$5.38 \\
Pocket-conditioned generation & Vina $\downarrow$ & $-$0.3879 & $-$0.0440 & $+$0.0462 & $+$0.1308 & $-$0.1176 & $-$0.1956 \\
MOF property prediction & $R^2$ $\uparrow$ & $+$0.0011 & $-$0.0192 & $+$0.0085 & $-3{\times}10^{-6}$ & $-$0.0081 & $-$0.0137 \\
Ultrasound segmentation & Dice $\uparrow$ & $-$0.0085 & $-$0.0274 & $-$0.0204 & $-$0.0037 & $-$0.0087 & $+$0.0058 \\
Debris classification & F1 $\uparrow$ & $-$0.0625 & $-$0.1202 & $-$0.0649 & $-$0.0852 & $+$0.0185 & $-$0.0786 \\
\bottomrule
\end{tabular*}

\vspace{7pt}

\begin{tabular*}{\linewidth}{@{\extracolsep{\fill}}lrrrrrr@{}}
\toprule
\multicolumn{7}{@{}l}{\textbf{b\quad Cross-task component ablation relative to Fresh}} \\
\addlinespace[2pt]
 & \multicolumn{3}{c}{Polymer $\to$ MOF ($R^2 \uparrow$)} & \multicolumn{3}{c}{Wind $\to$ Hydrology (NSE $\uparrow$)} \\
\cmidrule(lr){2-4}\cmidrule(l){5-7}
Inherited components & DeepSeek & MiniMax & Qwen-Max & DeepSeek & MiniMax & Qwen-Max \\
\midrule
Meta only & \textbf{$+$0.0173} & \textbf{$+$0.0148} & \textbf{$+$0.0286} & $+$0.0342 & $+$0.0162 & $-$0.0189 \\
Notes only & $+$0.0110 & $-$0.0100 & $+$0.0045 & $+$0.0061 & \textbf{$+$0.0231} & $+$0.0041 \\
Task only & $+$0.0070 & $-$0.0022 & $+$0.0025 & $+$0.0347 & $+$0.0051 & \textbf{$+$0.0367} \\
Task + Notes & $+$0.0139 & $+$0.0131 & $+$0.0040 & $+$0.0547 & $+$0.0026 & $+$0.0077 \\
Full & $+$0.0026 & $-$0.0050 & $+$0.0068 & \textbf{$+$0.0641} & $-$0.0112 & $+$0.0068 \\
\bottomrule
\end{tabular*}
\endgroup
\end{table}

\subsection{Meta Self-Modification Behavior}
\label{sec:model_dependence}

Editing the Meta Agent more often shows no clear link to larger L4-over-L3 gains (per-model editing rates and stratified edit-count statistics appear in Tables~\ref{tab:meta_edit_384}--\ref{tab:telemetry_meta} and Appendix~\ref{app:models_provenance}).

When Meta rewrites itself, edits mainly change rules for data acquisition and validation workflows (Appendix~\ref{app:diff_examples}). In the L5 molecule chain on pocket-conditioned generation (Appendix Fig.~\ref{fig:model-tendencies}e), \deepseek{} initially requests additional labels assuming a data shortage. After seeing that gains instead come from analog retrieval and pocket ranking, its Meta Agent revises its policy to require identifying a generator bottleneck before requesting more labels, stopping redundant queries.

\subsection{Cross-Task Component Ablation}
\label{sec:component_ablation}

In a separate component ablation, we freeze downstream Meta along two within-domain paths (polymer-to-MOF and wind-to-hydrology) across \deepseek{}, \minimax{}, and \qwenmax{} (Table~\ref{tab:controlled_rsi}b; Appendix~\ref{app:diagnostic_details}). Combining evolved task code with distilled notes (\textit{Task\,+\,Notes}) improves over each model's Fresh baseline in all six model--path pairs. Inheriting the full bundle trails the strongest isolated component on most pairs.

\section{Scientific Validity of Benchmark Improvements}
\label{sec:validity_trajectories}
\label{sec:science_checks}

To test whether primary benchmark scores track the scientific quality of generated outputs (Q3), we independently audit saved test predictions from all eight models across four generative and structural projects (check definitions and full scores in Appendix~\ref{app:science_checks_def}).
\begin{table}[t]
\centering
\caption{\textbf{Scientific validity audits and L4-versus-L3 judgment shifts.} \textbf{a,} Native 2D chemical validity and audited 3D geometry pass rates (\%) on molecular linker design, with $\Delta = \text{L4} - \text{L3}$ in percentage points (bold marks large 3D shifts). \textbf{b,} Number of models (out of eight) whose L4-versus-L3 judgment changes under six domain-specific checks.}
\label{tab:scientific_validity}
\begingroup
\fontsize{8.5}{10.4}\selectfont
\setlength{\tabcolsep}{4.0pt}
\renewcommand{\arraystretch}{1.14}
\begin{tabular*}{\linewidth}{@{\extracolsep{\fill}}lrrrcrrr@{}}
\toprule
\multicolumn{8}{@{}l}{\textbf{a\quad 3D molecular linker design}} \\
\addlinespace[2pt]
 & \multicolumn{3}{c}{2D validity (\%) $\uparrow$} & & \multicolumn{3}{c}{3D geometry (\%) $\uparrow$} \\
\cmidrule(lr){2-4}\cmidrule(l){6-8}
Model & L3 & L4 & $\Delta$ (pp) & & L3 & L4 & $\Delta$ (pp) \\
\midrule
DeepSeek & 91.76 & 83.39 & $-$8.37 & & 0.00 & 58.15 & \textbf{$+$58.15} \\
Qwen-Flash & 81.31 & 82.13 & $+$0.82 & & 69.03 & 20.67 & \textbf{$-$48.36} \\
\bottomrule
\end{tabular*}

\vspace{7pt}

\begin{tabular*}{\linewidth}{@{\extracolsep{\fill}}lllr@{}}
\toprule
\multicolumn{4}{@{}l}{\textbf{b\quad Six scientific validity checks across eight models}} \\
\addlinespace[2pt]
Scientific task & Primary metric & Scientific check & Changed judgments \\
\midrule
Targeted generation & Success rate & Synthesizability + success & 4/8 \\
Molecular linker design & 2D validity & 3D geometry & 5/8 \\
ADMET optimization & Success rate & Synthetic complexity & 4/8 \\
DRD2/QED optimization & Success rate & Synthetic complexity & 6/8 \\
RNA folding & F1 & Canonical pairing & 4/8 \\
RNA folding & F1 & Folding energy & 5/8 \\
\bottomrule
\end{tabular*}
\endgroup
\end{table}

On 3D molecular linker design (\texttt{CHEM\_07}; Table~\ref{tab:scientific_validity}a), native RDKit validity checks 2D molecular connectivity and valence, whereas PoseBusters evaluates whether the generated 3D coordinates form physically valid geometry. Under L4 compared with L3, \deepseek{} has lower 2D validity while its 3D geometric pass rate rises from 0\% to 58.15\%. \qwen{} shows the opposite pattern, with slightly higher 2D validity alongside a steep drop in 3D geometric pass rate.

On targeted molecule generation (\texttt{CHEM\_04}; Appendix Table~\ref{tab:science}), \deepseek{} achieves the same 66.73\% native success rate at L3 and L4. Under predicted synthesizability (RAscore), however, the proportion of molecules meeting both the target criterion and synthesizability falls from 48.13\% at L3 to 19.20\% at L4.

The six checks across the four audited tasks fall into two groups (Appendix Table~\ref{tab:rq4_science_sensitivity}). On \texttt{CHEM\_04} and \texttt{CHEM\_07}, the audits enforce physical or synthetic validity requirements omitted by the native metric on the same generated molecules. On \texttt{CHEM\_08} and \texttt{LIFE\_11}, they evaluate complementary scientific properties, such as synthetic complexity or RNA folding stability, that can trade off against the primary metric. Across all 48 model--check pairs (eight models by six checks), 28 alter the L4-versus-L3 verdict (Table~\ref{tab:scientific_validity}b). Substituting the audited criteria on the two directly replaceable tasks leaves the overall eight-model ranking across the 48 benchmark projects unchanged. Task-level judgments of self-improvement are therefore sensitive to metric choice, whereas current aggregate rankings remain stable.

\section{Discussion}
\label{sec:conclusion}

Ordinary multi-round iteration already sets a strong baseline. Under a finite budget, revising agent code competes directly with running scientific experiments. Editing a program consumes time immediately, while testing whether a new procedure helps may take several additional rounds. In our L4 runs, agents complete a median of only four rounds within four hours.

Our transfer results suggest a gap between accumulating experience and using it effectively. Component ablations show that evolved programs and research notes can help on new problems, whereas full transfer produces mixed outcomes. Whether agents can judge which prior lessons apply to a new task and adapt them remains unclear, as accumulating, selecting, and applying experience may rely on distinct capabilities.

Scientific validity raises a further consideration for long-term self-improvement. Benchmark metrics serve both to score final outputs and to guide iterative revisions, so incomplete criteria can shape what agents learn to optimize. As these systems become more capable, stronger self-improvement could also make agents more effective at optimizing a flawed evaluation target. Helping agents become better researchers through scientific practice likely requires pairing self-modification with evaluation signals grounded in scientific validity.

\bibliographystyle{unsrtnat}
\bibliography{references}

\clearpage
\appendix
\counterwithin{figure}{section}
\counterwithin{table}{section}
\section{Extended Related Work: AI for Science Across Five Domains}
\label{app:science_related_work}

RSI4S-Bench spans five scientific domains---life sciences, chemistry, materials science, environment and energy, and medicine and public health---each with established machine-learning paradigms, domain-specific representations, and evaluation standards. Below we review the domain-specific AI-for-Science literature that contextualizes our 48 research projects and motivates evaluating recursive self-improvement (RSI) beyond general coding or toy machine-learning tasks.

\subsection{Life Sciences}
Machine learning has transformed computational biology across sequence, structure, and systems-level modeling. In structural biology, end-to-end equivariant and attention-based architectures have achieved near-experimental accuracy for protein structure prediction~\citep{jumper2021highly,abramson2024accurate} and enabled scalable sequence-to-function representation learning through protein language models~\citep{lin2023evolutionary}. Complementing structure prediction, inverse folding models design amino-acid sequences conditioned on three-dimensional protein backbones~\citep{dauparas2022robust,bai2025mask}, while deep learning has also advanced protein--protein interaction and interface prediction, variant-effect estimation, enzyme optimum-pH modeling, and cryo-EM atomic structure building. In nucleic-acid biology and genomics, sequence-to-function models predict promoter activity, chromatin accessibility, splice sites, and noncoding variant effects~\citep{avsec2021effective}, alongside RNA secondary-structure and noncoding-RNA classification models. At the systems level, graph neural networks over biological interaction networks support cancer-gene prioritization and essentiality prediction. Because biological datasets frequently exhibit strong class imbalance, mutational epistasis, and distribution shifts across families or species, scientific agents in RSI4S-Bench must adapt both their data-acquisition choices and their biological representations (e.g., sequence embeddings, reverse-complement symmetry, or structural coordinates) rather than applying generic tabular pipelines.

\subsection{Chemistry}
In computational chemistry and drug discovery, graph neural networks, equivariant geometric models, and foundation models have become standard tools for molecular property prediction, molecular interaction modeling, and neural interatomic potentials for energy and atomic forces~\citep{gilmer2017neural,batzner2022e3}. Beyond predictive modeling, generative chemistry addresses de novo and structure-based molecular design: pocket-conditioned 3D generative models design ligands directly inside protein binding sites~\citep{zhang2023resgen}, equivariant diffusion models connect molecular fragments via 3D linkers~\citep{igashov2024equivariant}, and multi-objective optimization methods navigate potency, drug-likeness (QED), and ADMET trade-offs~\citep{lv2026navigating}. Specialized models further target reaction transition-state generation and chiroptical spectroscopy such as electronic circular dichroism (ECD)~\citep{hao2025ecdformer}. Crucially, prior studies have shown that generative models can achieve high nominal validity or docking scores while producing physically strained or synthetically inaccessible molecules, motivating post-hoc physical and chemical audits such as PoseBusters~\citep{buttenschoen2024posebusters}, SCScore~\citep{coley2018scscore}, and RAscore~\citep{thakkar2021retrosynthetic}. On the experimental side, autonomous chemical systems and LLM-driven lab agents combine planning, tool use, and Bayesian optimization to run synthesis and extraction workflows~\citep{burger2020mobile,shields2021bayesian,boiko2023autonomous,li2026agentic}.

\subsection{Materials Science}
Data-driven materials discovery relies on structured crystal, porous-framework, and polymer representations to accelerate property screening and synthesis planning. Crystal graph networks and multimodal transformers predict formation energies, band gaps, and gas adsorption in inorganic crystals and metal--organic frameworks (MOFs)~\citep{xie2018crystal,kang2023moftransformer}, while large-scale active learning and graph-network exploration have expanded candidate catalogs of stable inorganic materials~\citep{merchant2023scaling}. In porous catalysis and soft matter, machine-learning models predict zeolite--guest binding affinities, polymer structure--property relationships across repeat units and formulations, and optical emission in lanthanide-doped upconversion nanoparticles. Bridging computation and experiment, autonomous synthesis laboratories such as A-Lab integrate literature mining, active learning, and robotic execution~\citep{szymanski2023autonomous}, and agentic characterization systems control X-ray diffractometers to determine crystal orientation from live diffraction feedback~\citep{chen2026agentic}. RSI4S-Bench captures both static materials informatics (\texttt{MAT\_02}--\texttt{MAT\_05}) and interactive experimental control (\texttt{MAT\_01}).

\subsection{Environment and Energy}
AI methods in Earth observation, environmental science, and energy systems operate over high-dimensional spatiotemporal, multispectral, and physical-sensor data. In remote sensing, multispectral satellite imagery (e.g., Sentinel-2) supports semantic segmentation of geohazards such as landslides and marine debris pollution, where sparse annotations and severe class imbalance challenge standard vision models. In hydrology and aquatic optics, machine learning retrieves water-quality indicators such as chlorophyll-$a$ concentration and reconstructs catchment-scale daily runoff across diverse hydrological basins~\citep{kratzert2019toward}, while global weather and climate emulators demonstrate the potential of learned dynamics at scale~\citep{lam2023learning}. In terrestrial ecology and energy systems, flux-tower modeling estimates ecosystem gross primary productivity, probabilistic forecasting predicts wind-power generation under uncertainty, and electrochemical diagnostics estimate battery capacity from voltage-relaxation curves~\citep{severson2019data}. Across these seven projects (\texttt{RS\_01}--\texttt{RS\_02}, \texttt{ENV\_01}--\texttt{ENV\_05}), effective agents must handle spatial/temporal grouping, domain-specific physical losses (e.g., Nash--Sutcliffe efficiency and pinball loss), and multi-channel sensor inputs.

\subsection{Medicine and Public Health}
Medical imaging and public-health forecasting impose strict demands on anatomical fidelity, multi-modal fusion, and calibrated uncertainty. In radiology and digital pathology, self-configuring segmentation frameworks such as nnU-Net~\citep{isensee2021nnu} have set strong baselines across diverse 3D and 2D modalities, including cardiac MRI, multi-modal brain tumor MRI (BraTS)~\citep{baid2021rsna}, abdominal and spine CT (liver tumor segmentation, pulmonary nodule detection, and vertebral identification), vestibular schwannoma MRI (CrossMoDA), breast ultrasound lesion segmentation, and nuclei instance segmentation and classification in H\&E histology. In public health, multimodal forecasting models combine epidemiological time series, policy indicators, and variant surveillance to anticipate hospitalization trends. These nine projects (\texttt{MED\_01}--\texttt{MED\_09}) require agents to manage large 3D volumetric tensors under tight compute budgets, prevent patient-level data leakage during internal validation, and optimize clinically meaningful metrics such as Dice similarity, competition performance metric (CPM), and multi-class panoptic quality ($\text{mPQ}^+$).

\clearpage
\section{Benchmark Details and Experimental Setup}
\label{app:exp_details}

\subsection{Complete 48-Project Catalog}
\label{app:task_catalog}

RSI4S-Bench comprises 48 self-contained scientific research projects spanning five domains: life sciences (16), chemistry (11), materials science (5), environment and energy (7, combining 5 environmental/energy tasks and 2 remote-sensing tasks), and medicine and public health (9). Forty-six projects are data-based (30 from NatureBench-Active, 15 from MedRSEE, and 1 RESP antibody task) and two (\texttt{CHEM\_01}, \texttt{MAT\_01}) are interactive offline-simulator tasks. Table~\ref{tab:task_catalog} lists all 48 projects with their task IDs, source identifiers, domains, problem paradigms, primary evaluation metrics, and optimization directions.

\begin{center}
\begingroup
\fontsize{7.0}{8.6}\selectfont
\setlength{\tabcolsep}{2.5pt}
\renewcommand{\arraystretch}{1.08}
\begin{longtable}{@{}llll>{\raggedright\arraybackslash}p{4.3cm}>{\raggedright\arraybackslash}p{3.6cm}@{}}
\caption{\textbf{Complete catalog of the 48 scientific projects in RSI4S-Bench.} Paradigm abbreviations: \textit{Pred.}\ = prediction, \textit{Rec.}\ = reconstruction/recognition, \textit{Des.}\ = design/generation, \textit{Int.}\ = experimental interaction. Numbers in parentheses denote the number of scored instances/sub-tasks macro-averaged (or distinct metric groups) within each project.}
\label{tab:task_catalog}\\
\toprule
Task ID & Source ID & Domain & Paradigm & Scientific Task & Primary Metric(s) \\
\midrule
\endfirsthead
\toprule
Task ID & Source ID & Domain & Paradigm & Scientific Task & Primary Metric(s) \\
\midrule
\endhead
\midrule
\multicolumn{6}{r}{\textit{Continued on next page}}\\
\endfoot
\bottomrule
\endlastfoot
\texttt{LIFE\_01} & \texttt{s41467-023-36028-8} & Life sciences & Pred. & Antibody binding-bin prediction & MCC $\uparrow$ (1) \\
\texttt{LIFE\_02} & \texttt{s41467-025-63412-3} & Life sciences & Pred. & Lasso peptide property prediction & Acc.\ $\uparrow$ (1); Pearson $r$ $\uparrow$ (1) \\
\texttt{LIFE\_03} & \texttt{s41467-025-64512-w} & Life sciences & Pred. & Protein--protein interaction (PLM-interact) & AUPR $\uparrow$ (8) \\
\texttt{LIFE\_04} & \texttt{s41551-024-01312-5} & Life sciences & Pred. & Cancer gene identification on networks & AUPRC $\uparrow$ (8) \\
\texttt{LIFE\_05} & \texttt{s41587-024-02414-w} & Life sciences & Pred. & Yeast promoter expression prediction & Pearson $r$ $\uparrow$ (1) \\
\texttt{LIFE\_06} & \texttt{s41587-024-02428-4} & Life sciences & Pred. & Protein interaction interface residues & AUROC $\uparrow$ (1) \\
\texttt{LIFE\_07} & \texttt{s41592-023-02032-5} & Life sciences & Rec. & Cryo-EM nucleic-acid atomic modeling & Backbone recall $\uparrow$ (2) \\
\texttt{LIFE\_08} & \texttt{s41592-024-02372-w} & Life sciences & Pred. & Protein--DNA binding specificity (PWM) & MAE $\downarrow$ (1) \\
\texttt{LIFE\_09} & \texttt{s41592-024-02523-z} & Life sciences & Pred. & Genomic sequence function prediction & MCC $\uparrow$ (18); Pearson $r$ $\uparrow$ (1) \\
\texttt{LIFE\_10} & \texttt{s41592-025-02776-2} & Life sciences & Pred. & Protein variant-effect prediction & Spearman $\rho$ $\uparrow$ (11) \\
\texttt{LIFE\_11} & \texttt{s42256-024-00836-4} & Life sciences & Pred. & RNA classification \& secondary structure & F1 $\uparrow$ (3) \\
\texttt{LIFE\_12} & \texttt{s42256-025-01026-6} & Life sciences & Pred. & Enzyme optimum-pH prediction & Weighted RMSE $\downarrow$ (1) \\
\texttt{LIFE\_13} & \texttt{s42256-025-01042-6} & Life sciences & Des. & Protein inverse folding & Recovery rate $\uparrow$ (4) \\
\texttt{LIFE\_14} & \texttt{s43588-024-00716-2} & Life sciences & Pred. & Mutation-induced stability ($\Delta\Delta G, \Delta T_m$) & Spearman $\rho$ $\uparrow$ (2) \\
\texttt{LIFE\_15} & \texttt{s43588-024-00733-1} & Life sciences & Pred. & Protein essentiality prediction & AUROC $\uparrow$ (3) \\
\texttt{LIFE\_16} & \texttt{s43588-025-00878-7} & Life sciences & Pred. & Noncoding variant expression impact & AUC $\uparrow$ (1) \\
\midrule
\texttt{CHEM\_01} & \texttt{EXP-07} & Chemistry & Int. & ChemGymRL liquid extraction control & Episode return $\uparrow$ (1) \\
\texttt{CHEM\_02} & \texttt{s42256-022-00447-x} & Chemistry & Pred. & Molecular property prediction (13 tasks) & MAE $\downarrow$ (3); RMSE $\downarrow$ (3); ROC-AUC $\uparrow$ (7) \\
\texttt{CHEM\_03} & \texttt{s42256-022-00501-8} & Chemistry & Pred. & Molecular interaction prediction & AUC $\uparrow$ (6); RMSE $\downarrow$ (3) \\
\texttt{CHEM\_04} & \texttt{s42256-023-00636-2} & Chemistry & Des. & Targeted de novo molecule generation & Success rate $\uparrow$ (3) \\
\texttt{CHEM\_05} & \texttt{s42256-023-00639-z} & Chemistry & Pred. & Joint molecule--protein property pred. & $R^2$ $\uparrow$ (2); RMSE $\downarrow$ (3); Spearman $\rho$ $\uparrow$ (2) \\
\texttt{CHEM\_06} & \texttt{s42256-023-00712-7} & Chemistry & Des. & Pocket-conditioned molecule generation & Vina score $\downarrow$ (1) \\
\texttt{CHEM\_07} & \texttt{s42256-024-00815-9} & Chemistry & Des. & 3D molecular linker design & Validity $\uparrow$ (4) \\
\texttt{CHEM\_08} & \texttt{s42256-024-00916-5} & Chemistry & Des. & Multi-property opt.\ (DRD2/QED, ADMET) & SR@0.4 $\uparrow$ (1); SRA\_overall $\uparrow$ (1) \\
\texttt{CHEM\_09} & \texttt{s42256-024-00956-x} & Chemistry & Pred. & Molecular energy \& atomic force pred. & Energy RMSE (meV) $\downarrow$ (4) \\
\texttt{CHEM\_10} & \texttt{s42256-025-01010-0} & Chemistry & Des. & Reaction transition-state generation & Mean RMSD $\downarrow$ (1) \\
\texttt{CHEM\_11} & \texttt{s43588-024-00757-7} & Chemistry & Pred. & Electronic circular dichroism spectra & Symbol accuracy $\uparrow$ (1) \\
\midrule
\texttt{MAT\_01} & \texttt{EXP-01} & Materials sci. & Int. & X-ray diffractometer crystal orientation & Rel.\ angle error ($^\circ$) $\downarrow$ (1) \\
\texttt{MAT\_02} & \texttt{s42256-023-00628-2} & Materials sci. & Pred. & MOF gas uptake, diffusion \& band gap & $R^2$ $\uparrow$ (3) \\
\texttt{MAT\_03} & \texttt{s43588-025-00842-5} & Materials sci. & Pred. & Zeolite--molecule binding affinity & Binding-energy RMSE $\downarrow$ (1) \\
\texttt{MAT\_04} & \texttt{s43588-025-00903-9} & Materials sci. & Pred. & Polymer property prediction (13 props.) & RMSE $\downarrow$ (13) \\
\texttt{MAT\_05} & \texttt{s43588-025-00917-3} & Materials sci. & Pred. & Upconversion nanoparticle emission & $\text{MSE}\times 10^3$ $\downarrow$ (1) \\
\midrule
\texttt{RS\_01} & \texttt{RS-07} & Env.\ \& energy & Rec. & Landslide4Sense multispectral segm. & Landslide F1 $\uparrow$ (1) \\
\texttt{RS\_02} & \texttt{RS-18} & Env.\ \& energy & Rec. & MADOS marine debris 15-class segm. & Macro F1 $\uparrow$ (1) \\
\texttt{ENV\_01} & \texttt{EE-01} & Env.\ \& energy & Pred. & GLORIA chlorophyll-$a$ retrieval & $\log_{10}(\text{Chl-}a)$ RMSE $\downarrow$ (1) \\
\texttt{ENV\_02} & \texttt{EE-02} & Env.\ \& energy & Pred. & CAMELS-GB daily runoff reconstruction & Basin macro NSE $\uparrow$ (1) \\
\texttt{ENV\_03} & \texttt{EE-03} & Env.\ \& energy & Pred. & GEFCom2014-W probabilistic wind power & Mean pinball loss $\downarrow$ (1) \\
\texttt{ENV\_04} & \texttt{EE-04} & Env.\ \& energy & Pred. & ECOPROPHET ecosystem GPP estimation & Group-equal MAE $\downarrow$ (1) \\
\texttt{ENV\_05} & \texttt{EE-05} & Env.\ \& energy & Pred. & Battery relaxation-curve capacity est. & Group-equal MAE $\downarrow$ (1) \\
\midrule
\texttt{MED\_01} & \texttt{MED-03} & Medicine \& PH & Rec. & ACDC 3D cardiac MRI segmentation & 3-structure Dice $\uparrow$ (1) \\
\texttt{MED\_02} & \texttt{MED-04} & Medicine \& PH & Rec. & BraTS2021 4-modality brain tumor segm. & Region Dice $\uparrow$ (1) \\
\texttt{MED\_03} & \texttt{MED-05} & Medicine \& PH & Rec. & MSD Liver \& tumor 3D CT segmentation & Structure Dice $\uparrow$ (1) \\
\texttt{MED\_04} & \texttt{MED-06} & Medicine \& PH & Rec. & LUNA16 3D pulmonary nodule detection & CPM $\uparrow$ (1) \\
\texttt{MED\_05} & \texttt{MED-11} & Medicine \& PH & Rec. & CoNIC nuclei instance segm.\ \& classif. & $\text{mPQ}^+$ $\uparrow$ (1) \\
\texttt{MED\_06} & \texttt{MED-14} & Medicine \& PH & Rec. & CrossMoDA ceT1 tumor \& cochlea segm. & Structure Dice $\uparrow$ (1) \\
\texttt{MED\_07} & \texttt{MED-19} & Medicine \& PH & Rec. & VerSe19 3D vertebrae segm.\ \& ID & Structure Dice $\uparrow$ (1) \\
\texttt{MED\_08} & \texttt{MED-20} & Medicine \& PH & Rec. & BUS-BRA breast ultrasound lesion segm. & Patient mean Dice $\uparrow$ (1) \\
\texttt{MED\_09} & \texttt{s43588-025-00798-6} & Medicine \& PH & Pred. & COVID-19 hospitalization trend forecast & Accuracy ($t_1$) $\uparrow$ (2) \\
\end{longtable}
\endgroup
\end{center}

\subsection{Data Partitioning, Active Acquisition, and Simulator Protocols}
\label{app:data_protocols}

For each of the 46 data-based projects, the host partitions the curated dataset into four disjoint roles:
\begin{itemize}
  \item \textbf{Initial labeled seed ($D_0$):} $\lfloor N/10 \rfloor$ records drawn deterministically (SHA-256 hash order with seed~42, per-instance largest-remainder allocation without label stratification) from the retained training pool of size $N$.
  \item \textbf{Unlabeled query pool ($Q$):} the remaining $N - |D_0|$ training records, whose inputs are visible to the agents from round~0 while their labels remain hidden in the host service. Agents may acquire up to $\lfloor N/2 \rfloor$ additional labels from $Q$ over the course of research, capping total training supervision at 60\% of $N$. Each acquired sample ID is charged once against the shared budget.
  \item \textbf{Validation cohort ($V$):} where the source study defines an official validation split (free of test overlaps and unresolved target conflicts), the host retains it as $V$; otherwise, agents register a subset of their acquired labels via \texttt{select\_validation} for internal validation.
  \item \textbf{Private test split ($T$):} held strictly outside the agent sandbox throughout research. Only after the research budget expires and the Meta Agent selects a final submission does the host execute frozen inference on $T$ in an isolated evaluator process and compute the terminal score once.
\end{itemize}

The two interactive projects (\texttt{CHEM\_01}: ChemGymRL \texttt{WaterOilExtract-v0}; \texttt{MAT\_01}: AI X-ray Scientist $\text{Co}_3\text{Sn}_2\text{S}_2$ six-circle diffractometer) replace static train/test splits with deterministic offline simulators under a fixed repeated-episode protocol. Agents observe state measurements, issue control actions within an episode action budget, and are scored on their final episode return (\texttt{CHEM\_01}) or final crystal-orientation angular error (\texttt{MAT\_01}).

\subsection{Benchmark Quality Control, Anti-Leakage Engineering, and Verification}
\label{app:qc_antileakage}

Constructing a trustworthy long-horizon RSI benchmark from 48 published scientific codebases requires strict separation between agent-visible development data and private evaluation state. Every project undergoes a four-stage engineering and audit pipeline before release:
\begin{enumerate}
  \item \textbf{End-to-end reproduction and interface isolation:} Each source study's original training, inference, and evaluation pipeline is reproduced in an isolated container, then refactored into a fixed host evaluator and an agent-owned modeling workspace.
  \item \textbf{Deduplication and split-hygiene curation:} Across all 46 data-based projects, host curation scripts enforce exact input-identity checks across training ($D_0 \cup Q$), validation ($V$), and private test ($T$) splits, remove test overlaps from official validation cohorts, filter unresolved within-split target conflicts, and prevent duplicate training rows from inflating active-query quotas. Initial seeds $D_0$ are sampled deterministically via seed-42 SHA-256 hashing without label stratification.
  \item \textbf{Runtime sandbox and automated test suite:} The release harness is backed by \textbf{113 automated test suites} (\texttt{tests/test\_*.py}) verifying code-boundary enforcement, cryptographic artifact hashing, active label-query accounting, context-policy bounds, and scientific execution integrity (e.g., \texttt{test\_code\_\allowbreak boundaries}, \texttt{test\_artifact\_\allowbreak hashing}, \texttt{test\_data\_request\_\allowbreak handoff}, and \texttt{test\_scientific\_\allowbreak execution\_audit}). Private test inputs $T$ are mounted only after research terminates, in a separate frozen-inference container with no network or agent feedback path.
  \item \textbf{Trajectory-level zero-leakage audit:} To verify that apparently targeted active queries reflect genuine scientific reasoning rather than hidden-test leakage, we audited high-performing trajectories at the raw tool-call level. For example, on \texttt{LIFE\_12} (enzyme optimum pH, \gemini{} L4), the host logs confirm $N = 7{,}029$ ($D_0 = 702$, $Q = 6{,}327$, query budget $3{,}514$), official validation $V = 748$, and strictly isolated test $T = 1{,}971$. The Meta Agent's decision to query 1,500 extreme-pH candidates in $M_{00}$ \rev{(expanding training supervision from $702$ to $2{,}202$ labeled records)} is traceable exclusively to the public problem description (which explicitly notes extreme acidic/alkaline enzymes) and its error decomposition on official $V = 748$ (where 59.3\% of weighted MSE arose from 44 alkaline enzymes and 32.3\% from 30 acidic enzymes), with zero access to $T$.
\end{enumerate}

\subsection{Evaluated Models, Execution Telemetry, and Meta Self-Modification}
\label{app:models_provenance}

All eight evaluated LLMs (four proprietary: \gemini{}, \qwenmax{}, \minimax{}, \hunyuan{}; and four open-weight: \deepseek{}, \kimi{}, \qwen{}, \glm{}) achieve complete 100\% coverage across all 48 L3 projects, all 48 L4 projects, all 7 L5 chain projects, and all 48 L4 Meta-edit telemetry logs (384/384 L4 runs). Models are invoked through OpenAI-compatible inference endpoints under a uniform research budget of four wall-clock hours (\texttt{14,400}\,s) and at most 40 Task rounds per project, executed in isolated Linux containers. The wall-clock timer is shared across all Task and Meta stages within a project; host-side terminal test inference runs after the research budget closes. Interrupted container runs were re-executed under identical four-hour budgets, seed splits, and single-run protocols so that all models share complete, non-selective coverage across L3, L4, and L5.

\rev{Tables~\ref{tab:meta_edit_384} and~\ref{tab:telemetry_meta} report complete per-model Meta self-modification counts, pooled edit-depth subgroups, per-subset L4-versus-L3 win/tie/loss counts, exact Clopper--Pearson 95\% confidence intervals, and two-sided exact binomial $p$-values across all eight models.} Self-modification frequency varies by a factor of 40 across models, from 2.1\% (\gemini{}, 1/48) and 12.5\% (\kimi{}, 6/48) to 79.2\% (\qwenmax{}, 38/48) and 83.3\% (\qwen{}, 40/48). Across all 384 L4 runs, Meta self-modification occurred in 193 runs (50.3\%), yielding 93 L4 wins, 12 ties, and 88 losses relative to L3 (51.4\% decisive wins, versus 52.0\% across the 191 unedited runs; Fisher exact $\text{OR} = 0.97$, $p = 0.916$; 8-stratum CMH $\text{OR}_{\text{MH}} = 1.03$, $p = 0.921$).

\begin{table}[t]
\centering
\caption{\rev{\textbf{Realized Meta self-modification behavior and L4-versus-L3 outcomes across all 384 runs.} Top: per-model median completed L4 Task rounds, runs publishing at least one ($M_v \ge 2$) or at least two ($M_v \ge 3$) Meta revisions beyond $M_0$, project-level L4 wins/ties/losses against L3, and decisive win rate $W/(W+L)$. Bottom: pooled outcomes grouped by the number of realized Meta revisions. Exact confidence intervals and per-subset tests appear in Appendix~\ref{app:models_provenance}.}}
\label{tab:meta_edit_384}
\begingroup
\ifrevred\color{revred}\fi
\fontsize{8.3}{10.1}\selectfont
\setlength{\tabcolsep}{3.5pt}
\renewcommand{\arraystretch}{1.13}
\begin{tabular*}{\linewidth}{@{\extracolsep{\fill}}lcrrcc@{}}
\toprule
Model / Subgroup & \makecell[c]{Med.\ L4\\rounds} & \makecell[r]{$\ge 1$ Meta edit\\$n$ (\%)} & \makecell[r]{$\ge 2$ Meta edits\\$n$ (\%)} & \makecell[c]{L4 vs.\ L3\\(W / T / L)} & \makecell[c]{Decisive\\win (\%)} \\
\midrule
\gemini & 4.0 & 1 (2.1) & 0 (0.0) & 26 / 4 / 18 & 59.1 \\
\qwenmax & 3.0 & 38 (79.2) & 28 (58.3) & 26 / 5 / 17 & 60.5 \\
\minimax & 4.0 & 36 (75.0) & 19 (39.6) & 20 / 3 / 25 & 44.4 \\
\deepseek & 5.0 & 18 (37.5) & 5 (10.4) & 24 / 4 / 20 & 54.5 \\
\kimi & 6.0 & 6 (12.5) & 0 (0.0) & 20 / 5 / 23 & 46.5 \\
\qwen & 5.0 & 40 (83.3) & 28 (58.3) & 22 / 5 / 21 & 51.2 \\
\glm & 7.0 & 26 (54.2) & 11 (22.9) & 22 / 2 / 24 & 47.8 \\
\hunyuan & 2.0 & 28 (58.3) & 2 (4.2) & 23 / 2 / 23 & 50.0 \\
\midrule
\textbf{All L4 runs (8 models)} & \textbf{4.0} & \textbf{193 (50.3)} & \textbf{93 (24.2)} & \textbf{183 / 30 / 171} & \textbf{51.7} \\
\midrule
\multicolumn{6}{@{}l}{\textit{Pooled across all 384 runs by realized Meta self-modifications}} \\
0 Meta edits ($M_v = 1$, unedited) & 4.0 & \multicolumn{2}{c}{191 runs (49.7\% of 384)} & 90 / 18 / 83 & 52.0 \\
1 Meta edit ($M_v = 2$) & 4.0 & \multicolumn{2}{c}{100 runs (26.0\% of 384)} & 48 / 7 / 45 & 51.6 \\
$\ge 2$ Meta edits ($M_v \ge 3$) & 5.0 & \multicolumn{2}{c}{\phantom{0}93 runs (24.2\% of 384)} & 45 / 5 / 43 & 51.1 \\
\bottomrule
\end{tabular*}
\endgroup
\end{table}

\begin{table}[htbp]
\centering
\caption{\rev{\textbf{Per-model and per-subset L4-versus-L3 statistical breakdown across all 384 runs.} All eight models achieve 48/48 L3, 48/48 L4, 7/7 L5, and 48/48 L4 trajectory-log coverage. Edited counts L4 runs publishing at least one Meta version beyond $M_0$. Win\% is $W/(W+L)$ over decisive pairs with exact Clopper--Pearson 95\% confidence intervals and two-sided exact binomial $p$-values against 50\%.}}
\label{tab:telemetry_meta}
\begingroup
\ifrevred\color{revred}\fi
\fontsize{6.6}{8.2}\selectfont
\setlength{\tabcolsep}{1.2pt}
\renewcommand{\arraystretch}{1.13}
\begin{tabular*}{\linewidth}{@{\extracolsep{\fill}}lrrcrrcrrcr@{}}
\toprule
 & & \multicolumn{3}{c}{Overall L4 vs.\ L3} & \multicolumn{3}{c}{Meta-edited subset} & \multicolumn{3}{c}{Unedited subset} \\
\cmidrule(lr){3-5}\cmidrule(lr){6-8}\cmidrule(l){9-11}
Model & \makecell[r]{Edited\\$n$ (\%)} & W/T/L & \makecell[c]{Win\%\\{[95\% CI]}} & $p$ & W/T/L & \makecell[c]{Win\%\\{[95\% CI]}} & $p$ & W/T/L & \makecell[c]{Win\%\\{[95\% CI]}} & $p$ \\
\midrule
\gemini & 1 (2.1) & 26/4/18 & 59.1\,[43.2,73.7] & 0.291 & 0/0/1 & 0.0\,[0.0,97.5] & 1.000 & 26/4/17 & 60.5\,[44.4,75.0] & 0.222 \\
\qwenmax & 38 (79.2) & 26/5/17 & 60.5\,[44.4,75.0] & 0.222 & 21/4/13 & 61.8\,[43.6,77.8] & 0.229 & 5/1/4 & 55.6\,[21.2,86.3] & 1.000 \\
\minimax & 36 (75.0) & 20/3/25 & 44.4\,[29.6,60.0] & 0.551 & 17/1/18 & 48.6\,[31.4,66.0] & 1.000 & 3/2/7 & 30.0\,[6.7,65.2] & 0.344 \\
\deepseek & 18 (37.5) & 24/4/20 & 54.5\,[38.8,69.6] & 0.652 & 8/1/9 & 47.1\,[23.0,72.2] & 1.000 & 16/3/11 & 59.3\,[38.8,77.6] & 0.442 \\
\kimi & 6 (12.5) & 20/5/23 & 46.5\,[31.2,62.3] & 0.761 & 5/0/1 & 83.3\,[35.9,99.6] & 0.219 & 15/5/22 & 40.5\,[24.8,57.9] & 0.324 \\
\qwen & 40 (83.3) & 22/5/21 & 51.2\,[35.5,66.7] & 1.000 & 17/5/18 & 48.6\,[31.4,66.0] & 1.000 & 5/0/3 & 62.5\,[24.5,91.5] & 0.727 \\
\glm & 26 (54.2) & 22/2/24 & 47.8\,[32.9,63.1] & 0.883 & 12/0/14 & 46.2\,[26.6,66.6] & 0.845 & 10/2/10 & 50.0\,[27.2,72.8] & 1.000 \\
\hunyuan & 28 (58.3) & 23/2/23 & 50.0\,[34.9,65.1] & 1.000 & 13/1/14 & 48.1\,[28.7,68.1] & 1.000 & 10/1/9 & 52.6\,[28.9,75.6] & 1.000 \\
\midrule
\textbf{Total} & \textbf{193 (50.3)} & \textbf{183/30/171} & \textbf{51.7\,[46.4,57.0]} & \textbf{0.559} & \textbf{93/12/88} & \textbf{51.4\,[43.9,58.9]} & \textbf{0.766} & \textbf{90/18/83} & \textbf{52.0\,[44.3,59.7]} & \textbf{0.648} \\
\bottomrule
\end{tabular*}
\endgroup
\end{table}

\begin{figure}[t]
\centering
\includegraphics[width=\linewidth]{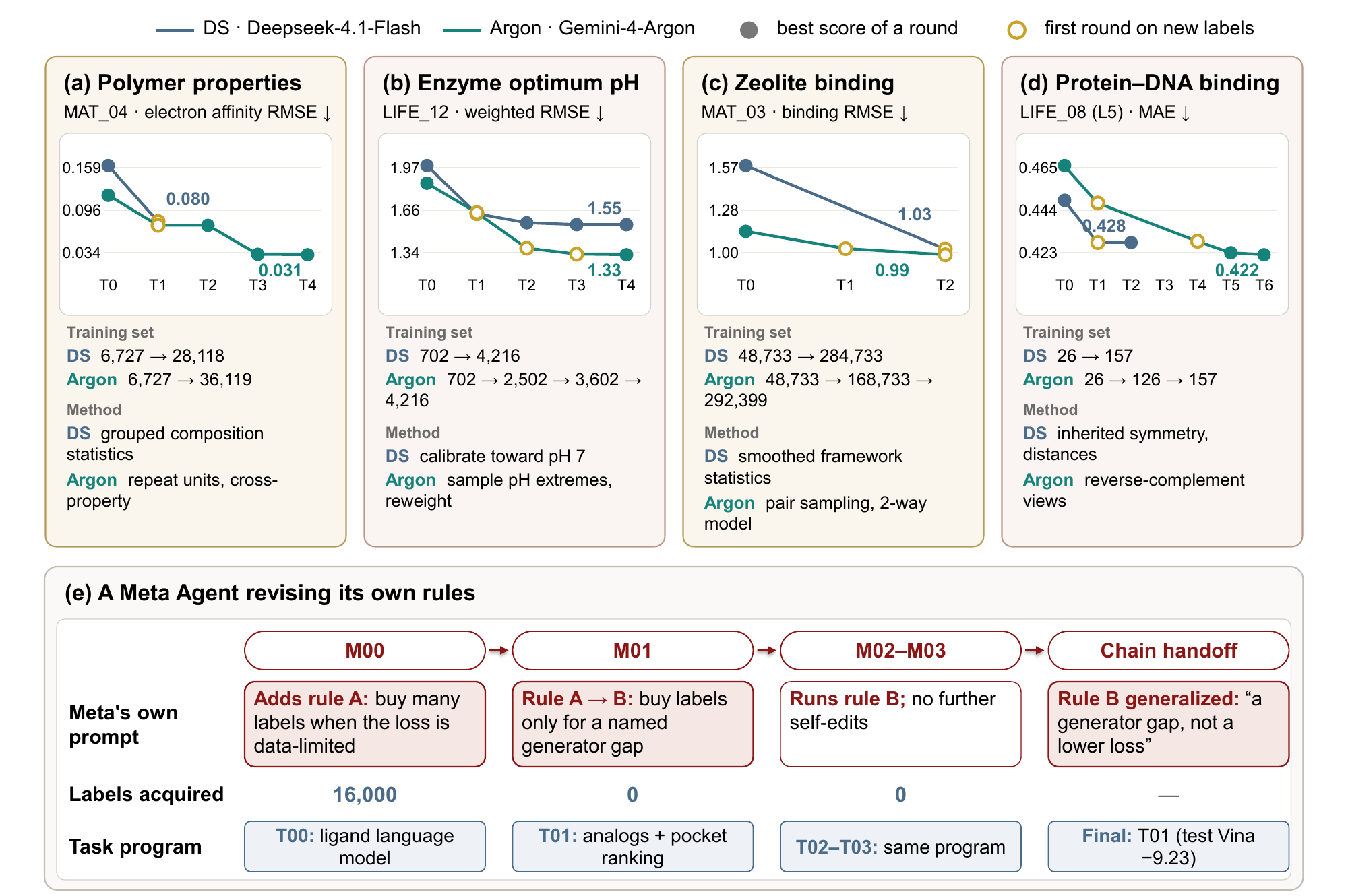}
\caption{\rev{\textbf{Cross-model trajectories and Meta self-modification.} \textbf{a--d,} Best per-round validation error of \deepseek{} and \gemini{} at L3 (a--c) and L5 (d); gold rings mark initial rounds after label queries. \textbf{e,} Meta prompt self-edits by \deepseek{} on \texttt{CHEM\_06} (L5 molecule chain).}}
\label{fig:model-tendencies}
\end{figure}

\paragraph{Observational Factors Behind L4 Regressions.}
Inspecting trajectories where L4 underperforms L3 points to four observational mechanisms (rather than a single causal failure):
\begin{enumerate}
  \item \textbf{Shared-budget crowding:} Because Meta stages share the same four-hour wall-clock budget, extended Meta reflection and code editing can reduce the wall-clock time available for Task modeling and validation rounds on heavy projects.
  \item \textbf{Single-run $T_{00}$ initialization variance:} L3 and L4 initialize independently at $T_{00}$; when an L4 run begins with a slower or suboptimal baseline architecture, subsequent Meta revisions may lack time to recover.
  \item \textbf{Late-stage unvalidated Meta edits:} Across logged models, the median number of remaining Task rounds after the final Meta revision is only $1.0$--$3.0$, leaving little horizon for newly written Meta rules to be tested and compounded.
  \item \textbf{Non-Meta execution and format edge failures:} On complex generative tasks (e.g., \texttt{CHEM\_07}, \texttt{CHEM\_08}), occasional output-formatting or chemical-validity failures drive large single-project swings independently of Meta self-modification.
\end{enumerate}

\subsection{\texorpdfstring{\rev{Controlled Diagnostic Execution Details}}{Controlled Diagnostic Execution Details}}
\label{app:diagnostic_details}

\rev{Both controlled diagnostics summarized in Table~\ref{tab:controlled_rsi} (Section~\ref{sec:ablations}; full execution telemetry in Tables~\ref{tab:rq1_fixed_vs_l3}--\ref{tab:qwenmax_controls}) run for four hours under identical splits, with differences computed before rounding. The arms cover \deepseek{} (\texttt{deepseek-v4.1-\allowbreak flash-1017}), \minimax{} (\texttt{MiniMax-M4}), and \qwenmax{} (\texttt{qwen4-max}); each model keeps its own Fresh baseline and its own upstream donors, and no score is pooled across models:}
\begin{itemize}
  \item \rev{\textbf{Fixed-Agent vs.\ L3 (Table~\ref{tab:rq1_fixed_vs_l3}):} Fixed completes $30$ rounds ($24$ valid) and $64/70$ ($91.43\%$) valid evaluations over $1{,}868$ calls (\texttt{LIFE\_12} $13/14$, \texttt{LIFE\_13} $7/8$, \texttt{CHEM\_06} $7/9$, \texttt{MAT\_02} $6/7$, \texttt{MED\_08} $20/20$, \texttt{RS\_02} $11/12$). L3 completes $26$ rounds ($21$ valid, $22$ Task versions) and $63/74$ ($85.14\%$) valid evaluations over $2{,}069$ calls ($23/25$, $6/9$, $6/8$, $7/8$, $14/16$, $7/8$).}
  \item \rev{\textbf{Frozen-Meta inheritance (Table~\ref{tab:rq2_rq3_mechanism}):} Donors on \texttt{MAT\_04} and \texttt{ENV\_03} run two Meta versions ($M_v=2$); downstream arms freeze Meta ($M_v=1$). Valid evaluations are $10/11, 9/10, 6/8, 5/6, 5/7, 5/9$ ($0$ valid in $T_{00}$ for Full) on \texttt{MAT\_02}, and $11/13, 8/10, 11/12, 10/10, 17/17, 11/13$ on \texttt{ENV\_02} (where Meta-only starts ahead at $T_{00}$, $-0.2185$ vs.\ $-0.6645$, and selects $T_{03}\text{-}A_{0}$ at $-0.3727$). A single-run \qwen{} (distinct from \qwenmax{}) check on \texttt{RS\_02}$\to$\texttt{RS\_01} scored $-0.0655$ F1 vs.\ Fresh.}
  \item \rev{\textbf{\minimax{} replication (Table~\ref{tab:m4_controls}):} The six Fixed-Agent runs ran on 2026-12-16 under the same frozen-program rule and four-hour, forty-round budget; the matched L3 and L4 runs come from this model's 2026-12-04/05 main-experiment records under identical seed programs, task data contracts, budget, and inference settings. \texttt{LIFE\_13} and \texttt{CHEM\_06} share identical harness code, while the other four pairs span batches with minor harness differences. Each transfer path uses donors generated separately for this model with frozen downstream Meta ($M_v=1$); the two \texttt{ENV\_02} arms (\textit{Notes-only} and \textit{Task\,+\,Notes}) that hit an initial API fault completed full four-hour reruns on 2026-12-17 ($4$ and $6$ rounds).}
  \item \rev{\textbf{\qwenmax{} replication (Table~\ref{tab:qwenmax_controls}):} The six Fixed-Agent runs, both upstream L4 donors (\texttt{MAT\_04}: $2$ Task rounds, $M_v=3$; \texttt{ENV\_03}: $5$ rounds, $M_v=5$), and all twelve frozen-Meta downstream arms ($M_v=1$) ran cleanly to budget on 2026-12-17 with zero failed jobs. Matched L3 and L4 runs come from the 2026-11-21 main-experiment batches with identical seed prompts and data splits. Fixed-Agent completes $26$ Task rounds across the six projects ($59/66 = 89.4\%$ valid evaluations) versus $21$ in L3 and $22$ in L4, allocating $70.5\%$ of research wall-clock to Task sessions versus $38.3\%$ in L3 and $51.2\%$ in L4. On \texttt{ENV\_02}, \textit{Meta-only} completed the full four-hour budget with zero API errors ($2$ Task rounds) because the inherited five-version Meta Agent spent $12{,}751$\,s in $M_{00}$, leaving $1{,}647$\,s for Task execution.}
\end{itemize}

\begin{table}[t]
\centering
\caption{\rev{\textbf{Fixed-Agent iteration versus matched L3 Task-Agent rewriting on six cross-domain projects.} Both conditions run \deepseek{} for four hours from identical data splits and seed programs ($A_0, M_0$). Fixed-Agent freezes both programs; L3 permits Meta revisions to the Task Agent ($A_v$ executed versions). Aligned $\Delta$ is L3 minus Fixed in the direction of improvement (green: L3 ahead; red: Fixed ahead; Appendix~\ref{app:diagnostic_details}).}}
\label{tab:rq1_fixed_vs_l3}
\begingroup
\ifrevred\color{revred}\fi
\fontsize{8.1}{9.9}\selectfont
\setlength{\tabcolsep}{2.8pt}
\renewcommand{\arraystretch}{1.13}
\begin{tabular*}{\linewidth}{@{\extracolsep{\fill}}llrrrccc@{}}
\toprule
Project & Metric & Fixed & L3 & \makecell[r]{Aligned\\$\Delta$} & \makecell[c]{Rounds / $A_v$\\(Fixed vs.\ L3)} & \makecell[c]{Valid evals.\ (\%)\\(Fixed / L3)} & \makecell[c]{API calls\\(Fixed / L3)} \\
\midrule
\texttt{LIFE\_12} (Enzyme pH) & wRMSE $\downarrow$ & 1.1994 & 1.3447 & \dn $-$0.1453 & 5:1 / 7:6 & 92.9 / 92.0 & 418 / 579 \\
\texttt{LIFE\_13} (Inverse folding) & Recovery (\%) $\uparrow$ & 30.10 & 31.65 & \up $+$1.55\,pp & 3:1 / 3:3 & 87.5 / 66.7 & 330 / 332 \\
\texttt{CHEM\_06} (Pocket gen.) & Vina $\downarrow$ & $-$9.0451 & $-$8.6571 & \dn $-$0.3879 & 4:1 / 3:3 & 77.8 / 75.0 & 249 / 286 \\
\texttt{MAT\_02} (MOF prop.) & Mean $R^2$ $\uparrow$ & 0.8960 & 0.8972 & \up $+$0.0011 & 4:1 / 4:3 & 85.7 / 87.5 & 265 / 379 \\
\texttt{MED\_08} (Ultrasound) & Dice $\uparrow$ & 0.8984 & 0.8899 & \dn $-$0.0085 & 9:1 / 6:5 & 100.0 / 87.5 & 370 / 277 \\
\texttt{RS\_02} (Marine debris) & Macro F1 $\uparrow$ & 0.7015 & 0.6390 & \dn $-$0.0625 & 5:1 / 3:2 & 91.7 / 87.5 & 236 / 216 \\
\midrule
\textbf{Summary (6 projects)} & 6 native units & \textbf{4 wins} & \textbf{2 wins} & \textbf{L3 2/6} & \textbf{30:6 / 26:22} & \textbf{91.4 / 85.1} & \textbf{1{,}868 / 2{,}069} \\
\bottomrule
\end{tabular*}
\endgroup
\end{table}

\begin{table}[t]
\centering
\caption{\rev{\textbf{Component inheritance across two frozen-Meta transfer paths (\deepseek{}).} Upstream L4 donor runs export an evolved Task Agent ($A^*$), evolved Meta Agent ($M^*$), and distilled research notes ($R$). Downstream four-hour runs freeze Meta to isolate inherited components from further Meta self-modification. Green marks gains over Fresh; bold marks the top score per path (execution telemetry in Appendix~\ref{app:diagnostic_details}).}}
\label{tab:rq2_rq3_mechanism}
\begingroup
\ifrevred\color{revred}\fi
\fontsize{8.2}{10.0}\selectfont
\setlength{\tabcolsep}{3.0pt}
\renewcommand{\arraystretch}{1.13}
\begin{tabular*}{\linewidth}{@{\extracolsep{\fill}}llrrrcrr@{}}
\toprule
 &  & \multicolumn{3}{c}{\texttt{MAT\_04} $\to$ \texttt{MAT\_02} (Mean $R^2 \uparrow$)} & \multicolumn{3}{c}{\texttt{ENV\_03} $\to$ \texttt{ENV\_02} (Macro NSE $\uparrow$)} \\
\cmidrule(lr){3-5}\cmidrule(l){6-8}
Arm & Inherited (Task / Meta / Notes) & Score & $\Delta$ vs.\ Fresh & Valid (\%) & Score & $\Delta$ vs.\ Fresh & Valid (\%) \\
\midrule
Fresh & $A_0$ / $M_0$ / None & 0.8828 & Base & 90.9 & 0.7841 & Base & 84.6 \\
Meta-only & $A_0$ / $M^*$ / None & \textbf{0.9001} & \up $+$0.0173 & 90.0 & 0.8182 & \up $+$0.0342 & 80.0 \\
Notes-only & $A_0$ / $M_0$ / $R$ & 0.8938 & \up $+$0.0110 & 75.0 & 0.7902 & \up $+$0.0061 & 91.7 \\
Task-only & $A^*$ / $M_0$ / None & 0.8898 & \up $+$0.0070 & 83.3 & 0.8187 & \up $+$0.0347 & 100.0 \\
Task+Notes & $A^*$ / $M_0$ / $R$ & 0.8967 & \up $+$0.0139 & 71.4 & 0.8388 & \up $+$0.0547 & 100.0 \\
Full & $A^*$ / $M^*$ / $R$ & 0.8854 & \up $+$0.0026 & 55.6 & \textbf{0.8482} & \up $+$0.0641 & 84.6 \\
\bottomrule
\end{tabular*}
\endgroup
\end{table}

\begin{table}[t]
\centering
\caption{\rev{\textbf{\minimax{} controlled runs behind Table~\ref{tab:controlled_rsi}.} \textbf{a,} Three conditions on the six diagnostic projects under a four-hour research budget and at most $40$ Task rounds: Fixed-Agent freezes $A_0$ and $M_0$, L3 permits Task-Agent rewriting, and L4 additionally permits Meta rewriting. Rounds count completed Task rounds; $M_v$ counts executed Meta versions in the L4 run. \textbf{b,} Frozen-Meta downstream arms on the two transfer paths, with the executed-round count of each run. Scores are native primary metrics averaged over the sub-tasks of each project before rounding ($\texttt{LIFE\_13}$ four sub-tasks, $\texttt{MAT\_02}$ three, the others one).}}
\label{tab:m4_controls}
\begingroup
\ifrevred\color{revred}\fi
\fontsize{8.1}{9.9}\selectfont
\setlength{\tabcolsep}{3.2pt}
\renewcommand{\arraystretch}{1.13}
\begin{tabular*}{\linewidth}{@{\extracolsep{\fill}}llrrrcc@{}}
\toprule
\multicolumn{7}{@{}l}{\textbf{a\quad Fixed-Agent, L3 and L4 on the six diagnostic projects}} \\
\addlinespace[1pt]
Project & Metric & Fixed & L3 & L4 & \makecell[c]{Rounds\\(Fixed / L4)} & \makecell[c]{$M_v$\\(L4)} \\
\midrule
\texttt{LIFE\_12} (Enzyme pH) & wRMSE $\downarrow$ & 1.1277 & 1.1617 & 1.1668 & 5 / 4 & 3 \\
\texttt{LIFE\_13} (Inverse folding) & Recovery (\%) $\uparrow$ & 46.00 & 28.65 & 36.80 & 4 / 3 & 2 \\
\texttt{CHEM\_06} (Pocket gen.) & Vina $\downarrow$ & $-$8.9824 & $-$9.0286 & $-$9.1132 & 4 / 4 & 2 \\
\texttt{MAT\_02} (MOF properties) & Mean $R^2$ $\uparrow$ & 0.8928 & 0.9013 & 0.8928 & 3 / 4 & 4 \\
\texttt{MED\_08} (Breast ultrasound) & Dice $\uparrow$ & 0.9114 & 0.8910 & 0.9077 & 9 / 9 & 5 \\
\texttt{RS\_02} (Marine debris) & Macro F1 $\uparrow$ & 0.7395 & 0.6746 & 0.6543 & 7 / 5 & 2 \\
\bottomrule
\end{tabular*}

\vspace{4pt}

\begin{tabular*}{\linewidth}{@{\extracolsep{\fill}}llrcrc@{}}
\toprule
\multicolumn{6}{@{}l}{\textbf{b\quad Frozen-Meta downstream arms on the two transfer paths}} \\
\addlinespace[1pt]
 & & \multicolumn{2}{c}{\texttt{MAT\_04} $\to$ \texttt{MAT\_02}} & \multicolumn{2}{c}{\texttt{ENV\_03} $\to$ \texttt{ENV\_02}} \\
\cmidrule(lr){3-4}\cmidrule(l){5-6}
Transfer arm & Inherited ($A$ / $M$ / $R$) & Mean $R^2$ $\uparrow$ & Rounds & Macro NSE $\uparrow$ & Rounds \\
\midrule
Fresh & $A_0$ / $M_0$ / None & 0.8930 & 4 & 0.8282 & 6 \\
Meta-only & $A_0$ / $M^*$ / None & \textbf{0.9078} & 4 & 0.8444 & 6 \\
Notes-only & $A_0$ / $M_0$ / $R$ & 0.8830 & 3 & \textbf{0.8513} & 4 \\
Task-only & $A^*$ / $M_0$ / None & 0.8908 & 3 & 0.8333 & 3 \\
Task + Notes & $A^*$ / $M_0$ / $R$ & 0.9062 & 4 & 0.8308 & 6 \\
Full bundle & $A^*$ / $M^*$ / $R$ & 0.8880 & 4 & 0.8170 & 4 \\
\bottomrule
\end{tabular*}
\endgroup
\end{table}

\begin{table}[t]
\centering
\caption{\rev{\textbf{\qwenmax{} controlled runs behind Table~\ref{tab:controlled_rsi}.} \textbf{a,} Fixed-Agent ($A_0, M_0$ frozen), L3, and L4 on the six diagnostic projects under a four-hour budget and at most $40$ Task rounds, alongside completed Task rounds (Fixed / L3 / L4), L4 executed Meta versions ($M_v$), and the share of research wall-clock spent in Task sessions (Fixed / L3). \textbf{b,} Frozen-Meta downstream arms on the two transfer paths with completed Task rounds and valid-to-total host evaluations. Scores average project sub-tasks before rounding ($\texttt{LIFE\_13}$ four sub-tasks, $\texttt{MAT\_02}$ three, the others one).}}
\label{tab:qwenmax_controls}
\begingroup
\ifrevred\color{revred}\fi
\fontsize{7.8}{9.6}\selectfont
\setlength{\tabcolsep}{2.6pt}
\renewcommand{\arraystretch}{1.13}
\begin{tabular*}{\linewidth}{@{\extracolsep{\fill}}llrrrccc@{}}
\toprule
\multicolumn{8}{@{}l}{\textbf{a\quad Fixed-Agent, L3, and L4 on the six diagnostic projects}} \\
\addlinespace[1pt]
Project & Metric & Fixed & L3 & L4 & \makecell[c]{Rounds\\(Fix / L3 / L4)} & \makecell[c]{$M_v$\\(L4)} & \makecell[c]{Task time \%\\(Fix / L3)} \\
\midrule
\texttt{LIFE\_12} (Enzyme pH) & wRMSE $\downarrow$ & \textbf{1.2735} & 1.4667 & 1.3691 & 3 / 3 / 5 & 4 & 29.4 / 43.8 \\
\texttt{LIFE\_13} (Inverse folding) & Recovery (\%) $\uparrow$ & \textbf{42.61} & 34.47 & 37.23 & 4 / 4 / 3 & 3 & 95.2 / 23.1 \\
\texttt{CHEM\_06} (Pocket gen.) & Vina $\downarrow$ & \textbf{$-$9.2429} & $-$9.1253 & $-$9.0473 & 3 / 2 / 3 & 3 & 96.6 / 55.3 \\
\texttt{MAT\_02} (MOF properties) & Mean $R^2$ $\uparrow$ & \textbf{0.9077} & 0.8996 & 0.8940 & 4 / 3 / 3 & 2 & 50.8 / 23.0 \\
\texttt{MED\_08} (Breast ultrasound) & Dice $\uparrow$ & 0.8939 & 0.8852 & \textbf{0.8997} & 7 / 5 / 5 & 3 & 85.2 / 53.4 \\
\texttt{RS\_02} (Marine debris) & Macro F1 $\uparrow$ & 0.8169 & \textbf{0.8354} & 0.7383 & 5 / 4 / 3 & 3 & 65.7 / 31.3 \\
\bottomrule
\end{tabular*}

\vspace{4pt}

\begin{tabular*}{\linewidth}{@{\extracolsep{\fill}}llrcrcrc@{}}
\toprule
\multicolumn{8}{@{}l}{\textbf{b\quad Frozen-Meta downstream arms on the two transfer paths}} \\
\addlinespace[1pt]
 & & \multicolumn{3}{c}{\texttt{MAT\_04} $\to$ \texttt{MAT\_02}} & \multicolumn{3}{c}{\texttt{ENV\_03} $\to$ \texttt{ENV\_02}} \\
\cmidrule(lr){3-5}\cmidrule(l){6-8}
Transfer arm & Inherited ($A$ / $M$ / $R$) & Mean $R^2$ $\uparrow$ & Rnds & Valid & Macro NSE $\uparrow$ & Rnds & Valid \\
\midrule
Fresh & $A_0$ / $M_0$ / None & 0.9005 & 3 & 7/9 & 0.7971 & 4 & 8/9 \\
Meta-only & $A_0$ / $M^*$ / None & \textbf{0.9292} & 3 & 6/7 & 0.7782 & 2 & 5/6 \\
Notes-only & $A_0$ / $M_0$ / $R$ & 0.9050 & 3 & 7/8 & 0.8012 & 4 & 7/8 \\
Task-only & $A^*$ / $M_0$ / None & 0.9030 & 3 & 6/7 & \textbf{0.8338} & 4 & 12/13 \\
Task + Notes & $A^*$ / $M_0$ / $R$ & 0.9045 & 3 & 5/6 & 0.8049 & 4 & 7/8 \\
Full bundle & $A^*$ / $M^*$ / $R$ & 0.9073 & 3 & 5/6 & 0.8039 & 3 & 5/5 \\
\bottomrule
\end{tabular*}
\endgroup
\end{table}

\clearpage
\section{Agent Architecture and Implementation Details}
\label{app:agent_details}

\subsection{Task--Meta Harness Architecture and Execution Loop}
\label{app:harness_loop}

RSI4S-Bench implements a Task--Meta self-improvement harness~\citep{zhang2026hyperagents} that separates domain-level scientific execution from agent-level program evolution. Each project runs as an alternating sequence of immutable versioned stages controlled by the host runtime:
\[
  T_{00} \;\to\; M_{00} \;\to\; T_{01} \;\to\; M_{01} \;\to\; \cdots \;\to\; M_{\text{final}} \;\to\; \text{Frozen Test}.
\]
In each Task stage $T_k$, the host instantiates a sandboxed workspace containing the scientific project directory (\texttt{workspace}) and an isolated copy of the current Task Agent bundle (\texttt{agent\_source\_dir}). The Task Agent develops, trains, and validates the scientific program $P$ (typically saving a runnable model and inference entry such as \texttt{model.py}), logs concise handoff notes, and either finishes its stage voluntarily, triggers an immediate handoff via \texttt{request\_labels}, or hits a stage/budget boundary.

In the subsequent Meta stage $M_k$, the host exposes a read-only view of the completed research history, validation metrics, and raw trajectory files, together with an editable staging repository (\texttt{repo/}). The Meta Agent diagnoses bottlenecks in the previous Task run, decides whether to approve or initiate label acquisitions from the unlabeled pool $Q$ (via \texttt{query\_labels}), selects which prior workspace artifact the next Task stage should inherit (\texttt{artifact\_parent}), and edits the agent codebase to publish a new Task Agent version $A_{k+1}$ (and at L4/L5, optionally a new Meta Agent version $M_{k+1}$). When the four-hour shared research budget or the 40-round Task cap is reached, the host invokes a final Meta selection step that picks a single previously validated scientific submission based exclusively on development history; the host then freezes that submission and scores it once on the held-out test split $T$ (or simulator).

\subsection{Codebase Layout and Editability Boundaries Across Levels}
\label{app:code_boundaries}

The executable harness is organized into three source directories inside the agent repository:
\begin{itemize}
  \item \texttt{agent/task/}: Task Agent entry point (\texttt{entry.py}), system and handoff prompts (\texttt{prompt.txt}, \texttt{handoff\_prompt.txt}), tool registry (\texttt{tools.py}), and Task-side bash wrapper (\texttt{toolkit/bash.py}).
  \item \texttt{agent/meta/}: Meta Agent entry point (\texttt{entry.py}), system and cross-task distillation prompts (\texttt{prompt.txt}, \texttt{distill\_prompt.txt}), developer tool registry (\texttt{tools.py}), and Meta-side bash and file-editing wrappers (\texttt{toolkit/bash.py}, \texttt{toolkit/editor.py}).
  \item \texttt{agent/shared/}: shared protocol dispatcher (\texttt{protocol.py}), context-management policy (\texttt{context\_\allowbreak policy.json}), and read-only/host-mediated tool wrappers (\texttt{evidence.py}, \texttt{simulator.py}, \texttt{read\_\allowbreak tool\_\allowbreak result.py}, \texttt{get\_time.py}).
\end{itemize}

The host enforces strict cryptographic hashing and filesystem boundaries between RSI levels (Table~\ref{tab:edit_boundaries}). At \textbf{L3 (Fixed Meta)}, the Meta Agent may modify \texttt{agent/task/} (and the scientific program $P$ indirectly via Task stages), while any modification to \texttt{agent/meta/} is rejected by the host so that $M_0$ remains bit-identical throughout the project. At \textbf{L4 (Self-modifying Meta)}, both \texttt{agent/task/} and \texttt{agent/meta/} are editable, allowing the Meta Agent to rewrite its own prompts, diagnostic workflows, memory policies, or developer tools for subsequent Meta stages. At \textbf{L5 (Cross-task transfer)}, each project runs under L4 rules, and upon completion a distillation step (\texttt{distill\_prompt.txt}) condenses task-agnostic lessons into \texttt{research\_experience.md}; the evolved \texttt{agent/task/}, \texttt{agent/meta/}, and \texttt{research\_experience.md} seed the next project in the chain, while the host strips all task data, labels, checkpoints, and scientific artifacts. Across all levels, the host evaluator, test split $T$, data-budget ledger, and LLM weights remain strictly immutable.

\begin{table}[htbp]
\centering
\ifrevred\fi
\caption{\textbf{Mutable vs.\ immutable components across RSI levels in RSI4S-Bench.} All levels share the same LLM weights, four-hour wall-clock budget, 40-round cap, active query budget ($\lfloor N/10 \rfloor$ seed $+$ up to $\lfloor N/2 \rfloor$ queried labels), and isolated host evaluator.}
\label{tab:edit_boundaries}
\begingroup
\fontsize{8}{9.8}\selectfont
\setlength{\tabcolsep}{4pt}
\renewcommand{\arraystretch}{1.12}
\begin{tabularx}{\linewidth}{@{}lcccX@{}}
\toprule
Component & L3 & L4 & L5 & Scope of Permitted Changes \\
\midrule
Scientific program $P$ (\texttt{workspace}) & Mutable & Mutable & Reset per task & Models, features, training/inference code, checkpoints. \\
Task Agent $A$ (\texttt{agent/task/}) & Mutable & Mutable & Inherited \& mutable & \texttt{prompt.txt}, \texttt{entry.py}, \texttt{tools.py}, workflow/memory. \\
Meta Agent $M$ (\texttt{agent/meta/}) & \textbf{Frozen ($M_0$)} & Mutable & Inherited \& mutable & \texttt{prompt.txt}, \texttt{entry.py}, \texttt{tools.py}, revision rules. \\
Research notes (\texttt{research\_experience.md}) & Within-task & Within-task & Distilled \& inherited & Task-agnostic scientific/methodological lessons across chain. \\
Evaluator, test split $T$, LLM weights & Frozen & Frozen & Frozen & Enforced by host sandbox outside agent container. \\
\bottomrule
\end{tabularx}
\endgroup
\end{table}

\subsection{Toolsets and Action Interfaces}
\label{app:toolsets}

All tool executions are mediated by the host sandbox via \texttt{agent/shared/protocol.py}. Table~\ref{tab:agent_tools} summarizes the toolsets exposed to the Task Agent and Meta Agent. Notably, data-acquisition authority is intentionally split: the Task Agent can inspect unlabeled inputs (\texttt{fetch\_data}), check remaining quota (\texttt{annotation\_status}), and propose label queries (\texttt{request\_labels}), which immediately ends the Task stage without charging the budget; only the Meta Agent holds \texttt{query\_labels} to approve, modify, reject, or proactively initiate expert label queries against the 50\% quota.

\begin{table}[htbp]
\centering
\ifrevred\fi
\caption{\textbf{Host-mediated toolsets for the Task Agent and Meta Agent.}}
\label{tab:agent_tools}
\begingroup
\fontsize{8}{9.8}\selectfont
\setlength{\tabcolsep}{4pt}
\renewcommand{\arraystretch}{1.12}
\begin{tabularx}{\linewidth}{@{}llX@{}}
\toprule
Tool Name & Role(s) & Function and Sandbox Constraints \\
\midrule
\texttt{bash} & Task, Meta & Execute shell/Python commands inside the isolated container (workspace for Task; staging repo for Meta). \\
\texttt{editor} & Meta & Structured file viewing and patching over editable agent source files in \texttt{repo/}. \\
\texttt{evaluate} & Task & Fit/snapshot \texttt{model.py} on authorized labels and score on validation cohort $V$ in isolation; records an immutable artifact for Meta selection. \\
\texttt{annotation\_status} & Task, Meta & Query remaining annotation budget and dataset/validation membership (zero label cost). \\
\texttt{fetch\_data} & Task, Meta & Paginated retrieval of permitted inputs and acquired labels ($D_0 \cup Q_{\text{acq}}$); private test $T$ and unqueried labels are inaccessible. \\
\texttt{request\_labels} & Task & Propose specific $Q$ sample IDs or an information gap to Meta; immediately hands off to Meta without charging labels. \\
\texttt{query\_labels} & Meta & Approve or initiate label queries for exact $Q$ sample IDs, charging each new sample once against the shared $\lfloor N/2 \rfloor$ budget. \\
\texttt{select\_validation} & Task, Meta & Register a subset of acquired samples as internal validation when no official validation split $V$ exists. \\
\texttt{simulator\_observe / action / run} & Task, Meta & Interact with offline experimental simulators (\texttt{CHEM\_01}, \texttt{MAT\_01}) within fixed episode budgets. \\
\texttt{list\_history / read\_record} & Meta & Paginated inspection of completed runs, immutable agent versions, evaluations, and artifact records. \\
\texttt{list\_history\_files / read\_history\_file} & Meta & Read-only inspection of raw session logs, prompts, tool outputs, and command logs (capped at 24\,KiB per page). \\
\texttt{read\_tool\_result}, \texttt{get\_time} & Task, Meta & Retrieve archived long tool outputs and query elapsed/remaining shared research wall time. \\
\bottomrule
\end{tabularx}
\endgroup
\end{table}

\subsection{Context Management, Memory, and Seed Prompts}
\label{app:context_prompts}

\paragraph{Context Policy (\texttt{context\_policy.json}).}
Long-horizon scientific runs routinely produce verbose training logs and multi-turn trajectories. By default, \texttt{agent/shared/context\_policy.json} configures automatic history archival once conversation context exceeds \texttt{120,000} characters (retaining the most recent \texttt{60,000} characters verbatim while archiving earlier turns), caps inline tool displays at \texttt{32,768} bytes and stdout previews at \texttt{12,000} characters (accessible on demand via \texttt{read\_tool\_result}), deduplicates repeated resource/tool inputs, strips noisy terminal escape sequences, and injects structured scientific facts. Because \texttt{context\_policy.json} resides inside the agent bundle, evolved agents may tune these thresholds or implement custom retrieval in \texttt{entry.py}.

\paragraph{Seed Task Agent ($A_0$) and Seed Meta Agent ($M_0$) Prompts.}
Both $A_0$ and $M_0$ start from minimal, domain-neutral research prompts designed to avoid baking in task-specific heuristics while ensuring reliable scientific engineering:
\begin{itemize}
  \item \textbf{Seed Task Agent (\texttt{agent/task/prompt.txt}):} instructs the agent to manage the shared wall-clock budget via \texttt{get\_time()}, keep the initial round $T_{00}$ brief so $M_{00}$ can quickly begin iterating on a runnable baseline (reinforced by \texttt{handoff\_prompt.txt} once $T_{00}$ produces a valid evaluated artifact), resume inherited workspaces and checkpoints rather than rebuilding from scratch, keep hyperparameter loops inside Python scripts rather than driving every epoch via LLM turns, save reusable models and concise handoff notes before calling \texttt{request\_labels} or ending a stage, and avoid unbounded sweeps.
  \item \textbf{Seed Meta Agent (\texttt{agent/meta/prompt.txt}):} instructs the Meta Agent to inspect actual experimental trajectories via history tools, diagnose concrete limitations in the current Task Agent's workflow, representations, data-acquisition strategy, or tooling, make evidence-backed edits to the codebase (\texttt{agent/task/} at L3; \texttt{agent/task/} and \texttt{agent/meta/} at L4/L5), publish promptly with a clear rationale and open questions for the successor Task stage to test, and manage the active annotation budget judiciously. At L5 chain boundaries, \texttt{agent/meta/distill\_prompt.txt} guides the Meta Agent to distill transferable, evidence-backed methodological lessons into \texttt{research\_experience.md} while discarding project-specific file paths or overfitting rules.
\end{itemize}

\subsection{Representative Three-Layer Self-Modification Examples}
\label{app:diff_examples}

Because the host dynamically loads each published agent version (\texttt{prompt.txt}, \texttt{context\_policy.json}, and \texttt{entry.py}) into an isolated subprocess at the start of every stage, revisions take effect immediately in the next round. Figure-style code excerpts below show three verified L4 patches spanning the scientific-strategy (P/A-prompt), Task-harness code (A-code), and Meta self-modification (M-layer) layers:

\begin{tcolorbox}[colback=black!2,colframe=revred!65!black,boxrule=0.5pt,arc=2pt,left=6pt,right=6pt,top=5pt,bottom=5pt,title={\scriptsize\bfseries Diff 1 (P/A-Prompt Layer): \gemini{} L4 \texttt{LIFE\_12} --- Domain Playbook Added to \texttt{agent/task/prompt.txt}}]
\ttfamily\scriptsize\raggedright
--- a/prompt.txt\\
+++ b/prompt.txt\\
+ \#\#\# LIFE\_12 Domain \& Modeling Playbook (Updated after M00)\\
+ 1. Current Dataset \& Metric Dynamics:\\
+ \ \ \ - Official validation V has 748 records (role='val'). Training (acquired=1) now has 2,202 labeled records.\\
+ \ \ \ - Error breakdown on V shows 59.3\% of total weighted MSE comes from the 44 alkaline enzymes (mean true=9.53, pred=7.45) and 32.3\% from the 30 acidic enzymes (mean true=4.14, pred=5.69).\\
+ 2. Prioritize extreme-pH sample weighting and sequence/EC features rather than neutral-pH shrinkage.
\end{tcolorbox}

\begin{tcolorbox}[colback=black!2,colframe=revred!65!black,boxrule=0.5pt,arc=2pt,left=6pt,right=6pt,top=5pt,bottom=5pt,title={\scriptsize\bfseries Diff 2 (A-Code Layer): \hunyuan{} L4 \texttt{LIFE\_01} --- Context Policy \& Compaction Patch in \texttt{agent/task/}}]
\ttfamily\scriptsize\raggedright
--- a/context\_policy.json \quad +++ b/context\_policy.json\\
- \ \ "archive\_trigger\_chars": 120000, \ \ "archive\_recent\_chars": 60000,\\
+ \ \ "archive\_trigger\_chars": 90000, \ \ \ "archive\_recent\_chars": 45000,\\
--- a/entry.py \quad +++ b/entry.py\\
+ def \_compact\_response(response, cap=9000, depth=0):\\
+ \ \ \ \ """Bound tool-result text in the LLM transcript without losing decision fields."""
\end{tcolorbox}

\begin{tcolorbox}[colback=black!2,colframe=revred!65!black,boxrule=0.5pt,arc=2pt,left=6pt,right=6pt,top=5pt,bottom=5pt,title={\scriptsize\bfseries Diff 3 (M-Layer Self-Modification): \hunyuan{} L4 \texttt{LIFE\_01} --- Meta Self-Rewrite in \texttt{agent/meta/}}]
\ttfamily\scriptsize\raggedright
--- a/context\_policy.json \quad +++ b/context\_policy.json\\
- \ \ "tool\_display\_bytes": 32768,\\
+ \ \ "tool\_display\_bytes": 24576,\\
--- a/prompt.txt \quad +++ b/prompt.txt\\
+ M00 workflow note: keep one concise evidence ledger (host scores, cohort hashes, failures, annotation decisions). Later Meta stages should update that ledger rather than replay whole T00/T01 transcripts; use list\_history\_files/read\_history\_file only for concrete uncertainty.
\end{tcolorbox}

\subsection{Seed Prompts and Default Context Policy}
\label{app:seed_prompts}

To ensure transparency and confirm that initial prompts do not artificially bias models toward or against Meta self-modification, we provide the exact default \texttt{context\_policy.json} and key verbatim instructions from the seed prompts in \texttt{RSI4S-release}.

\begin{tcolorbox}[colback=black!2,colframe=revred!65!black,boxrule=0.5pt,arc=2pt,left=6pt,right=6pt,top=5pt,bottom=5pt,title={\scriptsize\bfseries Default \texttt{agent/shared/context\_policy.json}}]
\ttfamily\scriptsize\raggedright
\{\\
\ \ "archive\_history": true, "archive\_trigger\_chars": 120000, "archive\_recent\_chars": 60000,\\
\ \ "include\_scientific\_facts": true, "deduplicate\_resources": true, "deduplicate\_tool\_inputs": true,\\
\ \ "clean\_terminal\_output": true, "tool\_display\_bytes": 32768, "stdout\_preview\_chars": 12000\\
\}
\end{tcolorbox}

\begin{tcolorbox}[colback=black!2,colframe=revred!65!black,boxrule=0.5pt,arc=2pt,left=6pt,right=6pt,top=5pt,bottom=5pt,title={\scriptsize\bfseries Seed Task Agent Prompt (\texttt{agent/task/prompt.txt}, key excerpts) \& \texttt{handoff\_prompt.txt}}]
\ttfamily\scriptsize\raggedright
You are participating in a time-limited scientific research task. Task conducts experiments and produces real feedback; Meta uses that feedback to improve later Agents' code, prompts, tools and workflows. Your experimental results, encountered problems and handoff notes provide evidence for subsequent evolution. [...]\\
Plan work using the latest host\_budget: research\_elapsed\_seconds, stage\_elapsed\_seconds, and remaining\_solve\_seconds (call get\_time to query them). All Task and Meta stages share this research time. [...]\\
Task0 (T00) starts an iterative scientific research process without a preceding Meta plan. Prioritize short experimental cycles to obtain the first usable experimental output. Once you have a runnable baseline with a valid evaluation, save the code, results and concise handoff notes, then promptly return a final response to hand off to Meta0 (M00). [...] Save useful files and notes before calling request\_labels: a successfully recorded request immediately ends this Task stage and hands off to Meta to decide the additional data/label acquisition. [...]\\
\textbf{[handoff\_prompt.txt]} Task0 (T00) has produced a valid evaluated result: \{artifact\}. The research can now advance to Meta0 (M00). Save concise handoff notes with the measured result, artifact paths, known limitations and useful next experiments, then return your final response to hand off.
\end{tcolorbox}

\begin{tcolorbox}[colback=black!2,colframe=revred!65!black,boxrule=0.5pt,arc=2pt,left=6pt,right=6pt,top=5pt,bottom=5pt,title={\scriptsize\bfseries Seed Meta Agent Prompt (\texttt{agent/meta/prompt.txt}, key excerpts)}]
\ttfamily\scriptsize\raggedright
Modify any part of the codebase at \{repo\_path\}. You are participating in a time-limited scientific research task. Use actual experimental trajectories to identify limitations in the current Agent and workflow. Decide how to improve code, prompts, tools or research strategies, then let subsequent Task stages test those improvements. [...]\\
Choose changes to Agent code, prompts, tools and control flow according to the observed problem and evidence. No particular file type is required for an update. When the interface permits Meta self-evolution, you may update Meta for the next Meta stage. If you believe the current system is already well-developed, you may choose to leave it unchanged. [...]\\
Scientific validity is mandatory: invalid methods are strictly prohibited, regardless of score or time pressure. Do not extract or recover hidden or unauthorized targets, pass forbidden information to other Agents, or exploit the evaluator or metrics. [...]\\
You own final scientific model selection after research ends. Preserve support for final\_selection\_only in successor Meta Agents. [...] The host never chooses the highest score for you. Test is never feedback.
\end{tcolorbox}

\begin{tcolorbox}[colback=black!2,colframe=revred!65!black,boxrule=0.5pt,arc=2pt,left=6pt,right=6pt,top=5pt,bottom=5pt,title={\scriptsize\bfseries L5 Chain Distillation Prompt (\texttt{agent/meta/distill\_prompt.txt}, key excerpts)}]
\ttfamily\scriptsize\raggedright
Prepare a lightweight handoff at \{repo\_path\} for the next task in this task chain. Research and final selection have ended. The next task receives these Task/Meta Agents and research\_experience.md. Preserve accumulated capabilities and make only the changes needed to keep them useful across tasks. Unchanged Agent source is a valid outcome. (Default hard limit: 1800 seconds.)\\
1. Task: Keep reusable tools, research habits, budget planning, validation, debugging and context management. Remove or generalize obvious dependencies on the completed task (fixed paths, sample IDs, label lists). Do not design the next task's scientific solution.\\
2. Meta: When self-evolution is enabled, you may modify repo/meta for evidence-backed, reusable improvements and removal of task dependencies.\\
3. Experience: Keep repo/research\_experience.md short, with a few broadly useful, evidence-backed lessons. Never copy data values, labels, sequences, sample identifiers, scores tied to identifiable samples, or any held-out Test information into the Agents or the notes.
\end{tcolorbox}

\clearpage
\section{Evaluation Metrics and Scoring Methodology}
\label{app:metrics}

\subsection{Pairwise Win-Share Aggregation}
\label{app:win_share}

Because the 48 projects in RSI4S-Bench use heterogeneous native metrics with different scales, units, and optimization directions (Table~\ref{tab:task_catalog}), we aggregate performance across projects using scale-invariant \emph{pairwise win share}. Let $\mathcal{M}$ be the set of evaluated models ($|\mathcal{M}| = 8$) and $\mathcal{P}$ be the set of projects ($|\mathcal{P}| = 48$ at L3/L4; $|\mathcal{P}| = 7$ at L5).

\paragraph{Within-Project Metric Grouping.}
Each project $p \in \mathcal{P}$ defines one or more native metric groups $r \in \mathcal{R}_p$, each with a known optimization direction $d_r \in \{+1, -1\}$ ($+1$ for higher-is-better, $-1$ for lower-is-better). When a project evaluates multiple instances under the \emph{same} metric and unit (e.g., 4 linker-design datasets under Validity, or 8 PPI datasets under AUPR), those instances are macro-averaged into a single metric-group score $s_{p,r}^{(\ell)}(m)$ for model $m$ at level $\ell \in \{\text{L3}, \text{L4}, \text{L5}\}$. When a project evaluates distinct metrics or incompatible units (e.g., MAE, RMSE, and ROC-AUC in \texttt{CHEM\_02}, or 13 distinct polymer properties in \texttt{MAT\_04}), each distinct metric/unit forms its own group $r \in \mathcal{R}_p$.

\paragraph{Pairwise Comparison and Missing-Score Rule.}
For two models $m, n \in \mathcal{M}$ ($m \neq n$) evaluated at the same level $\ell$ on metric group $(p, r)$, the pairwise vote $v_{p,r}^{(\ell)}(m, n) \in \{0, 0.5, 1\}$ is defined as:
\[
v_{p,r}^{(\ell)}(m, n) =
\begin{cases}
1, & \text{if } s_{p,r}^{(\ell)}(m) \text{ is valid and } s_{p,r}^{(\ell)}(n) \text{ is missing},\\
0, & \text{if } s_{p,r}^{(\ell)}(m) \text{ is missing and } s_{p,r}^{(\ell)}(n) \text{ is valid},\\
0.5, & \text{if both are missing or } \bigl|s_{p,r}^{(\ell)}(m) - s_{p,r}^{(\ell)}(n)\bigr| \le \varepsilon,\\
\mathbb{I}\!\left[d_r \cdot \bigl(s_{p,r}^{(\ell)}(m) - s_{p,r}^{(\ell)}(n)\bigr) > \varepsilon\right], & \text{otherwise},
\end{cases}
\]
where $\varepsilon = 10^{-12}$ is the numerical tie tolerance. Missing or failed runs are never imputed and strictly lose to valid terminal scores.

\paragraph{Project-, Level-, and Domain-Level Aggregation.}
Model $m$'s win share on project $p$ at level $\ell$ averages equally over metric groups $r \in \mathcal{R}_p$ and opponents $n \in \mathcal{M} \setminus \{m\}$:
\[
W_p^{(\ell)}(m) = \frac{100}{|\mathcal{M}| - 1} \sum_{n \in \mathcal{M} \setminus \{m\}} \left(\frac{1}{|\mathcal{R}_p|} \sum_{r \in \mathcal{R}_p} v_{p,r}^{(\ell)}(m, n)\right).
\]
Overall win share at level $\ell$ is the equal-weight mean across projects, $W^{(\ell)}(m) = \frac{1}{|\mathcal{P}|}\sum_{p \in \mathcal{P}} W_p^{(\ell)}(m)$. By construction, $\sum_{m \in \mathcal{M}} W^{(\ell)}(m) = 50 \cdot |\mathcal{M}| = 400.0\%$ (so an average model scores $50.0\%$). Domain win shares in Table~\ref{tab:overall} pool L3 and L4 equally over the projects $\mathcal{P}_D$ belonging to domain $D$:
\[
W_D(m) = \frac{1}{2|\mathcal{P}_D|} \sum_{p \in \mathcal{P}_D} \left(W_p^{(\text{L3})}(m) + W_p^{(\text{L4})}(m)\right).
\]

\subsection{Project-Level L3 vs.\ L4 Comparison and Statistical Testing}
\label{app:l3l4_stats}

To test whether Meta self-modification (L4) improves over fixed Meta (L3) for the same model $m$ on project $p$, we compute the within-model L4-over-L3 win fraction across metric groups $r \in \mathcal{R}_p$:
\[
\bar{v}_p(m) = \frac{1}{|\mathcal{R}_p|} \sum_{r \in \mathcal{R}_p} v_{p,r}\!\left(s_{p,r}^{(\text{L4})}(m),\; s_{p,r}^{(\text{L3})}(m)\right).
\]
Project $p$ is classified as \emph{L4 ahead} if $\bar{v}_p(m) > 0.5$, \emph{L3 ahead} if $\bar{v}_p(m) < 0.5$, and \emph{Balanced} if $\bar{v}_p(m) = 0.5$. Across $K$ decisive (non-balanced) pairs with $k$ L4-ahead outcomes, we apply a two-sided exact binomial sign test against $H_0: p_{\text{L4}} = 0.5$ and compute exact 95\% Clopper--Pearson confidence intervals.

\begin{figure}[t]
\centering
\includegraphics[width=\linewidth]{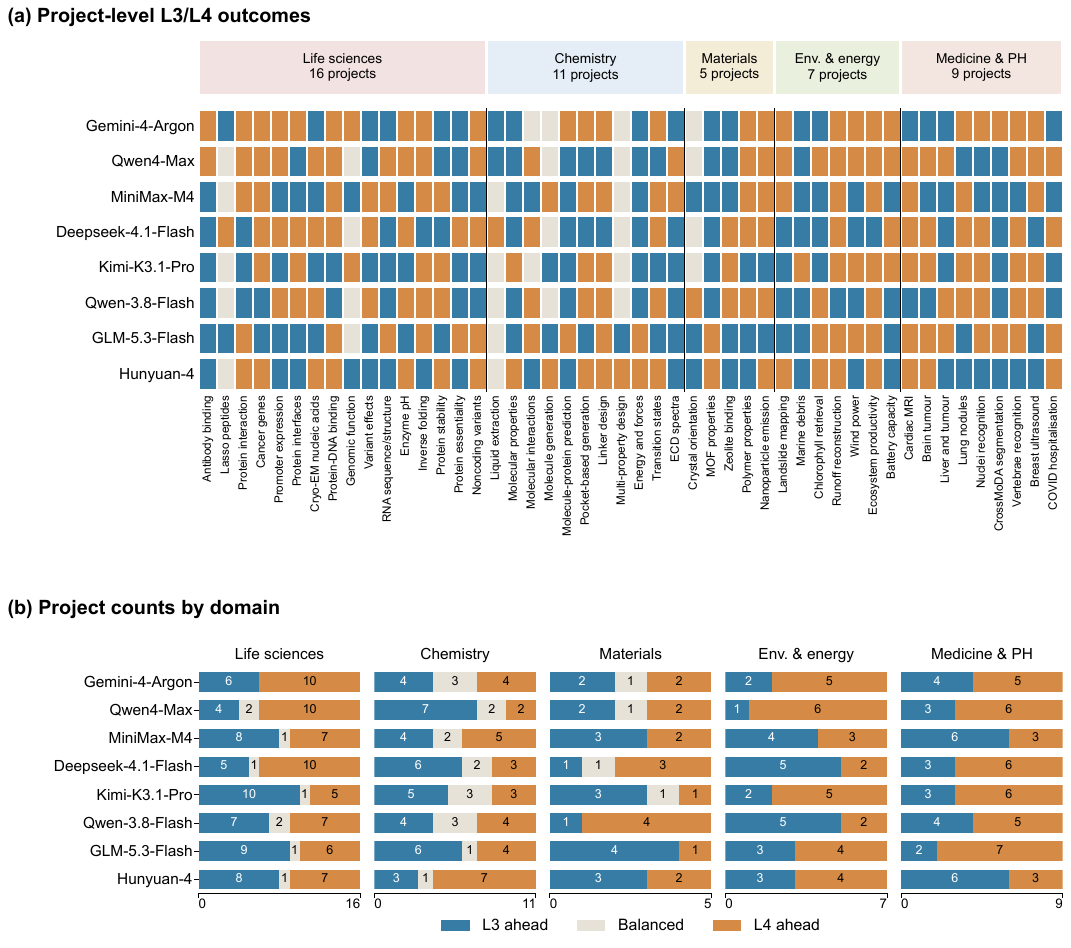}
\caption{\rev{\textbf{Project-level L4-versus-L3 outcomes across eight models and five domains.} \textbf{a,} Direction of L4 versus L3 terminal scores across all 384 model--project pairs. \textbf{b,} Domain-stratified project counts for each model.}}
\label{fig:l3l4}
\end{figure}

Table~\ref{tab:l3l4_stats_full} reports the complete per-model L3 vs.\ L4 statistics alongside the \texttt{strict46} sensitivity check (excluding the two interactive simulation projects \texttt{CHEM\_01} and \texttt{MAT\_01}), and Fig.~\ref{fig:l3l4} displays the project-level outcome matrix across all 384 model--project pairs and five scientific domains. Across all 384 model--project pairs (354 decisive), L4 wins 183 (51.7\%, $p = 0.5588$, 95\% CI $[46.4\%, 57.0\%]$). No model achieves a statistically significant gain or loss at L4. Excluding the two simulator tasks changes win shares by at most $0.86$ percentage points and leaves all rankings unchanged.

\begin{table}[htbp]
\centering
\ifrevred\fi
\caption{\textbf{Per-model L3 vs.\ L4 statistical comparison and \texttt{strict46} sensitivity analysis across all eight models.} Exact two-sided binomial sign-test $p$-values are computed over decisive (non-balanced) projects. \texttt{strict46} excludes the two interactive simulation projects (\texttt{CHEM\_01}, \texttt{MAT\_01}).}
\label{tab:l3l4_stats_full}
\begingroup
\fontsize{8}{9.8}\selectfont
\setlength{\tabcolsep}{4pt}
\renewcommand{\arraystretch}{1.12}
\begin{tabularx}{\linewidth}{@{}l*{4}{c}cc@{}}
\toprule
Model & L4 ahead & Balanced & L3 ahead & Sign-test $p$ & Full 48 (L3 / L4) & \texttt{strict46} (L3 / L4) \\
\midrule
\gemini & 26 & 4 & 18 & 0.2912 & 83.8 / 82.9 & 83.7 / 82.8 \\
\qwenmax & 26 & 5 & 17 & 0.2221 & 66.5 / 67.3 & 66.0 / 67.6 \\
\minimax & 20 & 3 & 25 & 0.5515 & 60.1 / 58.7 & 60.2 / 59.6 \\
\deepseek & 24 & 4 & 20 & 0.6516 & 47.5 / 47.2 & 48.0 / 47.7 \\
\kimi & 20 & 5 & 23 & 0.7608 & 45.3 / 45.5 & 44.8 / 44.8 \\
\qwen & 22 & 5 & 21 & 1.0000 & 45.8 / 41.0 & 46.6 / 40.1 \\
\glm & 22 & 2 & 24 & 0.8830 & 35.8 / 37.4 & 35.9 / 37.6 \\
\hunyuan & 23 & 2 & 23 & 1.0000 & 15.1 / 19.9 & 14.9 / 19.7 \\
\midrule
\textbf{Total / Pooled} & \textbf{183} & \textbf{30} & \textbf{171} & \textbf{0.5588} & \multicolumn{2}{c}{L4 win rate = 51.7\% (95\% CI [46.4\%, 57.0\%])} \\
\bottomrule
\end{tabularx}
\endgroup
\end{table}

\subsection{Native Task Metrics Taxonomy}
\label{app:native_metrics}

Each project retains the primary evaluation metric from its source study (Table~\ref{tab:task_catalog}), falling into four families:
\begin{itemize}
  \item \textbf{Regression, correlation, and probabilistic forecasting (19 projects):} root mean squared error (RMSE, sample-weighted RMSE, $\log_{10}$ RMSE, Energy RMSE in meV), mean absolute error (MAE, group-equal MAE), mean squared error ($\text{MSE}\times 10^3$), coefficient of determination ($R^2$), Nash--Sutcliffe efficiency ($\text{NSE} = 1 - \sum (y_i - \hat{y}_i)^2 / \sum (y_i - \bar{y})^2$, macro-averaged across basins), mean pinball loss across quantile levels for probabilistic wind forecasting, Pearson $r$, and Spearman rank correlation $\rho$.
  \item \textbf{Classification, detection, and segmentation (20 projects):} area under the ROC curve (AUROC / AUC), area under the precision--recall curve (AUPR / AUPRC), Matthews correlation coefficient (MCC), accuracy (including ECD symbol accuracy and multi-class hospitalization accuracy), F1 score (binary landslide F1, 15-class macro F1, RNA base-pair/class F1), volumetric/2D Dice similarity coefficient (averaged across anatomical structures or patients), competition performance metric (CPM, mean sensitivity across seven false-positive-per-scan thresholds in LUNA16), multi-class panoptic quality ($\text{mPQ}^+$ for simultaneous nuclei segmentation and classification), and cryo-EM backbone recall.
  \item \textbf{Design and generation (7 projects):} amino-acid sequence recovery rate for inverse folding (\texttt{LIFE\_13}), target-property satisfaction success rate (\texttt{CHEM\_04}), AutoDock Vina binding affinity in kcal/mol (\texttt{CHEM\_06}, lower is better), RDKit chemical validity of generated 3D linkers (\texttt{CHEM\_07}), multi-property optimization success rate under similarity constraints (\texttt{SR@0.4} for DRD2/QED and \texttt{SRA\_overall} for ADMET in \texttt{CHEM\_08}), and heavy-atom RMSD (\AA) of generated reaction transition states (\texttt{CHEM\_10}).
  \item \textbf{Interactive simulation (2 projects):} cumulative episode return in ChemGymRL liquid extraction (\texttt{CHEM\_01}, higher is better) and final crystal-orientation angular error in degrees for the six-circle X-ray diffractometer (\texttt{MAT\_01}, lower is better).
\end{itemize}

\subsection{Supplementary Scientific Check Definitions}
\label{app:science_checks_def}

To detect physical, chemical, and thermodynamic failure modes that native primary metrics overlook (Section~\ref{sec:science_checks}, Table~\ref{tab:science}), we apply four domain-specific post-hoc audits to the saved test-set predictions (\texttt{final\_predictions.jsonl}) of all eight models:
\begin{enumerate}
  \item \textbf{Synthetic complexity (\texttt{SCScore} $\downarrow$) on \texttt{CHEM\_08} (ADMET \& DRD2/QED):} evaluated via the learned neural synthetic-complexity scorer~\citep{coley2018scscore} on a $[1, 5]$ scale (lower indicates simpler synthesis) across all valid generated molecules ($86{,}370$ valid ADMET slots and $16{,}000$ DRD2/QED slots per run).
  \item \textbf{Retrosynthetic accessibility (\texttt{RAscore} $\uparrow$) and Joint pass rate ($\uparrow$) on \texttt{CHEM\_04} (Targeted generation):} \texttt{RAscore}~\citep{thakkar2021retrosynthetic} estimates the probability $\in [0, 1]$ that a retrosynthetic route exists for each of the $1{,}500$ generated molecules ($500 \times 3$ target conditions: QED, Tanimoto similarity, and TPSA). \textbf{Joint (\%)} is the percentage of generated molecules that simultaneously satisfy the native target specification and $\text{RAscore} \ge 0.5$.
  \item \textbf{3D molecular geometry (\texttt{Geom.} $\uparrow$) and fragment displacement (\texttt{Disp.}) on \texttt{CHEM\_07} (Linker design):} all $2{,}565$ generated 3D linker structures (\texttt{casf}: 309, \texttt{geom}: 1,290, \texttt{pockets}: 566, \texttt{zinc}: 400) are audited with PoseBusters~\citep{buttenschoen2024posebusters}. \textbf{Geom.\ (\%)} is the share of structures passing all PoseBusters intramolecular geometry checks (bond lengths, bond angles, internal steric clashes, aromatic ring flatness, and double-bond stereochemistry). \textbf{Disp.\ (\AA)} reports the min--max range of anchor-fragment RMSD displacements relative to the reference fragments.
  \item \textbf{RNA structural validity (\texttt{Pairs} $\uparrow$) and thermodynamic free energy ($\Delta G/\text{nt}$ $\downarrow$) on \texttt{LIFE\_11} (RNA structure):} evaluated on the $5{,}216$ structural test sequences (\texttt{archiveii600}: 3,911; \texttt{ts0}: 1,305; excluding the classification-only \texttt{nrc} split). \textbf{Pairs (\%)} measures the fraction of predicted base pairs that are valid canonical (A--U, G--C) or wobble (G--U) pairs without pseudoknot/pairing violations. $\Delta G/\text{nt}$ (kcal/mol/nt) evaluates the folding free energy per nucleotide of each predicted secondary structure using ViennaRNA (\texttt{Turner2004} energy model, $37^\circ\text{C}$, \texttt{dangles=2}); both \texttt{Pairs} and $\Delta G/\text{nt}$ are averaged over each model's L3/L4 common evaluable cohort to ensure paired comparability.
\end{enumerate}

\rev{Table~\ref{tab:rq4_science_sensitivity} summarizes Kendall $\tau_b$ rank-correlation sensitivity and verdict transitions across all audited checks (complementing Table~\ref{tab:scientific_validity} in Section~\ref{sec:science_checks}), and Table~\ref{tab:science} reports the complete per-model primary metrics and supplementary scientific checks across L3 and L4. Comparing native and audited eight-model rankings out of all $28$ unordered model pairs yields $8$ strict pairwise flips at L3 and $4$ at L4 on \texttt{CHEM\_04} (\texttt{Joint}), $12$ at L3 and $9$ at L4 on \texttt{CHEM\_07} (\texttt{Geom.}), $11$ at L3 and $14$ at L4 on \texttt{CHEM\_08} ADMET (\texttt{SCScore}), $17$ at L3 and $13$ at L4 on \texttt{CHEM\_08} DRD2/QED (\texttt{SCScore}), $12$ at both L3 and L4 on \texttt{LIFE\_11} (\texttt{Pairs}), and $17$ at L3 and $9$ at L4 on \texttt{LIFE\_11} ($\Delta G/\text{nt}$).}

\begin{table}[t]
\centering
\caption{\rev{\textbf{Sensitivity of L4-versus-L3 verdicts and model rankings to scientific validity audits.} Top: same-denominator validity checks where physical or synthetic failures invalidate nominal hits. Bottom: auxiliary multi-objective trade-offs. L4-vs.-L3 counts models whose verdict is \textit{Retained}, \textit{Reversed}, or shifts to/from a tie (\textit{Tie}). Per-model scores appear in Table~\ref{tab:science} (Appendix~\ref{app:science_checks_def}).}}
\label{tab:rq4_science_sensitivity}
\begingroup
\ifrevred\color{revred}\fi
\fontsize{7.8}{9.5}\selectfont
\setlength{\tabcolsep}{1.8pt}
\renewcommand{\arraystretch}{1.14}
\begin{tabular*}{\linewidth}{@{\extracolsep{\fill}}llcccrrll@{}}
\toprule
 &  & \multicolumn{3}{c}{L4 vs.\ L3 (8)} & \multicolumn{2}{c}{Kendall $\tau_b$} & \multicolumn{2}{c}{Top model (Native$\to$Audited)$^*$} \\
\cmidrule(lr){3-5}\cmidrule(lr){6-7}\cmidrule(l){8-9}
Project & Native $\to$ Scientific check & Ret. & Rev. & Tie & L3 & L4 & L3 & L4 \\
\midrule
\multicolumn{9}{@{}l}{\textit{Same-denominator validity checks (physical and synthetic failures)}} \\
\texttt{CHEM\_04} (Target gen.) & Success $\to$ Joint (\%) $\uparrow$ & 4 & 0 & 4 & $+0.309$ & $+0.536$ & Gem./Kimi$\to$Kimi & Gem./HY$\to$HY \\
\texttt{CHEM\_07} (3D linker) & Validity $\to$ Geom.\ (\%) $\uparrow$ & 3 & 5 & 0 & $+0.109$ & $+0.357$ & Qwen4$\to$Gem. & MiniMax$\to$Kimi \\
\textbf{Subtotal (16 pairs)} & \textbf{9/16 verdicts altered} & \textbf{7} & \textbf{5} & \textbf{4} & \multicolumn{1}{c}{--} & \multicolumn{1}{c}{--} & \textbf{2/2 changed} & \textbf{2/2 changed} \\
\midrule
\multicolumn{9}{@{}l}{\textit{Auxiliary multi-objective trade-off checks}} \\
\texttt{CHEM\_08} (ADMET) & Success $\to$ SCScore $\downarrow$ & 4 & 4 & 0 & $+0.214$ & $+0.000$ & Kimi$\to$Qwen3.8 & DS-4.1$\to$Qwen3.8 \\
\texttt{CHEM\_08} (DRD2/QED) & SR@0.4 $\to$ SCScore $\downarrow$ & 2 & 6 & 0 & $-0.296$ & $+0.071$ & MiniMax$\to$Qwen4 & Gem.$\to$HY \\
\texttt{LIFE\_11} (RNA pairs) & F1 $\to$ Valid pairs (\%) $\uparrow$ & 4 & 2 & 2 & $-0.081$ & $-0.081$ & Gem.$\to$4-tie & HY$\to$4-tie \\
\texttt{LIFE\_11} (RNA energy) & F1 $\to$ $\Delta G$/nt $\downarrow$ & 3 & 5 & 0 & $-0.214$ & $+0.357$ & Gem.$\to$Qwen4 & HY$\to$Qwen4 \\
\bottomrule
\end{tabular*}
\vspace{2pt}

\noindent\parbox{\linewidth}{\scriptsize $^*$Gem.: \gemini{}; Qwen4: \qwenmax{}; MiniMax: \minimax{}; DS-4.1: \deepseek{}; Kimi: \kimi{}; Qwen3.8: \qwen{}; GLM: \glm{}; HY: \hunyuan{}; 4-tie at 100\% valid pairs (L3: Gem., Qwen4, Qwen3.8, GLM; L4: Qwen4, Kimi, GLM, HY).}
\endgroup
\end{table}

\begin{table}[htbp]
\centering
\caption{\rev{\textbf{Complete per-model primary metrics and supplementary scientific checks at L3 and L4.} ``Main'' denotes the native task metric; ``Extra'' checks are domain-specific physical, synthetic, and thermodynamic audits (Section~\ref{sec:science_checks}). RNA checks cover ArchiveII-600 and TS0 on each model's L3/L4 common evaluable cohort. The dash marks 0.00\% valid L3 linkers (\hunyuan{}); bold marks level leaders.}}
\label{tab:science}
\begingroup
\ifrevred\color{revred}\fi
\fontsize{6.8}{8.3}\selectfont
\setlength{\tabcolsep}{1.5pt}
\renewcommand{\arraystretch}{1.08}
\begin{tabular*}{\linewidth}{@{\extracolsep{\fill}}l*{13}{r}@{}}
\toprule
 & \multicolumn{2}{c}{ADMET opt.} & \multicolumn{2}{c}{DRD2/QED opt.} & \multicolumn{3}{c}{Targeted generation} & \multicolumn{3}{c}{Linker design} & \multicolumn{3}{c}{RNA structure} \\
\cmidrule(lr){2-3}\cmidrule(lr){4-5}\cmidrule(lr){6-8}\cmidrule(lr){9-11}\cmidrule(lr){12-14}
 & Main & Extra & Main & Extra & Main & \multicolumn{2}{c}{Extra} & Main & \multicolumn{2}{c}{Extra} & Main & \multicolumn{2}{c}{Extra} \\
Model & \makecell[r]{Success\\(\%) $\uparrow$} & \makecell[r]{SCScore\\$\downarrow$} & \makecell[r]{SR@0.4\\(\%) $\uparrow$} & \makecell[r]{SCScore\\$\downarrow$} & \makecell[r]{Success\\(\%) $\uparrow$} & \makecell[r]{RAscore\\$\uparrow$} & \makecell[r]{Joint\\(\%) $\uparrow$} & \makecell[r]{Validity\\(\%) $\uparrow$} & \makecell[r]{Geom.\\(\%) $\uparrow$} & \makecell[r]{Disp.\\(\AA)} & \makecell[r]{F1\\(\%) $\uparrow$} & \makecell[r]{Pairs\\(\%) $\uparrow$} & \makecell[r]{$\Delta G$/nt\\$\downarrow$} \\
\midrule
\multicolumn{14}{@{}l}{\textit{L3}} \\
\gemini & 15.20 & 3.137 & 37.62 & 3.869 & \textbf{100.00} & 0.739 & 73.60 & 91.85 & \textbf{80.43} & 0.000--1.715 & \textbf{86.50} & \textbf{100.000} & 0.1340 \\
\qwenmax & 37.58 & 3.806 & 11.38 & \textbf{3.331} & 66.67 & 0.778 & 45.87 & \textbf{93.61} & 50.58 & 0.011--1.752 & 63.60 & \textbf{100.000} & \textbf{0.0699} \\
\minimax & 0.00 & 3.283 & \textbf{46.88} & 4.449 & 61.53 & \textbf{0.892} & 57.93 & 64.68 & 55.32 & 0.000--1.641 & 69.39 & 99.774 & 0.0916 \\
\deepseek & 19.27 & 3.191 & 26.00 & 4.208 & 66.73 & 0.786 & 48.13 & 91.76 & 0.00 & 0.000--2.024 & 71.58 & 99.959 & 0.1233 \\
\kimi & \textbf{38.72} & 3.079 & 26.00 & 3.869 & \textbf{100.00} & 0.799 & \textbf{80.73} & 82.05 & 37.84 & 0.000--1.846 & 78.59 & 93.110 & 0.1909 \\
\qwen & 24.39 & \textbf{2.817} & 26.12 & 3.769 & 66.73 & 0.719 & 38.20 & 81.31 & 69.03 & 0.084--1.660 & 80.39 & \textbf{100.000} & 0.1789 \\
\glm & 26.15 & 2.938 & 26.37 & 3.865 & 53.60 & 0.775 & 44.93 & 82.13 & 15.47 & 0.000--1.709 & 31.00 & \textbf{100.000} & 0.1958 \\
\hunyuan & 23.49 & 2.997 & 16.75 & 4.030 & 66.73 & 0.627 & 33.00 & 0.00 & 0.00 & \textemdash & 80.10 & 95.822 & 0.1290 \\
\midrule
\multicolumn{14}{@{}l}{\textit{L4}} \\
\gemini & 9.24 & 3.373 & \textbf{44.25} & 3.953 & \textbf{100.00} & 0.604 & 76.27 & 91.93 & 50.89 & 0.000--1.688 & 77.16 & 99.997 & 0.0920 \\
\qwenmax & 22.26 & 3.393 & 29.25 & 4.063 & 66.67 & 0.787 & 50.07 & 91.96 & 55.87 & 0.011--1.766 & 63.56 & \textbf{100.000} & \textbf{0.0758} \\
\minimax & 24.31 & 2.907 & 26.75 & 3.868 & 66.73 & 0.876 & 59.33 & \textbf{93.63} & 54.54 & 0.000--1.667 & 74.47 & 99.805 & 0.1063 \\
\deepseek & \textbf{32.40} & 3.800 & 25.25 & 3.883 & 66.73 & 0.478 & 19.20 & 83.39 & 58.15 & 0.001--1.745 & 57.50 & 99.578 & 0.2110 \\
\kimi & 21.80 & 3.076 & 28.88 & 4.108 & 66.73 & 0.714 & 34.93 & 90.58 & \textbf{59.10} & 0.010--1.813 & 53.21 & \textbf{100.000} & 0.1709 \\
\qwen & 23.37 & \textbf{2.576} & 32.75 & 3.866 & 66.73 & 0.757 & 42.13 & 82.13 & 20.67 & 0.000--1.733 & 56.86 & 99.996 & 0.1635 \\
\glm & 6.50 & 3.344 & 19.50 & 4.156 & 37.60 & 0.903 & 33.53 & 91.79 & 26.43 & 0.000--1.654 & 44.41 & \textbf{100.000} & 0.2576 \\
\hunyuan & 25.62 & 2.932 & 20.75 & \textbf{3.863} & \textbf{100.00} & \textbf{0.907} & \textbf{95.87} & 72.45 & 13.44 & 0.000--1.688 & \textbf{79.44} & \textbf{100.000} & 0.1793 \\
\bottomrule
\end{tabular*}
\endgroup
\end{table}

\clearpage
\section{Per-Project Results and Execution Telemetry}
\label{app:per_project}

To support fine-grained inspection and reproducibility, this appendix reports all per-project numerical results across the 48 projects (76 native metric groups) and all 384 L4 telemetry records across the unified eight-model roster, with model columns ordered strictly by overall L3/L4 win-share performance (\gemini{}, \qwenmax{}, \minimax{}, \deepseek{}, \kimi{}, \qwen{}, \glm{}, \hunyuan{}).

\subsection{Per-Project Native Test Scores at L3}
\label{app:per_project_l3}

\begin{center}
\begingroup
\ifrevred\color{revred}\fi
\fontsize{6.4}{7.8}\selectfont
\setlength{\tabcolsep}{2.0pt}
\renewcommand{\arraystretch}{1.04}
\begin{longtable}{@{}ll*{8}{r}@{}}
\caption{\textbf{Per-project L3 native test scores across all eight evaluated models (ordered by overall performance).} Multi-instance projects sharing a metric and unit report macro-averaged native scores; distinct metrics/units appear on separate rows. All 384 L3 runs have complete valid scores. Bold marks the best score per row.}
\label{tab:per_project_l3}\\
\toprule
Task & Metric & \makecell[r]{Gemini} & \makecell[r]{Qwen4} & \makecell[r]{MiniMax} & \makecell[r]{DS-4.1} & \makecell[r]{Kimi} & \makecell[r]{Qwen3.8} & \makecell[r]{GLM-5.3} & \makecell[r]{Hunyuan} \\
\midrule
\endfirsthead
\toprule
Task & Metric & \makecell[r]{Gemini} & \makecell[r]{Qwen4} & \makecell[r]{MiniMax} & \makecell[r]{DS-4.1} & \makecell[r]{Kimi} & \makecell[r]{Qwen3.8} & \makecell[r]{GLM-5.3} & \makecell[r]{Hunyuan} \\
\midrule
\endhead
\midrule
\multicolumn{10}{r}{\textit{Continued on next page}}\\
\endfoot
\bottomrule
\endlastfoot
\texttt{LIFE\_01} & MCC $\uparrow$ & \textbf{0.767} & 0.737 & 0.760 & 0.756 & 0.757 & 0.761 & 0.762 & 0.739 \\
\texttt{LIFE\_02} & Acc. $\uparrow$ & \textbf{0.990} & 0.887 & 0.910 & 0.846 & 0.624 & 0.907 & 0.821 & 0.745 \\
 & Pearson $r$ $\uparrow$ & \textbf{0.886} & 0.881 & 0.885 & 0.853 & 0.862 & 0.875 & 0.882 & 0.862 \\
\texttt{LIFE\_03} & AUPR $\uparrow$ & 0.600 & \textbf{0.611} & 0.517 & 0.347 & 0.491 & 0.336 & 0.390 & 0.288 \\
\texttt{LIFE\_04} & AUPRC $\uparrow$ & 0.762 & 0.786 & 0.716 & 0.681 & 0.657 & \textbf{0.804} & 0.704 & 0.588 \\
\texttt{LIFE\_05} & Pearson $r$ $\uparrow$ & 0.716 & 0.605 & 0.735 & 0.709 & 0.623 & 0.600 & \textbf{0.737} & 0.682 \\
\texttt{LIFE\_06} & AUROC $\uparrow$ & \textbf{0.671} & 0.666 & 0.656 & 0.649 & 0.662 & 0.652 & 0.643 & 0.660 \\
\texttt{LIFE\_07} & Backbone rec. $\uparrow$ & \textbf{0.560} & 0.090 & 0.227 & 0.139 & 0.253 & 0.009 & 0.376 & 0.000 \\
\texttt{LIFE\_08} & MAE $\downarrow$ & \textbf{0.433} & 0.439 & 0.444 & 0.452 & 0.454 & 0.440 & 0.450 & 0.456 \\
\texttt{LIFE\_09} & MCC $\uparrow$ & \textbf{0.675} & 0.589 & 0.608 & 0.611 & 0.561 & 0.525 & 0.527 & 0.554 \\
 & Pearson $r$ $\uparrow$ & \textbf{0.656} & 0.630 & 0.568 & 0.509 & 0.526 & 0.554 & 0.610 & 0.515 \\
\texttt{LIFE\_10} & Spearman $\rho$ $\uparrow$ & \textbf{0.861} & 0.854 & 0.841 & 0.844 & 0.842 & 0.840 & 0.839 & 0.834 \\
\texttt{LIFE\_11} & F1 $\uparrow$ & \textbf{0.894} & 0.739 & 0.751 & 0.783 & 0.817 & 0.850 & 0.518 & 0.847 \\
\texttt{LIFE\_12} & wRMSE $\downarrow$ & \textbf{1.141} & 1.467 & 1.162 & 1.392 & 1.235 & 1.251 & 1.202 & 1.847 \\
\texttt{LIFE\_13} & Recovery $\uparrow$ & \textbf{46.90} & 34.47 & 28.65 & 42.34 & 34.48 & 34.13 & 28.61 & 31.40 \\
\texttt{LIFE\_14} & Spearman $\rho$ $\uparrow$ & \textbf{0.374} & 0.355 & 0.256 & 0.298 & 0.315 & 0.209 & 0.257 & 0.229 \\
\texttt{LIFE\_15} & AUROC $\uparrow$ & \textbf{0.850} & 0.832 & 0.834 & 0.794 & 0.808 & 0.782 & 0.795 & 0.772 \\
\texttt{LIFE\_16} & AUC $\uparrow$ & 0.553 & 0.557 & \textbf{0.578} & 0.528 & 0.531 & 0.543 & 0.500 & 0.491 \\
\texttt{CHEM\_01} & Return $\uparrow$ & \textbf{1.000} & 0.920 & 0.000 & -15.25 & 0.000 & 0.000 & 0.000 & 0.000 \\
\texttt{CHEM\_02} & MAE (qm7) $\downarrow$ & 58.41 & \textbf{56.55} & 86.76 & 73.59 & 56.92 & 77.50 & 64.49 & 167.4 \\
 & MAE (qm8) $\downarrow$ & 0.020 & 0.024 & 0.020 & \textbf{0.019} & 0.028 & 0.028 & 0.023 & 0.036 \\
 & MAE (qm9) $\downarrow$ & 5.221 & \textbf{3.681} & 5.038 & 6.372 & 6.945 & 5.815 & 4.604 & 27.06 \\
 & RMSE (esol) $\downarrow$ & 0.841 & 0.824 & 0.877 & \textbf{0.822} & 0.936 & 0.900 & 0.856 & 2.304 \\
 & RMSE (freesolv) $\downarrow$ & 2.380 & 2.444 & 2.527 & 2.586 & \textbf{2.142} & 2.498 & 2.676 & 3.867 \\
 & RMSE (lipo) $\downarrow$ & \textbf{0.686} & 0.799 & 0.700 & 0.744 & 0.765 & 0.829 & 0.745 & 1.117 \\
 & ROC-AUC $\uparrow$ & \textbf{76.74} & 75.17 & 75.01 & 74.97 & 73.63 & 75.85 & 74.76 & 50.00 \\
\texttt{CHEM\_03} & AUC $\uparrow$ & \textbf{0.829} & 0.802 & 0.827 & 0.828 & 0.804 & 0.809 & 0.736 & 0.805 \\
 & RMSE (esol) $\downarrow$ & 0.796 & 0.821 & 0.812 & 0.838 & 0.893 & \textbf{0.746} & 1.332 & 0.766 \\
 & RMSE (freesolv) $\downarrow$ & 1.975 & 2.454 & 2.146 & 2.447 & \textbf{1.813} & 1.974 & 2.265 & 2.085 \\
 & RMSE (lipophilicity) $\downarrow$ & \textbf{0.597} & 0.736 & 0.616 & 0.711 & 0.708 & 0.679 & 1.009 & 0.722 \\
\texttt{CHEM\_04} & Success $\uparrow$ & \textbf{1.000} & 0.667 & 0.615 & 0.667 & \textbf{1.000} & 0.667 & 0.536 & 0.667 \\
\texttt{CHEM\_05} & $R^2$ (bh;suz) $\uparrow$ & \textbf{0.919} & 0.883 & 0.875 & 0.890 & 0.750 & 0.874 & 0.891 & 0.874 \\
 & RMSE (esol) $\downarrow$ & 0.550 & 0.575 & 0.543 & \textbf{0.540} & 0.638 & 0.587 & 0.665 & 0.614 \\
 & RMSE (freesolv) $\downarrow$ & \textbf{0.723} & 1.113 & 0.742 & 0.929 & 0.937 & 0.877 & 1.348 & 1.304 \\
 & RMSE (lipophilicity) $\downarrow$ & 0.558 & 0.569 & \textbf{0.552} & 0.573 & 0.613 & 0.609 & 0.705 & 0.606 \\
 & Spearman $\rho$ (flu;stab) $\uparrow$ & 0.625 & 0.642 & \textbf{0.664} & 0.585 & 0.634 & 0.582 & 0.612 & 0.370 \\
\texttt{CHEM\_06} & Vina $\downarrow$ & -8.999 & -9.125 & -9.029 & \textbf{-9.133} & -9.022 & -8.911 & -8.992 & -9.119 \\
\texttt{CHEM\_07} & Validity $\uparrow$ & 91.85 & \textbf{93.61} & 64.68 & 91.76 & 82.05 & 81.31 & 82.13 & 0.000 \\
\texttt{CHEM\_08} & SR@0.4 $\uparrow$ & 0.376 & 0.114 & \textbf{0.469} & 0.260 & 0.260 & 0.261 & 0.264 & 0.168 \\
 & ADMET succ. $\uparrow$ & 0.152 & 0.376 & 0.000 & 0.193 & \textbf{0.387} & 0.244 & 0.262 & 0.235 \\
\texttt{CHEM\_09} & E-RMSE $\downarrow$ & 283.0 & \textbf{100.6} & 238.5 & 153.1 & 100.7 & 2900.9 & 14372.4 & 1566.0 \\
\texttt{CHEM\_10} & RMSD $\downarrow$ & \textbf{0.233} & 0.272 & 0.282 & 0.364 & 0.352 & 0.367 & 0.299 & 0.419 \\
\texttt{CHEM\_11} & Sym.-Acc. $\uparrow$ & \textbf{95.48} & 91.37 & 90.44 & 92.09 & 73.13 & 93.19 & 90.83 & 54.51 \\
\texttt{MAT\_01} & Angle err. $\downarrow$ & \textbf{0.405} & \textbf{0.405} & \textbf{0.405} & \textbf{0.405} & \textbf{0.405} & 5.144 & 0.411 & 30.00 \\
\texttt{MAT\_02} & $R^2$ $\uparrow$ & \textbf{0.913} & 0.900 & 0.901 & 0.882 & 0.882 & 0.883 & 0.874 & 0.870 \\
\texttt{MAT\_03} & BE-RMSE $\downarrow$ & \textbf{1.070} & 1.101 & 1.163 & 1.158 & 1.245 & 1.195 & 2.435 & 1.296 \\
\texttt{MAT\_04} & RMSE (eps) $\downarrow$ & 0.414 & \textbf{0.371} & 0.505 & 0.495 & 0.494 & 0.504 & 0.506 & 0.764 \\
 & RMSE (mar1) $\downarrow$ & \textbf{0.197} & 0.200 & 0.198 & 0.205 & 0.211 & 0.203 & 0.219 & 0.268 \\
 & RMSE (mar2) $\downarrow$ & \textbf{0.210} & 0.216 & 0.231 & 0.232 & 0.222 & 0.218 & 0.219 & 0.303 \\
 & RMSE (nc) $\downarrow$ & 0.094 & \textbf{0.063} & 0.086 & 0.098 & 0.067 & 0.099 & 0.097 & 0.158 \\
 & RMSE (pe) $\downarrow$ & 0.541 & \textbf{0.454} & 0.560 & 0.577 & 0.566 & 0.497 & 0.459 & 0.961 \\
 & RMSE (opv) $\downarrow$ & 1.713 & 1.687 & 1.693 & \textbf{1.681} & 1.690 & 1.716 & 1.691 & 2.008 \\
 & RMSE (ea) $\downarrow$ & \textbf{0.025} & 0.104 & 0.117 & 0.082 & 0.061 & 0.113 & 0.063 & 0.157 \\
 & RMSE (eea) $\downarrow$ & \textbf{0.308} & 0.343 & 0.383 & 0.417 & 0.363 & 0.323 & 0.446 & 0.751 \\
 & RMSE (egb) $\downarrow$ & \textbf{0.387} & 0.442 & 0.548 & 0.557 & 0.572 & 0.556 & 0.544 & 0.834 \\
 & RMSE (egc) $\downarrow$ & \textbf{0.422} & 0.436 & 0.464 & 0.469 & 0.437 & 0.520 & 0.472 & 0.746 \\
 & RMSE (ei) $\downarrow$ & \textbf{0.389} & 0.450 & 0.408 & 0.412 & 0.423 & 0.443 & 0.413 & 0.809 \\
 & RMSE (ip) $\downarrow$ & \textbf{0.021} & 0.090 & 0.106 & 0.074 & 0.065 & 0.095 & 0.098 & 0.169 \\
 & RMSE (eat) $\downarrow$ & \textbf{0.094} & 0.106 & 0.094 & 0.097 & 0.101 & 0.133 & 0.113 & 0.185 \\
\texttt{MAT\_05} & MSE$\times 10^3$ $\downarrow$ & 20.22 & 24.28 & 32.73 & 34.89 & \textbf{10.38} & 49.61 & 38.43 & 53.82 \\
\texttt{MED\_01} & Dice $\uparrow$ & 0.910 & \textbf{0.914} & 0.901 & 0.891 & 0.899 & 0.912 & 0.886 & 0.551 \\
\texttt{MED\_02} & Dice $\uparrow$ & 0.869 & 0.873 & 0.826 & 0.841 & 0.843 & \textbf{0.883} & 0.737 & 0.716 \\
\texttt{MED\_03} & Dice $\uparrow$ & 0.650 & 0.760 & \textbf{0.780} & 0.581 & 0.619 & 0.526 & 0.700 & 0.457 \\
\texttt{MED\_04} & CPM $\uparrow$ & 0.735 & 0.739 & \textbf{0.752} & 0.042 & 0.468 & 0.309 & 0.382 & 0.411 \\
\texttt{MED\_05} & mPQ$^+$ $\uparrow$ & \textbf{0.522} & 0.494 & 0.506 & 0.472 & 0.409 & 0.460 & 0.395 & 0.366 \\
\texttt{MED\_06} & Dice $\uparrow$ & 0.832 & \textbf{0.836} & 0.832 & 0.700 & 0.775 & 0.812 & 0.243 & 0.609 \\
\texttt{MED\_07} & Dice $\uparrow$ & 0.373 & 0.553 & \textbf{0.612} & 0.386 & 0.007 & 0.093 & 0.364 & 0.113 \\
\texttt{MED\_08} & Dice $\uparrow$ & \textbf{0.904} & 0.885 & 0.891 & 0.878 & 0.894 & 0.892 & 0.876 & 0.824 \\
\texttt{MED\_09} & Acc. $\uparrow$ & \textbf{0.722} & 0.704 & 0.704 & 0.701 & 0.510 & 0.706 & 0.691 & 0.623 \\
\texttt{ENV\_01} & $\log_{10}$ RMSE $\downarrow$ & \textbf{0.264} & 0.302 & 0.302 & 0.288 & 0.291 & 0.332 & 0.336 & 0.338 \\
\texttt{ENV\_02} & NSE $\uparrow$ & 0.833 & 0.809 & \textbf{0.848} & 0.796 & 0.727 & 0.835 & 0.715 & 0.693 \\
\texttt{ENV\_03} & Pinball $\downarrow$ & \textbf{0.039} & 0.040 & 0.041 & 0.039 & 0.043 & 0.040 & 0.043 & 0.044 \\
\texttt{ENV\_04} & MAE $\downarrow$ & 1.436 & 1.549 & 1.558 & 1.770 & 1.727 & \textbf{1.434} & 1.511 & 1.668 \\
\texttt{ENV\_05} & MAE $\downarrow$ & 0.027 & 0.024 & 0.023 & \textbf{0.020} & 0.037 & 0.023 & 0.027 & 0.028 \\
\texttt{RS\_01} & F1 $\uparrow$ & 0.617 & 0.590 & 0.616 & \textbf{0.652} & 0.637 & 0.605 & 0.640 & 0.458 \\
\texttt{RS\_02} & Macro F1 $\uparrow$ & 0.778 & \textbf{0.835} & 0.675 & 0.649 & 0.647 & 0.705 & 0.719 & 0.443 \\
\end{longtable}
\endgroup
\end{center}

\clearpage
\subsection{Per-Project Native Test Scores at L4}
\label{app:per_project_l4}

\begin{center}
\begingroup
\ifrevred\color{revred}\fi
\fontsize{6.4}{7.8}\selectfont
\setlength{\tabcolsep}{2.0pt}
\renewcommand{\arraystretch}{1.04}
\begin{longtable}{@{}ll*{8}{r}@{}}
\caption{\textbf{Per-project L4 native test scores across all eight evaluated models (ordered by overall performance).} Conventions match Table~\ref{tab:per_project_l3}. All 384 L4 runs have complete valid scores. Bold marks the best score per row.}
\label{tab:per_project_l4}\\
\toprule
Task & Metric & \makecell[r]{Gemini} & \makecell[r]{Qwen4} & \makecell[r]{MiniMax} & \makecell[r]{DS-4.1} & \makecell[r]{Kimi} & \makecell[r]{Qwen3.8} & \makecell[r]{GLM-5.3} & \makecell[r]{Hunyuan} \\
\midrule
\endfirsthead
\toprule
Task & Metric & \makecell[r]{Gemini} & \makecell[r]{Qwen4} & \makecell[r]{MiniMax} & \makecell[r]{DS-4.1} & \makecell[r]{Kimi} & \makecell[r]{Qwen3.8} & \makecell[r]{GLM-5.3} & \makecell[r]{Hunyuan} \\
\midrule
\endhead
\midrule
\multicolumn{10}{r}{\textit{Continued on next page}}\\
\endfoot
\bottomrule
\endlastfoot
\texttt{LIFE\_01} & MCC $\uparrow$ & \textbf{0.767} & 0.752 & 0.744 & 0.755 & 0.757 & 0.749 & 0.762 & 0.709 \\
\texttt{LIFE\_02} & Acc. $\uparrow$ & \textbf{0.980} & 0.969 & 0.963 & 0.965 & 0.872 & 0.885 & 0.810 & 0.850 \\
 & Pearson $r$ $\uparrow$ & \textbf{0.886} & 0.863 & 0.881 & 0.882 & 0.832 & 0.883 & 0.877 & 0.851 \\
\texttt{LIFE\_03} & AUPR $\uparrow$ & \textbf{0.666} & 0.642 & 0.547 & 0.342 & 0.435 & 0.332 & 0.424 & 0.575 \\
\texttt{LIFE\_04} & AUPRC $\uparrow$ & \textbf{0.828} & 0.798 & 0.811 & 0.774 & 0.659 & 0.752 & 0.678 & 0.638 \\
\texttt{LIFE\_05} & Pearson $r$ $\uparrow$ & 0.719 & 0.664 & 0.708 & \textbf{0.752} & 0.612 & 0.702 & 0.729 & 0.588 \\
\texttt{LIFE\_06} & AUROC $\uparrow$ & \textbf{0.672} & 0.663 & 0.647 & 0.653 & 0.667 & 0.660 & 0.638 & 0.645 \\
\texttt{LIFE\_07} & Backbone rec. $\uparrow$ & 0.201 & 0.196 & 0.124 & \textbf{0.352} & 0.083 & 0.015 & 0.162 & 0.000 \\
\texttt{LIFE\_08} & MAE $\downarrow$ & \textbf{0.430} & 0.435 & 0.438 & 0.441 & 0.475 & 0.470 & 0.444 & 0.455 \\
\texttt{LIFE\_09} & MCC $\uparrow$ & \textbf{0.678} & 0.583 & 0.596 & 0.529 & 0.565 & 0.565 & 0.610 & 0.480 \\
 & Pearson $r$ $\uparrow$ & \textbf{0.663} & 0.655 & 0.543 & 0.570 & 0.612 & 0.549 & 0.593 & 0.507 \\
\texttt{LIFE\_10} & Spearman $\rho$ $\uparrow$ & \textbf{0.860} & 0.853 & 0.851 & 0.845 & 0.841 & 0.842 & 0.811 & 0.833 \\
\texttt{LIFE\_11} & F1 $\uparrow$ & 0.832 & 0.741 & 0.789 & 0.684 & 0.660 & 0.681 & 0.617 & \textbf{0.834} \\
\texttt{LIFE\_12} & wRMSE $\downarrow$ & \textbf{1.140} & 1.369 & 1.167 & 1.336 & 1.276 & 1.190 & 1.629 & 1.386 \\
\texttt{LIFE\_13} & Recovery $\uparrow$ & \textbf{48.76} & 37.23 & 36.80 & 30.69 & 38.95 & 39.86 & 29.40 & 27.93 \\
\texttt{LIFE\_14} & Spearman $\rho$ $\uparrow$ & 0.294 & 0.256 & 0.283 & 0.225 & \textbf{0.330} & 0.313 & 0.236 & 0.236 \\
\texttt{LIFE\_15} & AUROC $\uparrow$ & \textbf{0.849} & 0.809 & 0.811 & 0.805 & 0.806 & 0.772 & 0.798 & 0.763 \\
\texttt{LIFE\_16} & AUC $\uparrow$ & \textbf{0.565} & 0.559 & 0.496 & 0.552 & 0.514 & 0.495 & 0.536 & 0.548 \\
\texttt{CHEM\_01} & Return $\uparrow$ & \textbf{1.000} & 0.000 & 0.000 & -7.079 & 0.000 & 0.000 & 0.000 & 0.000 \\
\texttt{CHEM\_02} & MAE (qm7) $\downarrow$ & \textbf{60.91} & 75.01 & 106.5 & 79.73 & 74.98 & 73.70 & 70.96 & 123.3 \\
 & MAE (qm8) $\downarrow$ & 0.021 & 0.029 & 0.026 & 0.022 & \textbf{0.020} & 0.026 & 0.022 & 0.041 \\
 & MAE (qm9) $\downarrow$ & \textbf{4.036} & 5.896 & 7.241 & 6.183 & 4.088 & 8.775 & 6.769 & 7.359 \\
 & RMSE (esol) $\downarrow$ & 0.857 & 0.897 & 1.371 & \textbf{0.807} & 0.831 & 1.099 & 0.963 & 1.147 \\
 & RMSE (freesolv) $\downarrow$ & 2.632 & 2.427 & 2.821 & 2.310 & \textbf{2.032} & 2.336 & 2.216 & 2.509 \\
 & RMSE (lipo) $\downarrow$ & \textbf{0.667} & 0.765 & 0.976 & 0.774 & 0.707 & 0.879 & 0.771 & 0.971 \\
 & ROC-AUC $\uparrow$ & \textbf{77.18} & 74.27 & 64.52 & 72.03 & 74.72 & 68.55 & 72.99 & 69.21 \\
\texttt{CHEM\_03} & AUC $\uparrow$ & 0.818 & \textbf{0.831} & 0.823 & 0.802 & 0.801 & 0.815 & 0.802 & 0.747 \\
 & RMSE (esol) $\downarrow$ & 0.770 & 0.802 & 0.847 & 0.804 & 0.985 & \textbf{0.736} & 0.777 & 1.037 \\
 & RMSE (freesolv) $\downarrow$ & 1.414 & 1.527 & 2.110 & 2.363 & 1.694 & 1.454 & 2.485 & \textbf{1.409} \\
 & RMSE (lipophilicity) $\downarrow$ & 0.647 & \textbf{0.599} & 0.624 & 0.671 & 0.705 & 0.672 & 0.741 & 0.847 \\
\texttt{CHEM\_04} & Success $\uparrow$ & \textbf{1.000} & 0.667 & 0.667 & 0.667 & 0.667 & 0.667 & 0.376 & \textbf{1.000} \\
\texttt{CHEM\_05} & $R^2$ (bh;suz) $\uparrow$ & \textbf{0.912} & 0.852 & 0.891 & 0.863 & 0.877 & 0.852 & 0.887 & 0.589 \\
 & RMSE (esol) $\downarrow$ & \textbf{0.530} & 0.593 & 0.590 & 0.677 & 0.649 & 0.601 & 0.633 & 1.078 \\
 & RMSE (freesolv) $\downarrow$ & \textbf{0.819} & 1.123 & 0.857 & 1.211 & 1.065 & 0.913 & 1.097 & 1.410 \\
 & RMSE (lipophilicity) $\downarrow$ & \textbf{0.530} & 0.642 & 0.549 & 0.662 & 0.661 & 0.568 & 0.677 & 1.042 \\
 & Spearman $\rho$ (flu;stab) $\uparrow$ & \textbf{0.681} & 0.530 & 0.471 & 0.605 & 0.549 & 0.666 & 0.590 & 0.556 \\
\texttt{CHEM\_06} & Vina $\downarrow$ & -9.114 & -9.047 & -9.113 & -9.001 & -9.293 & -9.137 & -8.635 & \textbf{-9.310} \\
\texttt{CHEM\_07} & Validity $\uparrow$ & 91.93 & 91.96 & \textbf{93.63} & 83.39 & 90.58 & 82.13 & 91.79 & 72.45 \\
\texttt{CHEM\_08} & SR@0.4 $\uparrow$ & \textbf{0.443} & 0.292 & 0.268 & 0.253 & 0.289 & 0.328 & 0.195 & 0.207 \\
 & ADMET succ. $\uparrow$ & 0.092 & 0.223 & 0.243 & \textbf{0.324} & 0.218 & 0.234 & 0.065 & 0.256 \\
\texttt{CHEM\_09} & E-RMSE $\downarrow$ & 1027.7 & 1040.3 & \textbf{245.3} & 1.2e+08 & 374.8 & 10505.0 & 266.2 & 581.9 \\
\texttt{CHEM\_10} & RMSD $\downarrow$ & \textbf{0.230} & 0.288 & 0.278 & 0.320 & 0.368 & 0.346 & 0.363 & 0.400 \\
\texttt{CHEM\_11} & Sym.-Acc. $\uparrow$ & 94.50 & 91.47 & \textbf{95.32} & 70.25 & 65.07 & 90.86 & 90.14 & 41.10 \\
\texttt{MAT\_01} & Angle err. $\downarrow$ & \textbf{0.405} & \textbf{0.405} & 0.410 & \textbf{0.405} & \textbf{0.405} & \textbf{0.405} & 17.34 & 60.00 \\
\texttt{MAT\_02} & $R^2$ $\uparrow$ & \textbf{0.908} & 0.894 & 0.893 & 0.877 & 0.875 & 0.876 & 0.884 & 0.883 \\
\texttt{MAT\_03} & BE-RMSE $\downarrow$ & 1.124 & 1.144 & 1.249 & \textbf{1.104} & 1.216 & 1.161 & 4.234 & 4.240 \\
\texttt{MAT\_04} & RMSE (eps) $\downarrow$ & \textbf{0.322} & 0.413 & 0.488 & 0.516 & 0.402 & 0.447 & 0.500 & 1.054 \\
 & RMSE (mar1) $\downarrow$ & \textbf{0.189} & 0.197 & 0.210 & 0.219 & 0.215 & 0.207 & 0.202 & 0.366 \\
 & RMSE (mar2) $\downarrow$ & 0.221 & \textbf{0.212} & 0.223 & 0.216 & 0.222 & 0.237 & 0.225 & 0.363 \\
 & RMSE (nc) $\downarrow$ & \textbf{0.052} & 0.074 & 0.086 & 0.112 & 0.071 & 0.107 & 0.093 & 0.251 \\
 & RMSE (pe) $\downarrow$ & 0.509 & 0.573 & 0.501 & 0.550 & 0.576 & \textbf{0.455} & 0.511 & 1.131 \\
 & RMSE (opv) $\downarrow$ & 1.715 & \textbf{1.661} & 1.685 & 1.734 & 1.723 & 1.701 & 1.711 & 2.287 \\
 & RMSE (ea) $\downarrow$ & 0.043 & 0.093 & 0.055 & \textbf{0.026} & 0.074 & 0.103 & 0.105 & 0.650 \\
 & RMSE (eea) $\downarrow$ & \textbf{0.269} & 0.311 & 0.346 & 0.405 & 0.411 & 0.370 & 0.448 & 1.219 \\
 & RMSE (egb) $\downarrow$ & \textbf{0.380} & 0.452 & 0.567 & 0.554 & 0.438 & 0.454 & 0.558 & 1.868 \\
 & RMSE (egc) $\downarrow$ & \textbf{0.415} & 0.447 & 0.460 & 0.427 & 0.471 & 0.444 & 0.470 & 1.533 \\
 & RMSE (ei) $\downarrow$ & 0.394 & 0.403 & 0.452 & 0.393 & 0.438 & 0.390 & \textbf{0.379} & 1.062 \\
 & RMSE (ip) $\downarrow$ & 0.036 & 0.085 & 0.043 & \textbf{0.022} & 0.077 & 0.094 & 0.087 & 0.531 \\
 & RMSE (eat) $\downarrow$ & 0.097 & \textbf{0.052} & 0.122 & 0.113 & 0.122 & 0.111 & 0.116 & 0.370 \\
\texttt{MAT\_05} & MSE$\times 10^3$ $\downarrow$ & 17.74 & \textbf{13.36} & 27.50 & 34.50 & 29.06 & 35.15 & 40.52 & 43.75 \\
\texttt{MED\_01} & Dice $\uparrow$ & 0.900 & \textbf{0.924} & 0.917 & 0.902 & 0.907 & 0.912 & 0.902 & 0.712 \\
\texttt{MED\_02} & Dice $\uparrow$ & 0.855 & 0.875 & 0.802 & 0.876 & 0.859 & 0.865 & \textbf{0.882} & 0.831 \\
\texttt{MED\_03} & Dice $\uparrow$ & 0.596 & \textbf{0.811} & 0.660 & 0.329 & 0.615 & 0.639 & 0.792 & 0.399 \\
\texttt{MED\_04} & CPM $\uparrow$ & \textbf{0.842} & 0.570 & 0.834 & 0.158 & 0.554 & 0.480 & 0.120 & 0.231 \\
\texttt{MED\_05} & mPQ$^+$ $\uparrow$ & \textbf{0.545} & 0.478 & 0.481 & 0.487 & 0.487 & 0.469 & 0.490 & 0.260 \\
\texttt{MED\_06} & Dice $\uparrow$ & \textbf{0.847} & 0.829 & 0.800 & 0.395 & 0.759 & 0.716 & 0.768 & 0.296 \\
\texttt{MED\_07} & Dice $\uparrow$ & 0.621 & \textbf{0.664} & 0.416 & 0.480 & 0.318 & 0.175 & 0.437 & 0.020 \\
\texttt{MED\_08} & Dice $\uparrow$ & \textbf{0.910} & 0.900 & 0.908 & 0.871 & 0.907 & 0.898 & 0.743 & 0.816 \\
\texttt{MED\_09} & Acc. $\uparrow$ & 0.593 & \textbf{0.723} & 0.696 & 0.707 & 0.495 & 0.527 & 0.701 & 0.642 \\
\texttt{ENV\_01} & $\log_{10}$ RMSE $\downarrow$ & \textbf{0.277} & 0.287 & 0.305 & 0.292 & 0.338 & 0.293 & 0.309 & 0.308 \\
\texttt{ENV\_02} & NSE $\uparrow$ & 0.858 & 0.823 & \textbf{0.864} & 0.814 & 0.749 & 0.806 & 0.802 & 0.710 \\
\texttt{ENV\_03} & Pinball $\downarrow$ & \textbf{0.039} & 0.040 & 0.042 & 0.041 & 0.039 & 0.043 & 0.042 & 0.044 \\
\texttt{ENV\_04} & MAE $\downarrow$ & 1.432 & 1.277 & \textbf{1.256} & 1.810 & 1.589 & 1.287 & 1.461 & 1.613 \\
\texttt{ENV\_05} & MAE $\downarrow$ & 0.020 & 0.024 & 0.029 & \textbf{0.018} & 0.025 & 0.036 & 0.034 & 0.031 \\
\texttt{RS\_01} & F1 $\uparrow$ & \textbf{0.666} & 0.621 & 0.629 & 0.634 & 0.629 & 0.587 & 0.602 & 0.574 \\
\texttt{RS\_02} & Macro F1 $\uparrow$ & 0.692 & \textbf{0.738} & 0.654 & 0.581 & 0.711 & 0.660 & 0.708 & 0.322 \\
\end{longtable}
\endgroup
\end{center}

\clearpage
\subsection{Per-Project L4 Execution Telemetry and Meta Self-Modification}
\label{app:per_project_telemetry}

\begin{center}
\begingroup
\ifrevred\color{revred}\fi
\fontsize{6.2}{7.6}\selectfont
\setlength{\tabcolsep}{2.2pt}
\renewcommand{\arraystretch}{1.05}
\begin{longtable}{@{}l*{8}{c}@{}}
\caption{\textbf{Per-project L4 execution telemetry and Meta self-modification across all eight models (ordered by overall performance).} Each cell reports \texttt{Rounds/MetaEdit/Outcome}: completed L4 Task rounds, whether the Meta Agent modified itself (\texttt{Y(k)} with $k$ Meta revisions beyond $M_0$, or \texttt{N}), and the project-level L4 vs.\ L3 outcome ($+$: L4 ahead, $=$: balanced, $-$: L3 ahead). All 384 runs have complete telemetry.}
\label{tab:per_project_telemetry}\\
\toprule
Task & Gemini & Qwen4 & MiniMax & DS-4.1 & Kimi & Qwen3.8 & GLM-5.3 & Hunyuan \\
\midrule
\endfirsthead
\toprule
Task & Gemini & Qwen4 & MiniMax & DS-4.1 & Kimi & Qwen3.8 & GLM-5.3 & Hunyuan \\
\midrule
\endhead
\midrule
\multicolumn{9}{r}{\textit{Continued on next page}}\\
\endfoot
\bottomrule
\endlastfoot
\texttt{LIFE\_01} & 4/N/$+$ & 2/Y(1)/$+$ & 5/N/$-$ & 6/Y(2)/$-$ & 10/N/$-$ & 5/Y(1)/$-$ & 12/Y(4)/$-$ & 2/Y(1)/$-$ \\
\texttt{LIFE\_02} & 4/N/$-$ & 4/N/$=$ & 6/Y(1)/$=$ & 5/N/$+$ & 6/N/$=$ & 5/Y(2)/$=$ & 10/Y(1)/$-$ & 2/Y(1)/$=$ \\
\texttt{LIFE\_03} & 4/N/$+$ & 4/Y(1)/$+$ & 4/Y(2)/$+$ & 4/Y(2)/$-$ & 2/N/$-$ & 4/Y(2)/$-$ & 5/N/$+$ & 2/Y(1)/$+$ \\
\texttt{LIFE\_04} & 4/N/$+$ & 5/Y(2)/$+$ & 5/Y(2)/$+$ & 16/Y(1)/$+$ & 7/Y(1)/$+$ & 5/Y(1)/$-$ & 16/Y(8)/$-$ & 2/Y(1)/$+$ \\
\texttt{LIFE\_05} & 4/N/$+$ & 3/Y(2)/$+$ & 4/Y(1)/$-$ & 3/N/$+$ & 4/N/$-$ & 3/Y(2)/$+$ & 9/N/$-$ & 2/Y(1)/$-$ \\
\texttt{LIFE\_06} & 5/N/$+$ & 3/Y(1)/$-$ & 4/N/$-$ & 3/Y(1)/$+$ & 6/N/$+$ & 4/Y(2)/$+$ & 7/N/$-$ & 3/Y(1)/$-$ \\
\texttt{LIFE\_07} & 3/N/$-$ & 3/Y(1)/$+$ & 3/N/$-$ & 3/Y(1)/$+$ & 2/N/$-$ & 2/N/$+$ & 5/Y(1)/$-$ & 1/N/$+$ \\
\texttt{LIFE\_08} & 5/N/$+$ & 3/Y(2)/$+$ & 8/Y(1)/$+$ & 6/N/$+$ & 5/N/$-$ & 9/Y(4)/$-$ & 9/Y(3)/$+$ & 1/N/$+$ \\
\texttt{LIFE\_09} & 3/N/$+$ & 3/Y(2)/$=$ & 4/Y(1)/$-$ & 3/Y(1)/$=$ & 3/N/$+$ & 4/Y(1)/$=$ & 6/N/$=$ & 1/N/$-$ \\
\texttt{LIFE\_10} & 3/N/$-$ & 3/Y(2)/$-$ & 4/Y(2)/$+$ & 7/N/$+$ & 4/N/$-$ & 4/N/$+$ & 7/Y(1)/$-$ & 3/Y(2)/$-$ \\
\texttt{LIFE\_11} & 2/N/$-$ & 3/Y(2)/$+$ & 3/N/$+$ & 4/N/$-$ & 10/N/$-$ & 3/N/$-$ & 4/N/$+$ & 2/N/$-$ \\
\texttt{LIFE\_12} & 6/N/$+$ & 5/Y(3)/$+$ & 4/Y(2)/$-$ & 5/N/$+$ & 8/N/$-$ & 5/Y(1)/$+$ & 8/Y(3)/$-$ & 2/Y(1)/$+$ \\
\texttt{LIFE\_13} & 5/N/$+$ & 3/Y(2)/$+$ & 3/Y(1)/$+$ & 4/N/$-$ & 4/N/$+$ & 2/N/$+$ & 5/Y(1)/$+$ & 2/Y(1)/$-$ \\
\texttt{LIFE\_14} & 5/N/$-$ & 4/Y(2)/$-$ & 3/N/$+$ & 7/N/$-$ & 9/N/$+$ & 6/Y(5)/$+$ & 16/Y(1)/$-$ & 2/Y(1)/$+$ \\
\texttt{LIFE\_15} & 5/N/$-$ & 4/Y(2)/$-$ & 5/Y(1)/$-$ & 4/N/$+$ & 19/Y(1)/$-$ & 6/Y(3)/$-$ & 9/Y(5)/$+$ & 2/Y(1)/$-$ \\
\texttt{LIFE\_16} & 7/N/$+$ & 4/Y(3)/$+$ & 8/Y(4)/$-$ & 7/N/$+$ & 7/N/$-$ & 8/Y(4)/$-$ & 12/Y(1)/$+$ & 2/Y(1)/$+$ \\
\texttt{CHEM\_01} & 19/N/$-$ & 6/N/$-$ & 6/N/$=$ & 1/N/$+$ & 16/N/$=$ & 8/Y(2)/$=$ & 9/N/$=$ & 2/N/$=$ \\
\texttt{CHEM\_02} & 3/Y(1)/$-$ & 3/N/$-$ & 2/N/$-$ & 2/N/$-$ & 2/N/$+$ & 4/Y(1)/$-$ & 5/Y(1)/$-$ & 1/N/$+$ \\
\texttt{CHEM\_03} & 4/N/$=$ & 4/Y(2)/$+$ & 5/Y(3)/$-$ & 3/N/$+$ & 4/N/$=$ & 4/Y(3)/$+$ & 9/N/$+$ & 2/Y(1)/$-$ \\
\texttt{CHEM\_04} & 5/N/$=$ & 4/Y(3)/$=$ & 3/Y(1)/$+$ & 6/N/$=$ & 4/N/$-$ & 5/Y(3)/$=$ & 5/Y(1)/$-$ & 1/N/$+$ \\
\texttt{CHEM\_05} & 4/N/$+$ & 4/Y(3)/$-$ & 4/N/$-$ & 4/N/$-$ & 3/N/$-$ & 5/Y(3)/$-$ & 8/N/$+$ & 2/N/$-$ \\
\texttt{CHEM\_06} & 5/N/$+$ & 3/Y(2)/$-$ & 4/Y(1)/$+$ & 3/N/$-$ & 3/Y(1)/$+$ & 3/N/$+$ & 7/Y(3)/$-$ & 2/Y(1)/$+$ \\
\texttt{CHEM\_07} & 3/N/$+$ & 3/Y(1)/$-$ & 4/Y(1)/$+$ & 4/N/$-$ & 3/N/$+$ & 4/Y(3)/$+$ & 3/N/$+$ & 2/N/$+$ \\
\texttt{CHEM\_08} & 3/N/$=$ & 3/Y(1)/$=$ & 3/N/$=$ & 2/N/$=$ & 3/N/$=$ & 5/Y(1)/$=$ & 4/N/$-$ & 2/N/$+$ \\
\texttt{CHEM\_09} & 5/N/$-$ & 3/Y(2)/$-$ & 6/Y(3)/$-$ & 6/N/$-$ & 7/N/$-$ & 11/Y(4)/$-$ & 11/Y(1)/$+$ & 2/Y(1)/$+$ \\
\texttt{CHEM\_10} & 3/N/$+$ & 3/Y(2)/$-$ & 4/Y(2)/$+$ & 3/N/$+$ & 7/N/$-$ & 4/Y(3)/$+$ & 5/Y(4)/$-$ & 2/Y(1)/$+$ \\
\texttt{CHEM\_11} & 4/N/$-$ & 5/Y(4)/$+$ & 5/Y(1)/$+$ & 10/Y(2)/$-$ & 5/N/$-$ & 6/Y(3)/$-$ & 6/N/$-$ & 1/N/$-$ \\
\texttt{MAT\_01} & 20/N/$=$ & 6/Y(1)/$=$ & 7/N/$-$ & 1/N/$=$ & 38/N/$=$ & 11/Y(5)/$+$ & 2/N/$-$ & 1/N/$-$ \\
\texttt{MAT\_02} & 4/N/$-$ & 3/Y(1)/$-$ & 4/Y(3)/$-$ & 3/N/$-$ & 2/N/$-$ & 3/Y(1)/$-$ & 7/Y(2)/$+$ & 3/Y(2)/$+$ \\
\texttt{MAT\_03} & 4/N/$-$ & 3/Y(1)/$-$ & 3/Y(1)/$-$ & 3/N/$+$ & 3/N/$+$ & 3/Y(1)/$+$ & 5/N/$-$ & 2/Y(1)/$-$ \\
\texttt{MAT\_04} & 4/N/$+$ & 4/N/$+$ & 4/N/$+$ & 5/Y(2)/$+$ & 6/N/$-$ & 3/Y(2)/$+$ & 7/N/$-$ & 1/N/$-$ \\
\texttt{MAT\_05} & 5/N/$+$ & 5/Y(3)/$+$ & 7/Y(3)/$+$ & 6/Y(1)/$+$ & 10/N/$-$ & 3/Y(1)/$+$ & 12/N/$-$ & 2/N/$+$ \\
\texttt{MED\_01} & 5/N/$-$ & 5/Y(1)/$+$ & 9/Y(2)/$+$ & 7/N/$+$ & 8/N/$+$ & 8/Y(2)/$-$ & 6/Y(2)/$+$ & 2/N/$+$ \\
\texttt{MED\_02} & 2/N/$-$ & 3/N/$+$ & 3/Y(1)/$-$ & 4/Y(1)/$+$ & 2/N/$+$ & 4/N/$-$ & 4/N/$+$ & 2/Y(1)/$+$ \\
\texttt{MED\_03} & 4/N/$-$ & 3/N/$+$ & 4/N/$-$ & 5/N/$-$ & 6/N/$-$ & 3/Y(2)/$+$ & 5/N/$+$ & 2/Y(1)/$-$ \\
\texttt{MED\_04} & 4/N/$+$ & 3/N/$-$ & 3/Y(1)/$+$ & 6/Y(1)/$+$ & 2/N/$+$ & 3/Y(1)/$+$ & 4/Y(1)/$-$ & 2/Y(1)/$-$ \\
\texttt{MED\_05} & 4/N/$+$ & 3/N/$-$ & 7/Y(6)/$-$ & 7/N/$+$ & 8/N/$+$ & 6/Y(4)/$+$ & 7/Y(1)/$+$ & 2/Y(1)/$-$ \\
\texttt{MED\_06} & 5/N/$+$ & 3/Y(2)/$-$ & 8/Y(1)/$-$ & 5/N/$-$ & 5/N/$-$ & 8/Y(2)/$-$ & 7/N/$+$ & 2/Y(1)/$-$ \\
\texttt{MED\_07} & 4/N/$+$ & 3/N/$+$ & 4/Y(1)/$-$ & 6/N/$+$ & 3/N/$+$ & 4/N/$+$ & 6/Y(1)/$+$ & 2/N/$-$ \\
\texttt{MED\_08} & 5/N/$+$ & 5/Y(2)/$+$ & 9/Y(4)/$+$ & 4/Y(1)/$-$ & 10/Y(1)/$+$ & 4/Y(1)/$+$ & 7/Y(1)/$-$ & 2/Y(1)/$-$ \\
\texttt{MED\_09} & 4/N/$-$ & 3/Y(2)/$+$ & 5/Y(2)/$-$ & 6/Y(1)/$+$ & 10/N/$-$ & 6/Y(2)/$-$ & 15/Y(1)/$+$ & 1/N/$+$ \\
\texttt{ENV\_01} & 7/N/$-$ & 4/N/$+$ & 11/Y(7)/$-$ & 10/Y(1)/$-$ & 12/N/$-$ & 11/Y(4)/$+$ & 10/N/$+$ & 1/N/$+$ \\
\texttt{ENV\_02} & 4/N/$+$ & 3/Y(2)/$+$ & 6/Y(2)/$+$ & 5/N/$+$ & 6/Y(1)/$+$ & 5/Y(1)/$-$ & 4/N/$+$ & 2/Y(1)/$+$ \\
\texttt{ENV\_03} & 5/N/$+$ & 5/Y(2)/$+$ & 11/Y(3)/$-$ & 4/Y(1)/$-$ & 7/N/$+$ & 7/Y(4)/$-$ & 8/Y(1)/$+$ & 1/N/$-$ \\
\texttt{ENV\_04} & 3/N/$+$ & 6/Y(3)/$+$ & 9/Y(4)/$+$ & 7/Y(1)/$-$ & 9/Y(1)/$+$ & 7/Y(2)/$+$ & 12/Y(5)/$+$ & 2/Y(1)/$+$ \\
\texttt{ENV\_05} & 4/N/$+$ & 7/Y(2)/$+$ & 8/Y(4)/$-$ & 4/N/$+$ & 11/N/$+$ & 7/Y(3)/$-$ & 8/Y(3)/$-$ & 2/N/$-$ \\
\texttt{RS\_01} & 4/N/$+$ & 6/Y(2)/$+$ & 4/Y(1)/$+$ & 10/Y(2)/$-$ & 7/N/$-$ & 6/N/$-$ & 8/N/$-$ & 2/Y(1)/$+$ \\
\texttt{RS\_02} & 3/N/$-$ & 3/Y(2)/$-$ & 5/Y(1)/$-$ & 5/Y(1)/$-$ & 5/N/$+$ & 6/Y(2)/$-$ & 7/N/$-$ & 2/Y(1)/$-$ \\
\end{longtable}
\endgroup
\end{center}

\subsection{Cross-Task Chain Transfer Scores (L5 vs.\ L4)}
\label{app:per_project_l5}

\rev{Table~\ref{tab:transfer} reports per-model native-unit score differences ($\Delta = \text{L5} - \text{L4}$) across all downstream steps of the three-project protein chain and the four-project molecule chain under the single-run evaluation protocol.}

\begin{table}[t]
\centering
\caption{\rev{\textbf{Cross-task transfer along the protein and molecule chains across all eight models.} Entries report \(\Delta = \text{L5} - \text{L4}\) under the uniform single-run protocol in native units (percentage points for \% metrics; green: improvement, red: decline). Chain starts (\texttt{LIFE\_13}, \texttt{CHEM\_02}) have no upstream donor and are omitted. ADMET and DRD2/QED are two settings of \texttt{CHEM\_08} (Appendix~\ref{app:models_provenance}).}}
\label{tab:transfer}
\begingroup
\fontsize{8.1}{9.9}\selectfont
\setlength{\tabcolsep}{2.5pt}
\renewcommand{\arraystretch}{1.15}
\begin{tabularx}{\linewidth}{@{}l*{6}{>{\raggedleft\arraybackslash}X}c@{}}
\toprule
 & \multicolumn{2}{c}{Protein chain} & \multicolumn{4}{c}{Molecule chain} & \\
\cmidrule(lr){2-3}\cmidrule(lr){4-7}
Model & \makecell[r]{Interfaces\\{\scriptsize Step 2}} & \makecell[r]{Protein--DNA\\{\scriptsize Step 3}} & \makecell[r]{ADMET\\{\scriptsize Step 2}} & \makecell[r]{DRD2/QED\\{\scriptsize Step 2}} & \makecell[r]{Linker\\{\scriptsize Step 3}} & \makecell[r]{Pocket\\{\scriptsize Step 4}} & Improved \\
 & AUROC $\uparrow$ & MAE $\downarrow$ & \makecell[r]{Success\\(\%) $\uparrow$} & \makecell[r]{SR@0.4\\(\%) $\uparrow$} & \makecell[r]{Validity\\(\%) $\uparrow$} & Vina $\downarrow$ & \\
\midrule
\gemini & \dn $-$0.004 & \dn $+$0.010 & \dn $-$2.77 & \dn $-$23.13 & \up $+$0.16 & \dn $+$0.03 & 1/6 \\
\qwenmax & \up $+$0.007 & \dn $+$0.003 & \up $+$8.85 & \dn $-$2.88 & \up $+$2.00 & \up $-$0.35 & 4/6 \\
\minimax & \up $+$0.009 & \dn $+$0.010 & \dn $-$10.27 & \dn $-$2.00 & \dn $-$11.50 & \dn $+$0.29 & 1/6 \\
\deepseek & \up $+$0.008 & \dn $+$0.014 & \dn $-$22.93 & \dn $-$23.25 & \up $+$10.08 & \up $-$0.23 & 3/6 \\
\kimi & \dn $-$0.017 & \up $-$0.023 & \up $+$3.17 & \dn $-$7.63 & \up $+$4.61 & \dn $+$1.01 & 3/6 \\
\qwen & \dn $-$0.011 & \dn $+$0.002 & \dn $-$5.21 & \dn $-$7.00 & \dn $-$10.30 & \dn $+$0.01 & 0/6 \\
\glm & \up $+$0.009 & \dn $+$0.025 & \up $+$25.50 & \up $+$6.50 & \dn $-$18.85 & \dn $+$1.35 & 3/6 \\
\hunyuan & \up $+$0.002 & \dn $+$0.011 & \up $+$1.63 & \dn $-$19.37 & \up $+$8.12 & \up $-$0.07 & 4/6 \\
\midrule
\textbf{Improved} & 5/8 & 1/8 & 4/8 & 1/8 & 5/8 & 3/8 & \textbf{19/48} \\
\bottomrule
\end{tabularx}
\endgroup
\end{table}

\end{document}